\ifdefined\pdfminorversion\pdfminorversion=7\fi
\documentclass{article}

\PassOptionsToPackage{numbers,sort&compress}{natbib}
\usepackage[final]{neurips_2024}

\usepackage[utf8]{inputenc}
\usepackage[T1]{fontenc}
\usepackage{url}
\usepackage{amsfonts}
\usepackage{nicefrac}
\usepackage{microtype}
\usepackage{xcolor}
\usepackage{graphicx}
\usepackage{float}
\usepackage{placeins}
\usepackage[font=small]{caption}
\usepackage{subcaption}
\usepackage{enumitem}
\usepackage{booktabs}
\usepackage{longtable}
\usepackage{multirow}
\usepackage{colortbl}
\usepackage{makecell}
\usepackage{adjustbox}
\usepackage{siunitx}
\usepackage{tikz}
\usetikzlibrary{arrows.meta,calc}

\makeatletter
\newcommand{\setcohort}[6]{%
  \@namedef{cohort@#1@patients}{#2}\@namedef{cohort@#1@events}{#3}%
  \@namedef{cohort@#1@female}{#4}\@namedef{cohort@#1@age}{#5}\@namedef{cohort@#1@stage}{#6}}
\newcommand{\cohortstat}[2]{%
  \@ifundefined{cohort@#1@#2}{\textcolor{red}{??}}{\@nameuse{cohort@#1@#2}}}
\makeatother

\setcohort{blca}{342}{154}{27}{68}{68}
\setcohort{brca}{961}{127}{100}{59}{24}
\setcohort{coad}{383}{85}{49}{68}{45}
\setcohort{read}{131}{21}{44}{65}{49}
\setcohort{hnsc}{373}{165}{27}{61}{78}
\setcohort{lihc}{317}{109}{31}{60}{26}
\setcohort{luad}{413}{147}{55}{66}{20}
\setcohort{lusc}{429}{185}{25}{69}{17}
\setcohort{ov}{95}{68}{100}{62}{100}
\setcohort{paad}{162}{88}{44}{65}{0}
\setcohort{stad}{340}{135}{35}{67}{56}
\setcohort{total}{3{,}946}{1{,}284}{54}{64}{38}

\definecolor{ctBladder}   {HTML}{E2C46C}
\definecolor{ctBreast}    {HTML}{E9ACBB}
\definecolor{ctColorectal}{HTML}{A8CBB7}
\definecolor{ctLiver}     {HTML}{F2B179}
\definecolor{ctLUAD}      {HTML}{A8A4DF}
\definecolor{ctLUSC}      {HTML}{7EA6D9}
\definecolor{ctPancreatic}{HTML}{CECAA4}
\definecolor{ctStomach}   {HTML}{EFA38B}

\colorlet{outConc}{green!18}  \colorlet{outConcLine}{green!45!black}
\colorlet{outDisc}{red!18}    \colorlet{outDiscLine}{red!70!black}
\colorlet{outIncon}{blue!10}  \colorlet{outInconLine}{blue!55!black}

\definecolor{qcValid}       {HTML}{75FB4C}
\definecolor{qcFocus}       {HTML}{0000C5}
\definecolor{qcArtifact}    {HTML}{F09235}
\definecolor{qcMarker}      {HTML}{CCCC42}
\definecolor{tisCarcinoma}  {HTML}{8C1A11}
\definecolor{tisStroma}     {HTML}{F7CE76}
\definecolor{tisEpithelium} {HTML}{439698}
\definecolor{tisNecrosis}   {HTML}{869EF8}
\definecolor{tisVessel}     {HTML}{A0FC8E}
\definecolor{tisBlood}      {HTML}{958128}
\definecolor{tisNerve}      {HTML}{8E69B8}
\definecolor{tisFat}        {HTML}{DAAD91}
\definecolor{tisOther}      {HTML}{4B4E56}
\definecolor{celCarcinoma}  {HTML}{7514F5}
\definecolor{celEpithelial} {HTML}{377EF7}
\definecolor{celFibroblast} {HTML}{FFFF54}
\definecolor{celLymphocyte} {HTML}{A1FC4E}
\definecolor{celPlasma}     {HTML}{EA33F7}
\definecolor{celMacrophage} {HTML}{0000F5}
\definecolor{celEosinophil} {HTML}{B14C1F}
\definecolor{celNeutrophil} {HTML}{408E2E}
\definecolor{celEndothelial}{HTML}{EA3323}
\definecolor{celMitosis}    {HTML}{7BADD2}
\definecolor{celOther}      {HTML}{75FBFD}
\definecolor{zoneCore}      {HTML}{75FBC1}
\definecolor{zoneInner}     {HTML}{9CCB9B}
\definecolor{zoneOuter}     {HTML}{61AA5B}
\definecolor{zoneExtra}     {HTML}{8B8D92}
\definecolor{tlsMature}     {HTML}{EB483F}
\definecolor{tlsImmature}   {HTML}{FFFF61}

\definecolor{figPanel}{HTML}{F3F4F6}
\definecolor{figCard} {HTML}{FFFFFF}
\definecolor{figInk}  {HTML}{222222}
\definecolor{figMuted}{HTML}{6B7280}
\definecolor{figRule} {HTML}{C9CDD3}
\definecolor{figAccent}{HTML}{3D4A8A}

\usepackage[hidelinks]{hyperref}
\usepackage{cleveref}
\expandafter\def\expandafter\UrlBreaks\expandafter{\UrlBreaks\do\_}

\title{Towards Standardizing H\&E Biomarkers with AI:\\ A Pan-Cancer Validation of Prognostic Value\\ in TCGA with HETA}

\author{
Alexander~Möllers$^{1\;3\;4}$,
Marvin~Sextro$^{1\;3\;4}$,
Cornelius~Böhm$^{1}$,
Ari~Angelo$^{1}$, \AND
Christina~Embacher$^{1}$,
Marija Pezer$^{1}$,
Recepcan Adigüzel$^{1}$,
Suhas~Pandhe$^{1}$,
Sophie~Laturnus$^{1}$, \AND
Rosemarie~Krupar$^{1}$,
Kai~Standvoss$^{1}$,
Timo~Milbich$^{1}$,
Gerrit~Erdmann$^{1}$,
Roman~Schulte-Sasse$^{1}$, \AND
Klaus-Robert~Müller$^{3\;4\;5\;6}$,
Verena Aumiller$^{1}$,
Maximilian Alber$^{1}$, \AND
Frederick Klauschen$^{\dag\;2\;3\;7\;8\;9}$,
Simon Schallenberg$^{\dag\;2}$,
Lukas Ruff$^{\dag\;1}$ \\ \\
$^{1}$ Aignostics, Germany \AND
$^{2}$ Institute of Pathology, Charité – Universitätsmedizin Berlin, Germany \AND
$^{3}$ BIFOLD -- Berlin Institute for the Foundations of Learning and Data, Germany \AND
$^{4}$ Machine Learning Group, Technische Universität Berlin, Germany \AND
$^{5}$ Dept.\ of Artificial Intelligence, Korea University, Republic of Korea \AND
$^{6}$ Max-Planck Institute for Informatics, Germany \AND
$^{7}$ German Cancer Research Center (DKFZ) \& German Cancer Consortium (DKTK), \\ Berlin \& Munich Partner Sites, Germany \AND
$^{8}$ Institute of Pathology, Ludwig-Maximilians-Universität München, Germany \AND
$^{9}$ Bavarian Cancer Research Center (BZKF), Germany \AND
$\dag$ Corresponding author}

\begin{document}

\maketitle

\begin{abstract}
H\&E-stained slides are the basis of histopathological diagnostics and carry valuable prognostic information, yet the predominantly manual assessment of histomorphological biomarkers limits their value due to limited standardization and scalability.
Pathology foundation models now enable accurate, quantitative, reproducible, and scalable AI-based tissue profiling of whole slides.
However, the prognostic value of biomarkers derived from such systems has not been validated systematically across cancer types.
Here, we derived six established biomarkers from the features of HETA, an AI application for comprehensive H\&E tissue profiling, and evaluated them in 3,946 patients across ten cancer types from The Cancer Genome Atlas (TCGA).
The biomarkers reflect immune organization and infiltration (mature tertiary lymphoid structures and stromal tumor-infiltrating lymphocytes), proliferation (mitosis), nuclear atypia (nuclear pleomorphism), hypoxia (necrosis), and vascularization (endothelial cells).
The HETA-derived biomarkers reproduced established prognostic associations beyond the clinical baseline of age, sex, and stage, and were aligned with matched transcriptomic and genomic data in an orthogonal validation.
Moreover, combining biomarkers improved risk stratification over individual biomarkers in many cancer types and identified potential high-risk patient subgroups.
While this study focused on established prognostic biomarkers and their combinations, validated AI-based systems such as HETA profile the tumor microenvironment comprehensively on H\&E, which makes them a versatile platform for the discovery of new and complex biomarkers in translational research and clinical trials, and facilitates their standardized application in clinical diagnostics.\footnote{Our code is available at \url{https://github.com/aignostics/heta-biomarkers}.}
\end{abstract}

\section{Introduction}
\label{sec:intro}

H\&E-stained tissue sections are the basis of all histopathological diagnostics.
Beyond primary disease classification, histological profiling of the tumor and its microenvironment (TME) provides prognostic and, increasingly, predictive information across solid tumors \citep{anderson_tumor_2020}.
Established histomorphological biomarkers include tertiary lymphoid structures (TLS) \citep{sautesfridman2019tls}, tumor-infiltrating lymphocytes (TILs) \citep{salgado_evaluation_2015}, the mitotic count and nuclear pleomorphism \citep{elston1991grade}, and tumor necrosis \citep{richards_prognostic_2011}.
As such H\&E-based biomarkers require no additional assays, they offer a fast route to the clinic.
However, their assessment is still predominantly manual and thus limited by intra- and inter-observer variability \citep{klauschen_scoring_2018, denkert2016ringstudies, kos_pitfalls_2020}, only semi-quantitative, infeasible for complex definitions, and too laborious to scale to multiple biomarkers in large cohorts.
Moreover, biomarker definitions differ between cancer types and studies, and standardized scoring has been established and validated for only a few biomarkers, such as TILs in breast cancer \citep{salgado_evaluation_2015, members_of_the_st_gallen_international_consensus_panel_on_the_primary_therapy_of_early_breast_cancer_2019_estimating_2019}.
Most histomorphological biomarkers have therefore been studied individually, in only a few cancer types, and with varying definitions, which makes results difficult to compare and limits their standardization, validation, and clinical application.

AI-based tests on H\&E have begun to enter the clinic \citep{esteva_prostate_2022,saillard_validation_2023}, and two developments now allow histomorphological biomarkers to be standardized at scale.
First, pathology foundation models trained on millions of whole-slide images \citep{chen2024uni, vorontsov2024virchow, xu2024provgigapath, alber2026}, combined with models for cell segmentation and classification \citep{graham2019, horst2024cellvit}, enable tissue profiling at the level of expert pathologists across many cancer types \citep{standvoss2026atlas}.
Second, robustness to non-biological variation such as staining, scanner, and medical center has become a measured and optimized property of these models \citep{komen_towards_2026, alber2026}.
Tissue profiling systems built on such models classify tissue regions and cells across whole slides comprehensively and reproducibly, and their quantitative readouts allow biomarkers to be defined rigorously and applied consistently across cancer types and cohorts.
So far, however, these systems have mainly been validated at the model level, against pathologist annotations or molecular data in specific cancer types.
Testing their prognostic value by reproducing established prognostic associations is a critical step towards standardization that has not yet been studied systematically and broadly across cancer types.

Here, we address this gap with HETA (H\&E Tissue Analysis), an AI application for comprehensive morphological tissue profiling \citep{standvoss2026atlas} built on the Atlas foundation model family \citep{dippel2024,alber2025,alber2026}.
HETA has been applied to The Cancer Genome Atlas (TCGA), and its readouts are publicly available as OpenTME \citep{galama2026}.
On these readouts, we define six established biomarkers of distinct biological processes: immune organization and infiltration (mature TLS and stromal TILs), proliferation and nuclear atypia (mitosis and nuclear pleomorphism), and hypoxia and vascularization (necrosis and endothelial cells).
We define them a priori, deliberately choosing baseline definitions, and apply them uniformly to 3,946 patients across ten cancer types.
We validate them orthogonally against molecular data, test whether each adds prognostic information for overall survival to the clinical baseline of age, sex, and stage, and compare each effect direction with the literature.
In addition, we examine whether biomarkers have greater prognostic value when used in combination rather than individually.

The four biomarkers with a direct molecular counterpart correlated positively with it in 38 of 39 biomarker–cancer type combinations.
Of all 60 combinations, 23 were prognostic ($p<0.05$) for overall survival, and 18 of the 22 prognostic or suggestive ($p<0.10$) results for which the literature predicts a direction agreed with it.
This includes effects whose direction differs between cancer types: more mitoses were adverse in lung adenocarcinoma but favorable in lung squamous cell carcinoma, as reported for Ki-67 \citep{warth_tumour_2014, yang_prognostic_2024}.
Deviations mostly reflected differences between our whole-slide definitions and manual scoring practices such as hot-spot counts, inconsistent published evidence, or limitations of TCGA.
Finally, biomarker combinations added prognostic information beyond either biomarker alone in several cancer types and pointed to potential high-risk tumor subgroups, showing that readouts can be composed into multiparametric biomarkers that integrate complementary information.
Taken together, our results support AI-based tissue profiling as a robust tool for the standardized and expanded use of H\&E biomarkers at scale, from translational research to the clinic.

\begin{figure*}[p]
  \centering
  \input{fig/figure1}
  \caption{\textbf{HETA tissue profiling, histomorphological biomarkers, and the TCGA study cohort.}
    (\textbf{a})~The five HETA outputs, shown for one H\&E whole-slide image (Section~\ref{sec:heta}).
    (\textbf{b})~The six biomarkers computed from HETA readouts (Section~\ref{sec:biomarkers}), each shown as original H\&E region (left) and the corresponding HETA model prediction (right).
    (\textbf{c})~Study cohort after quality control and exclusions, by TCGA project (Section~\ref{sec:cohorts}). Stages with fewer than ten patients per cancer type were excluded, hence 0\% stage III--IV in PAAD and 100\% in OV.\\
    Abbreviations: mTLS, mature tertiary lymphoid structures; OS, overall survival; sTILs, stromal tumor-infiltrating lymphocytes. TCGA projects: BLCA, bladder; BRCA, breast; COAD and READ, colon and rectum (pooled as colorectal); HNSC, head and neck; LIHC, liver; LUAD, lung adenocarcinoma; LUSC, lung squamous cell carcinoma; OV, ovarian; PAAD, pancreatic; STAD, stomach cancer.}
  \label{fig:framework}
\end{figure*}

\section{Data and Methods}
\label{sec:meth}

\subsection{HETA and OpenTME}
\label{sec:heta}

For our analyses, we use HETA, an H\&E tissue profiling system built on the Atlas foundation model family \citep{dippel2024,alber2025,alber2026}.
The system has been extensively validated against more than 200,000 pathologist annotations covering the most common cancer types, and across scanners and tissue source sites \citep{standvoss2026atlas}.
For each slide, HETA produces five outputs (Fig.~\ref{fig:framework}a):
\begin{enumerate}[nosep,leftmargin=*]
  \item \textbf{Tissue Quality Control} separates valid tissue from out-of-focus regions, tissue artifacts, pen markings, and background; all subsequent steps are applied to valid tissue only.
  \item \textbf{Tissue Segmentation} segments valid tissue into nine tissue types: carcinoma, (benign) epithelial tissue, stroma, necrosis, blood, vessel, nerve, fat, and other.
  \item \textbf{Cell Detection \& Classification} identifies cells and assigns each cell to one of eleven classes: carcinoma cell, (normal) epithelial cell, fibroblast, lymphocyte, plasma cell, macrophage, neutrophil, eosinophil, endothelial cell, mitosis, and other. Necrosis regions are excluded from cell classification. The mitosis class comprises typical and atypical figures in any cell type.
  \item \textbf{Tumor Zones} locate tissue relative to the tumor boundary, i.e.\ the outline of the tumor mass that encloses the carcinoma together with its intervening stroma. The invasive margin is a 1{,}000\,$\mu$m band centered on the tumor boundary, split into an inner and outer margin of 500\,$\mu$m each. The tumor core is the tumor area enclosed by the inner margin, and the whole tumor region (WTR) comprises the tumor core and the inner margin. Necrosis adjacent to the tumor is assigned to the WTR.
  \item \textbf{Tertiary Lymphoid Structure (TLS) Segmentation} delineates TLS and classifies each as mature if it contains a germinal center, or immature if not. Lymph nodes, mucosa-associated lymphoid tissue, and non-TLS inflammatory infiltrates do not qualify as TLS and are excluded.
\end{enumerate}
From these model outputs, HETA readouts are computed based on all classified cells and delineated regions.
These include areas, cell counts, cell densities, and nuclear morphometry per tissue type and tumor zone, TLS counts and shapes, and cell neighborhood statistics.
We use the TCGA readouts released as OpenTME \citep{galama2026}.

\subsection{Biomarker Definitions}
\label{sec:biomarkers}

Our study comprises the AI-based representation and analysis of six established biomarkers:  mature tertiary lymphoid structures (mTLS), stromal tumor-infiltrating lymphocytes (sTILs),  mitosis, nuclear pleomorphism, necrosis, and endothelial cells (Fig.~\ref{fig:framework}b).
In the following, the biological rationale, the histopathological assessment in practice, and the quantification using HETA are described for each biomarker.

\paragraph{Mature TLS (mTLS).}
Tertiary lymphoid structures (TLS) are organized aggregates of different immune cell types that form in non-lymphoid tissue at sites of chronic inflammation, including tumors.
Mature TLS resemble the follicles of secondary lymphoid organs such as lymph nodes and contain a germinal center, in which B cells proliferate and undergo affinity maturation.
There exists no clinical standard for TLS assessment on H\&E.
Studies distinguish intratumoral from peritumoral TLS \citep{he_high_2020, hu_prognostic_2024, sofopoulos_prognostic_2019}, grade their maturation from loose lymphoid aggregates to structures with a germinal center \citep{sautesfridman2019tls, chen_tertiary_2026, cho_pan-cancer_2026}, or measure the diameter of the largest TLS \citep{kemi_tertiary_2023}.
We define mTLS as the total number of mature TLS (i.e., TLS with a germinal center) on a slide, without normalization to the tissue area and without topographical distinction between intratumoral and peritumoral TLS.

\paragraph{Stromal TILs (sTILs).}
Tumor-infiltrating lymphocytes (TILs) are lymphocytes within tumor tissue and reflect the adaptive anti-tumor immune response.
By location, they are divided into intratumoral TILs, which are observed in close association with the tumor cells, and stromal TILs, which are located in the surrounding stroma.
Pathologists usually score stromal TILs, as these are more abundant and can be assessed more reproducibly on H\&E \citep{salgado_evaluation_2015}.
The International TILs Working Group recommends estimating the percentage of the stromal area within the borders of the invasive tumor that is occupied by mononuclear immune cells (lymphocytes, plasma cells, and macrophages/monocytes) as an average over the whole tumor region (WTR) rather than in hot spots \citep{salgado_evaluation_2015, hendry_assessing_2017}.
We define sTILs as the number of lymphocytes in the stroma of the WTR divided by the stromal area of the WTR, i.e.\ as a cell density rather than an area fraction and without plasma cells and macrophages, which HETA classifies separately.

\paragraph{Mitosis.}
Mitotic figures are cells in the process of division, recognizable on H\&E by their condensed chromosomes.
The number of mitotic figures reflects how fast a tumor proliferates, and sustained proliferation is a hallmark of cancer \citep{hanahan_hallmarks_2011}.
The mitotic count is therefore a component of many histological grading systems \citep{elston1991grade, rindi_tnm_2006}.
Pathologists count mitotic figures in a defined area within the most proliferative region of the tumor (hot spot).
We define mitosis as the number of mitotic figures per mm$^2$ of carcinoma, averaged over the whole slide rather than counted in a hot spot.

\paragraph{Nuclear Pleomorphism.}
Nuclear pleomorphism is the variation in size and shape of cell nuclei, which are uniform in normal tissue and become increasingly irregular as tumor cells accumulate genomic alterations.
Pronounced pleomorphism has been linked to genomic instability \citep{abel_ai_2024} and aggressive tumor behavior.
Pathologists assess nuclear pleomorphism semi-quantitatively as one component of histological grading \citep{elston1991grade, edmondson_primary_1954}.
They examine the most atypical area of a tumor and assign it to one of a few categories of increasing nuclear irregularity based on nuclear size relative to normal epithelium, variation in nuclear size (anisokaryosis) and shape, and the appearance of chromatin and nucleoli.
To make this assessment quantitative, some studies have measured the variation of the nuclear area \citep{eskelinen_prognostic_1991, palmer_prognostic_2008}.
We follow the latter approach and define nuclear pleomorphism as the coefficient of variation (standard deviation divided by the mean) of the nuclear area of all carcinoma cells on a whole slide.
This captures anisokaryosis, but not the enlargement of the nuclei, their shape, or their chromatin and nucleoli.

\paragraph{Necrosis.}
Tumor necrosis denotes areas of non-vital tissue.
It arises mainly where growth outpaces the blood supply and is therefore regarded as a sign of oxygen deprivation (hypoxia) and aggressive growth.
Other forms, such as necrotic debris within the gland lumina of gastrointestinal adenocarcinomas (``dirty necrosis''), are not related to hypoxia.
In some malignant tumors, necrosis is a fixed component of grading, for example in sarcomas, where it is scored as absent, less than 50\%, or at least 50\% of the tumor area.
In contrast, there is no uniform scoring method for carcinomas that is applicable across cancer types, and studies have recorded the binary presence of necrosis, a categorical extent, or a continuous percentage of the tumor area \citep{zapletal_dialog_2023, kastinen_establishing_2024}.
We define necrosis as the percentage of all valid tissue on a slide that HETA classifies as necrosis, without distinction between its forms and relative to the whole tissue rather than the tumor area.

\paragraph{Endothelial Cells.}
Endothelial cells line the interior of blood and lymphatic vessels, so their density can serve as an indicator of the vascular supply and the density of lymphatics in the tumor.
Vessel density is not part of routine histopathological diagnostics.
In research, the formation of new vessels (angiogenesis) is quantified by immunohistochemistry as microvessel density, the number of vessels in the most vascularized area of the tumor (hot spot) \citep{weidner1991angiogenesis}.
We define endothelial cells as their number in the stroma of the WTR divided by its stromal area.

In the remainder of the paper, the six biomarker names refer to these HETA-based definitions, whereas measures from the literature are named as in the cited studies.
We provide more details on the biomarker computation in Appendix~\ref{app:features}.

\subsection{Study Cohort}
\label{sec:cohorts}

\paragraph{Cancer types and TCGA projects.}
We analyze eleven TCGA projects that make up ten cancer types: bladder (BLCA), breast (BRCA), colorectal (COAD and READ, pooled), head and neck (HNSC), liver (LIHC), lung adenocarcinoma (LUAD), lung squamous cell carcinoma (LUSC), ovarian (OV), pancreatic (PAAD), and stomach cancer (STAD).
OpenTME also covers prostate adenocarcinoma (PRAD) and cholangiocarcinoma (CHOL), which we exclude from our study cohort.
Neither allows a reliable analysis in our framework, as they contain only 10 and 22 deaths, respectively, and TCGA reports no American Joint Committee on Cancer (AJCC) stage group for prostate cancer \citep{liu2018tcgacdr}.

\paragraph{Slide selection and quality control.}
We select one eligible diagnostic slide of the primary tumor per patient.
For patients with several eligible slides, we draw one at random with a fixed seed.
For a slide to be eligible, we require HETA's quality control to report at least 20\% valid tissue, at most 20\% tissue artifacts, and at most 20\% out-of-focus area.
Moreover, we require HETA to detect at least 500 carcinoma cells on a slide, which excludes slides with little or no tumor content (see Appendix~\ref{app:qc} for details).

\paragraph{Clinical metadata and exclusions.}
We retrieve age, sex, and AJCC pathologic stage (FIGO stage for ovarian cancer) from the record of the primary diagnosis in the Genomic Data Commons (GDC) \citep{heath2021gdc}, overall survival (OS) and the progression-free interval (PFI) from the TCGA Pan-Cancer Clinical Data Resource \citep{liu2018tcgacdr}, and molecular subtypes from the TCGA PanCancer Atlas \citep{hoadley2018cellOfOrigin} via cBioPortal.
We merge substages into their main stage group (e.g., IIIA--IIIC into III), so that stage takes the four levels I to IV.
Because therapy alters the TME, we only analyze tumors sampled before any treatment and therefore exclude patients with recorded prior (neoadjuvant or induction) therapy.
We further exclude patients with unknown stage, missing age, sex, or OS, or less than one day of OS or PFI follow-up, as well as male breast cancer patients (12 cases in TCGA-BRCA, too few to estimate a sex effect).
We also exclude patients in stages with fewer than ten patients in their respective cancer type and patients for whom a biomarker cannot be computed (e.g., because no WTR was segmented).
Finally, for robustness, we exclude patients whose sTILs lie more than three standard deviations from the mean of their cancer type, as a hazard ratio can be driven by a few extreme values (Appendix~\ref{app:qc}).
The final cohort comprises 3{,}946 patients across the ten cancer types (Table~\ref{tab:qc}).

\subsection{Statistical Analysis}
\label{sec:stats}

\paragraph{Survival models.}
For each cancer type, we fit Cox proportional-hazards models for OS and PFI on the full cohort.
We fit clinical baseline models that include age, sex (except in breast and ovarian cancer), and stage, and clinical-baseline-plus-biomarker models that contain additional linear terms for the biomarker(s) under analysis.
Categorical variables are one-hot encoded, and biomarkers are z-scored within each cancer type.
Furthermore, the baseline hazards of the models in breast and colorectal cancer are stratified by PAM50 subtype (luminal~A versus other) and microsatellite instability (MSI versus non-MSI), respectively.
We use the lifelines package \citep{davidson2019lifelines} to fit the Cox models.

\paragraph{Testing and reporting.}
To determine whether an individual biomarker carries prognostic information (Section~\ref{sec:univariate}), we use a likelihood-ratio test between the clinical baseline and the clinical-plus-biomarker model.
For pairs of biomarkers (Section~\ref{sec:multivariate}), we fit a model including both biomarkers and test it against the better-fitting of the two single-biomarker models, i.e.\ the one with the higher partial likelihood.
A significant result indicates that the two biomarkers carry complementary prognostic information.
We call a result \emph{prognostic} (for pairs, \emph{significant}) if $p<0.05$ and \emph{suggestive} if $0.05 \le p < 0.10$, and report hazard ratios (HRs) per standard deviation (SD) with 95\% profile-likelihood confidence intervals (CIs).
The six biomarkers were defined a priori, and their expected effect direction in each cancer type was assigned from the literature by a fixed rule (Appendix~\ref{app:expectations}).
We report unadjusted $p$-values and assess the overall evidence by the number of results with $p<0.05$ relative to the number expected by chance ($60 \times 0.05 = 3$ for single biomarkers), and for single biomarkers by their agreement with the expected directions.
For pairs, the test is significant only if each biomarker adds to the other, so its false-positive rate is at most 5\% and depends on whether the single biomarkers are prognostic.
We focus on OS in the main text and report PFI in detail in Appendix~\ref{app:pfi}.

\paragraph{Orthogonal validation.}
For the four biomarkers with a direct molecular counterpart, we compare each biomarker with a transcriptomic or genomic measurement of the same tumor: sTILs with \textit{CD3E} expression, mitosis with \textit{MKI67} expression, nuclear pleomorphism with the subclonal genome fraction, and necrosis with the Ragnum hypoxia score \citep{ragnum_tumour_2015, bhandari_molecular_2019}.
We retrieve gene expression (RNA-seq) and hypoxia scores from the TCGA PanCancer Atlas studies \citep{hoadley2018cellOfOrigin} in cBioPortal \citep{cerami_cbio_2012} and the subclonal genome fraction from the ABSOLUTE calls of the TCGA PanCancer Atlas \citep{taylor_genomic_2018}.
Within each cancer type, we compute Spearman's $\rho$ with a 95\% CI based on the Fisher $z$-transformation.
No hypoxia score is available for stomach cancer, which leaves 39 combinations of biomarker and cancer type.

\begin{figure}[tbp]
  \centering
  \includegraphics[width=\textwidth,height=1.0\textheight,keepaspectratio]{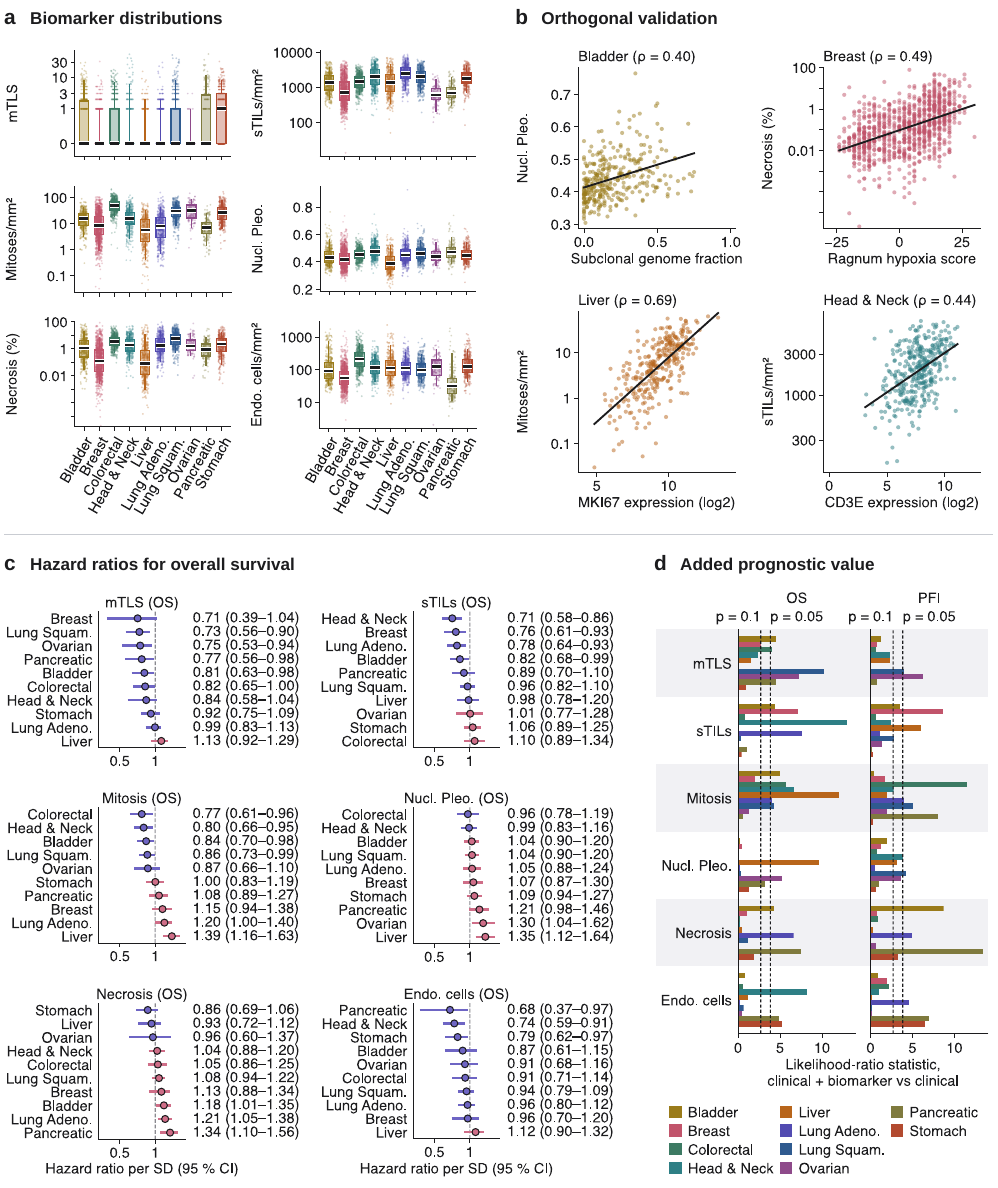}
  \caption{\textbf{Biomarker landscape, orthogonal validation, and prognostic value across ten cancer types.}
  (\textbf{a}) Distribution of the six biomarkers per cancer type: boxes span the quartiles with the median as a black line, whiskers the 5th to 95th percentiles, and every patient is shown as a point. Axes are logarithmic, except for the zero-inflated mature TLS count (symmetric-logarithmic) and nuclear pleomorphism (linear).
  (\textbf{b}) Orthogonal validation of four biomarkers against molecular measurements of the same tumor, shown for one example cancer type each (all cancer types in Appendix~\ref{app:validation}): nuclear pleomorphism against the subclonal genome fraction in bladder cancer, necrosis against the Ragnum hypoxia score in breast cancer, mitosis against \textit{MKI67} expression in liver cancer, and sTILs against \textit{CD3E} expression in head and neck cancer. Every point is a patient; $\rho$ is Spearman's correlation coefficient and the line a linear fit.
  (\textbf{c}) Hazard ratios per standard deviation with 95\% confidence intervals for overall survival (OS), from Cox models that add the biomarker to the clinical baseline of age, sex, and AJCC pathologic stage (stratified by PAM50 luminal~A status in breast and MSI status in colorectal cancer); within each plot, cancer types are ordered by hazard ratio, and color marks hazard ratios below 1 (violet) and from 1 upwards (pink).
  (\textbf{d}) Likelihood-ratio statistic of the clinical-plus-biomarker model against the clinical model for OS (left) and the progression-free interval (PFI, right); bars are colored by cancer type, dashed lines mark the $\chi^2_1$ critical values at $p=0.1$ and $p=0.05$, unadjusted for multiple testing, and the gray bands only separate the biomarkers.
  Colorectal cancer comprises TCGA-COAD and TCGA-READ.}
  \label{fig:2}
\end{figure}

\section{Results}
\label{sec:results}

We first describe how the six biomarkers vary within and across the ten cancer types and compare them with molecular measurements of the same tumors (Section~\ref{sec:landscape}), then test whether each adds prognostic value for OS beyond the clinical baseline of age, sex, and stage (Section~\ref{sec:univariate}), and finally examine whether pairs of biomarkers have greater prognostic value than either biomarker alone (Section~\ref{sec:multivariate}).

\subsection{Biomarker Distributions and Orthogonal Validation}
\label{sec:landscape}

\paragraph{Biomarker distributions reflect known tumor biology.}
The six biomarkers varied substantially both between cancer types and between patients within each cancer type (Fig.~\ref{fig:2}a; Table~\ref{tab:distributions}).
Between cancer types, the medians differed about 4-fold for sTILs, 7-fold for endothelial cells, 9-fold for mitosis, and 70-fold for necrosis.
As point mutations can produce altered proteins that the immune system recognizes \citep{thorsson2018immune}, we observed the highest number of sTILs in the smoking-related cancers of the lung (2,504 per mm$^2$ of stroma in adenocarcinoma) and the head and neck (2,018), which are among the most heavily mutated solid tumors \citep{lawrence_mutational_2013}.
They were lowest in the three cancer types with the fewest mutations \citep{lawrence_mutational_2013}, namely ovarian (608), pancreatic (691), and breast cancer (718).
Mature TLS take time to form and were rarer, with none on at least three quarters of the cases in 5 cancer types.
They were most frequent in stomach cancer, where 56\% of the cases contained at least one, and their distribution was long-tailed, with 10 or more mTLS on 96 of all cases (2.4\%).
Mitotic count was highest in colorectal cancer (49.8 per mm$^2$ of carcinoma), whose largest molecular subtype CMS2 strongly activates the growth pathways WNT and MYC \citep{guinney_consensus_2015}.
It was also high in lung squamous cell carcinoma (30.1) and ovarian cancer (31.6), in which the tumor suppressor p53 is mutated in nearly all tumors \citep{hammerman_comprehensive_2012,tcga_ovarian_2011}, and low in breast cancer (8.4), whose most common subtype, luminal A, proliferates slowly \citep{koboldt_comprehensive_2012}.
Nuclear pleomorphism varied little (medians 0.39--0.48), consistent with the genomic alterations that all carcinomas accumulate and that have been linked to larger and more irregular nuclei \citep{abel_ai_2024}.
Necrosis arises where fast-proliferating tumor cells outgrow their blood supply and die from a lack of oxygen (hypoxia) \citep{swinson_tumour_2002, hiraoka_tumour_2010}.
It was most abundant in the highly proliferative lung squamous cell carcinoma (5.8\% of the tissue area), colorectal cancer (3.5\%), and stomach cancer (2.3\%) and nearly absent in the slowly proliferating liver (0.08\%) and breast cancer (0.12\%).
Endothelial cells line the blood vessels and were least abundant in pancreatic cancer (32 per mm$^2$ of stroma), whose dense stroma is poorly vascularized and also blocks lymphocyte entry \citep{katsuta_pancreatic_2019, kalluri_biology_2016, sahai_framework_2020}.

\paragraph{Biomarkers track molecular measurements of the underlying biological processes.}
Four biomarkers have a direct molecular counterpart, and within each cancer type they correlated positively with it in 38 of 39 combinations of biomarker and cancer type (median Spearman $\rho$ 0.37; Appendix~\ref{app:validation}).
Figure~\ref{fig:2}b shows one cancer type per biomarker.
In head and neck cancer, sTILs correlated with the expression of \textit{CD3E} ($\rho = 0.44$), a component of the T-cell receptor complex that is expressed by all T cells.
In liver cancer, mitosis correlated with the expression of \textit{MKI67} ($\rho = 0.69$), which encodes Ki-67, a protein present only in cells that are dividing or preparing to divide.
In breast cancer, necrosis correlated with the Ragnum hypoxia score ($\rho = 0.49$), a gene expression signature of oxygen deprivation, as necrosis arises where a tumor outgrows its blood supply.
In bladder cancer, nuclear pleomorphism correlated with the subclonal genome fraction ($\rho = 0.40$), the share of the genome whose copy number differs between the cancer cells of a tumor, as cells that differ in DNA content also differ in nuclear size.

\subsection{Prognostic Value of Individual Biomarkers}
\label{sec:univariate}

Added individually to the clinical baseline model, 23 of the 60 combinations of biomarker and cancer type were prognostic for OS ($p<0.05$), and 1 (nuclear pleomorphism in pancreatic cancer) was suggestive ($0.05 \le p < 0.10$; Fig.~\ref{fig:2}c,d; Appendix~\ref{app:det_red}).
Of these 24 results, 18 agreed with the direction expected from the literature and 4 contradicted it (mitosis in bladder and head and neck cancer, and endothelial cells in head and neck and stomach cancer; Appendix~\ref{app:expectations}).
For the other 2 (mitosis in colorectal cancer and endothelial cells in pancreatic cancer), the literature is inconsistent.
For PFI, 16 combinations were prognostic and 6 suggestive (Fig.~\ref{fig:2}d).
Of the 23 combinations prognostic for OS, 11 were also prognostic for PFI, and all 23 had the same effect direction, underscoring the associations found for OS (Appendix~\ref{app:pfi}).

\begin{table}[t]
  \centering
  \newcommand{\tcC}[1]{\cellcolor{green!18}#1}%
  \newcommand{\tcD}[1]{\cellcolor{red!18}#1}%
  \newcommand{\tcN}[1]{\cellcolor{blue!10}#1}%
  \newcommand{\tcP}{$\downarrow$\,}\newcommand{\tcA}{$\uparrow$\,}\newcommand{\tcM}{$\sim$\,}\newcommand{\tcO}{$\emptyset$\,}%
  \newcommand{\tcS}{$^{\ast\ast}$}\newcommand{\tcT}{$^{\ast}$}%
  \caption{\textbf{Expected versus observed prognostic effects on overall survival.} Each cell gives the effect (measured as HR) expected from the literature ($\downarrow$ protective, $\uparrow$ adverse, $\sim$ inconsistent evidence, $\emptyset$ no evidence found; rule and references in Appendix~\ref{app:expectations}), followed by the observed hazard ratio per standard deviation (Fig.~\ref{fig:2}c), marked by the likelihood-ratio test against the clinical model (Fig.~\ref{fig:2}d; Table~\ref{tab:likelihood_ratio_single_OS}): $^{\ast\ast}$ prognostic ($p<0.05$), $^{\ast}$ suggestive ($0.05\le p<0.10$). Green: prognostic or suggestive in the expected direction; red: prognostic or suggestive against it; blue: prognostic or suggestive where the evidence is inconsistent. The last two rows count the green and red cells among the cells with a directional expectation.}
  \label{tab:concordance}
  \small
  \begin{tabular}{@{}l*{6}{c}@{}}
    \toprule
     & mTLS & sTILs & Mitosis & \makecell{Nuclear\\Pleomorphism} & Necrosis & \makecell{Endothelial\\Cells} \\
    \midrule
    Bladder       & \tcC{\tcP 0.81\tcS} & \tcC{\tcP 0.82\tcS} & \tcD{\tcA 0.84\tcS} & \tcO 1.04 & \tcC{\tcA 1.18\tcS} & \tcA 0.87 \\
    Breast        & \tcP 0.71 & \tcC{\tcP 0.76\tcS} & \tcA 1.15 & \tcA 1.07 & \tcA 1.13 & \tcA 0.96 \\
    Colorectal    & \tcC{\tcP 0.82\tcS} & \tcP 1.10 & \tcN{\tcM 0.77\tcS} & \tcO 0.96 & \tcA 1.05 & \tcA 0.91 \\
    Head and neck & \tcP 0.84 & \tcC{\tcP 0.71\tcS} & \tcD{\tcA 0.80\tcS} & \tcO 0.99 & \tcA 1.04 & \tcD{\tcA 0.74\tcS} \\
    Liver         & \tcM 1.13 & \tcP 0.98 & \tcC{\tcA 1.39\tcS} & \tcC{\tcA 1.35\tcS} & \tcA 0.93 & \tcM 1.12 \\
    Lung adeno.   & \tcP 0.99 & \tcC{\tcP 0.78\tcS} & \tcC{\tcA 1.20\tcS} & \tcA 1.05 & \tcC{\tcA 1.21\tcS} & \tcA 0.96 \\
    Lung squam.   & \tcC{\tcP 0.73\tcS} & \tcP 0.96 & \tcC{\tcP 0.86\tcS} & \tcO 1.04 & \tcA 1.08 & \tcA 0.94 \\
    Ovarian       & \tcC{\tcP 0.75\tcS} & \tcP 1.01 & \tcA 0.87 & \tcC{\tcA 1.30\tcS} & \tcO 0.96 & \tcA 0.91 \\
    Pancreatic    & \tcC{\tcP 0.77\tcS} & \tcP 0.89 & \tcA 1.08 & \tcC{\tcA 1.21\tcT} & \tcC{\tcA 1.34\tcS} & \tcN{\tcM 0.68\tcS} \\
    Stomach       & \tcP 0.92 & \tcP 1.06 & \tcA 1.00 & \tcO 1.09 & \tcM 0.86 & \tcD{\tcA 0.79\tcS} \\
    \midrule
    Concordant    & 5/9 & 4/10 & 3/9 & 3/5 & 3/8 & 0/8 \\
    Discordant    & 0/9 & 0/10 & 2/9 & 0/5 & 0/8 & 2/8 \\
    \bottomrule
  \end{tabular}
\end{table}

\subsubsection{mTLS}
\label{sec:tls}

\paragraph{A simple mTLS count is associated with longer survival in 5 cancer types.}
mTLS were significantly associated with longer OS in 5 of the 10 cancer types, namely lung squamous cell carcinoma, ovarian, pancreatic, bladder, and colorectal cancer (HR per SD 0.73--0.82; Fig.~\ref{fig:2}c; Table~\ref{tab:concordance}), in line with the literature, which generally associates mature TLS with longer survival \citep{sautesfridman2019tls, he_high_2020, hu_prognostic_2024, kemi_tertiary_2023}.
However, evaluation strategies differ and no harmonized criteria exist that a pathologist can apply by eye (Section~\ref{sec:biomarkers}).
Most recently, a large-scale study of six TCGA cohorts found that several conventional classifications such as TLS presence or absence did not reliably stratify survival, and proposed a principal-component-based composite score instead \citep{cho_pan-cancer_2026}.
Our result suggests that a simple count of mature TLS on a slide carries substantial prognostic information and can serve as a reference against which such more complex scores can be compared.

\paragraph{Immature TLS can be prognostic where mature TLS are rare.}
In the other 5 cancer types, mTLS were not prognostic (Fig.~\ref{fig:2}c).
In 4 of them, namely lung adenocarcinoma and breast, head and neck, and liver cancer, at least three quarters of the cases contained no mTLS (Table~\ref{tab:distributions}).
This raised the question of whether mTLS were simply too sparse to detect an effect, or whether TLS carry no prognostic information in these cancer types at all, so we repeated the analysis post hoc with the counts of immature and of all TLS (Fig.~\ref{fig:spec_examples_e}).
Immature TLS were associated with longer OS in head and neck (HR 0.71, 95\% CI 0.54--0.89; $p = 0.002$) and liver cancer (0.71, 0.51--0.94; $p = 0.01$), suggesting that immature TLS can be prognostically relevant in cancer types where mTLS are rare.
Immature TLS were not significantly associated with OS in lung adenocarcinoma (0.90, 0.76--1.04; $p = 0.15$) or breast cancer (0.94, 0.77--1.12; $p = 0.50$).
In stomach cancer, where mTLS were not rare, neither mature nor immature TLS (1.12, 0.96--1.30; $p = 0.15$) pointed in a favorable direction, in line with \citet{kemi_tertiary_2023}, who found a whole-slide TLS count not independently prognostic in 721 patients.

\subsubsection{sTILs}
\label{sec:stils}

\paragraph{sTILs are associated with longer survival in 4 cancer types.}
sTILs were associated with longer OS in 4 cancer types, namely head and neck cancer, breast cancer, lung adenocarcinoma, and bladder cancer (HR per SD 0.71--0.82; Fig.~\ref{fig:2}c; Table~\ref{tab:concordance}).
In contrast to TLS, TILs have a standardized scoring method, which is endorsed for routine reporting in triple-negative breast cancer \citep{salgado_evaluation_2015, members_of_the_st_gallen_international_consensus_panel_on_the_primary_therapy_of_early_breast_cancer_2019_estimating_2019} and was later adapted for other solid tumors \citep{hendry_assessing_2017, hendry_assessing_2017_part2}.
Nevertheless, a recent AI-based pan-cancer analysis of TCGA reported no association between stromal lymphocyte density and survival in breast cancer \citep{bannier_histoatlas_2026}.
While that analysis scored lymphocytes across all stroma on the slide, HETA's whole tumor region (Section~\ref{sec:heta}) allows us to restrict the measurement to the stroma within the tumor borders, which may explain the difference.
This highlights that biomarker definitions remain important in AI-based tissue analysis.

\paragraph{The prognostic value of sTILs depends on how they are defined.}
In the other 6 cancer types, sTILs as a continuous density were not prognostic for OS.
In pancreatic cancer, few H\&E-based studies exist \citep{hendry_assessing_2017_part2}, and in liver cancer, TILs on H\&E have been reported to predict recurrence \citep{du_evaluating_2022}.
This aligns with our data, in which sTILs were likewise prognostic for PFI in liver cancer (HR 0.80, 95\% CI 0.66--0.96; $p = 0.014$).
They were also suggestive for PFI in lung squamous cell carcinoma (0.86, 0.71--1.03; $p = 0.094$; Appendix~\ref{app:pfi}), where lymphocytic infiltration has been reported as favorable \citep{brambilla_prognostic_2016, yan_prognostic_2024}.
In stomach, colorectal, and ovarian cancer, the studies that reported a favorable effect mostly compared groups with high and low TILs (Appendix~\ref{app:expectations}).
Their cut-offs differed across cancer types and studies \citep{hwang_stromal_2019, iseki_new_2018, fuchs_assessment_2020} and were sometimes informed by the outcome variable \citep{zhang_scoring_2019, tan_stroma_2025, luo_supervised_2026}.
To investigate whether such a grouping would have yielded a different result, we performed a post hoc analysis for these cancer types and compared the survival of patients in the lowest fifth of sTILs with that of all others (Fig.~\ref{fig:spec_examples_d}).
In colorectal cancer, where the continuous density showed no association, patients above the lowest fifth of sTILs had longer PFI than those within it (HR 0.60, 95\% CI 0.41--0.89; $p = 0.011$), whereas the association with OS was not significant (0.76, 0.49--1.20; $p = 0.23$).
We did not observe a significant association in stomach or ovarian cancer.
This illustrates that the association between sTILs and survival can be non-linear, so that a result can hinge on the scoring approach, and that aligned biomarker definitions are needed to make studies comparable and to accumulate biological evidence.

\subsubsection{Mitosis}
\label{sec:mitosis}

\begin{figure}[htbp]
  \centering
  \includegraphics[width=\textwidth]{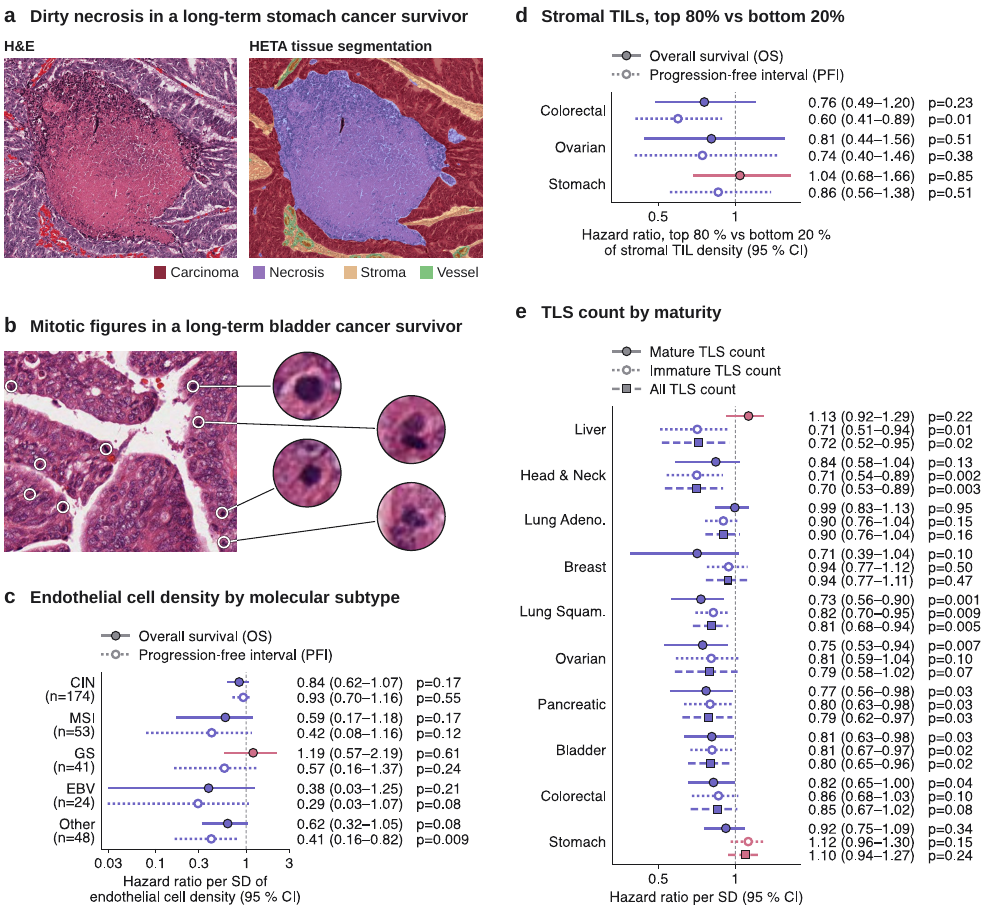}
  {\phantomsubcaption\label{fig:spec_examples_a}}
  {\phantomsubcaption\label{fig:spec_examples_b}}
  {\phantomsubcaption\label{fig:spec_examples_c}}
  {\phantomsubcaption\label{fig:spec_examples_d}}
  {\phantomsubcaption\label{fig:spec_examples_e}}
  \caption{\textbf{Histological examples and analyses of selected results.}
    (\textbf{a}) Dirty necrosis in a long-term survivor of stomach cancer: H\&E (left)
    and the HETA tissue segmentation of the same field (right). Necrotic debris fills
    the gland lumen and is segmented as necrosis.
    (\textbf{b}) Mitotic figures in a long-term survivor of bladder cancer: rings mark
    the mitotic figures HETA detected in this field; four of them are shown at about
    fourfold magnification.
    (\textbf{c}) Hazard ratios per standard deviation of endothelial cell density with
    95\% confidence intervals by molecular subtype of stomach cancer, for overall survival
    and the progression-free interval.
    (\textbf{d}) Hazard ratios with 95\% confidence intervals for patients in the top 80\%
    versus the bottom 20\% of stromal TIL density, for overall survival and the
    progression-free interval.
    (\textbf{e}) Hazard ratios per standard deviation with 95\% confidence intervals for
    the mature, immature, and total TLS count in ten cancer types, for overall survival.
    In (c)--(e), violet marks hazard ratios below 1 and pink above 1.}
  \label{fig:spec_examples}
\end{figure}

\paragraph{Mitosis is prognostic in 6 cancer types, but its direction depends on the cancer type.}
No other biomarker was prognostic in as many cancer types as mitosis (Fig.~\ref{fig:2}c,d).
Importantly, more mitoses were associated with shorter OS in liver cancer (HR 1.39), where the mitotic index is an established adverse factor \citep{ha_prognostic_2016, choi_prognostic_2025}, and in lung adenocarcinoma (1.20), where the mitotic count has been proposed as a component of grading \citep{kadota_grading_2012, duhig_mitosis_2015}.
In lung squamous cell carcinoma, by contrast, more mitoses were associated with longer OS (0.86), a difference between the two lung cancer subtypes that has been described before for mitotic figures on H\&E \citep{komaki_apoptosis_1996, kadota_comprehensive_2014} and for Ki-67 \citep{warth_tumour_2014, yang_prognostic_2024}.
More mitoses were also associated with longer OS in colorectal cancer (0.77), where the literature is divided.
High Ki-67 was an independent favorable marker in 1,800 patients \citep{melling_high_2016} but adverse in a meta-analysis \citep{luo_increased_2019}, and a pan-cancer atlas of mitotic counts found them not prognostic in TCGA \citep{kalsnes_applicability_2026}.
The same was observed in bladder (0.84) and head and neck cancer (0.80), in contrast to the literature, which associates high proliferation with shorter survival in both, as shown for Ki-67 in meta-analyses \citep{tian_clinicopathological_2016, xie_what_2016}.
A pathologist review confirmed highly proliferative tumors among long-term survivors of bladder cancer (Fig.~\ref{fig:spec_examples}b).
As radiotherapy and chemotherapy are the main treatment options in both cancer types and are more effective in highly proliferative tumors \citep{xie_what_2016, raybaud-diogene_markers_1997, rodel_apoptosis_2000, tanabe_high_2015}, treatment is a potential confounder that might explain the divergence from the literature and should be examined in future studies.
In the remaining 4 cancer types (breast, pancreatic, stomach, and ovarian cancer), mitosis was not prognostic for OS, although proliferation has been reported as adverse in all of them \citep{elston1991grade, eskelinen_prognostic_1991, pergolini_prognostic_2019, xiong_ki-67_2019, qiu_high_2019}.
In breast cancer, the stratification by luminal~A status may already capture most of this information, and in pancreatic cancer, more mitoses were associated with shorter PFI (HR 1.31, 95\% CI 1.09--1.54; $p = 0.005$; Appendix~\ref{app:pfi}).

\subsubsection{Nuclear Pleomorphism}
\label{sec:nuclear}

\paragraph{Size-based nuclear pleomorphism is associated with shorter survival in liver and ovarian cancer.}
Measured as the variation of the nuclear area of carcinoma cells, nuclear pleomorphism had hazard ratios above one for OS in 8 of 10 cancer types and was prognostic in liver (HR 1.35) and ovarian cancer (1.30) and suggestive in pancreatic cancer (1.21; Fig.~\ref{fig:2}c,d; Table~\ref{tab:concordance}).
In the other 7 cancer types, hazard ratios ranged from 0.96 to 1.09, and for 5 of them the literature gave no directional expectation (Appendix~\ref{app:expectations}).
For PFI, hazard ratios exceeded one in 9 of 10 cancer types, and the association was significant in lung squamous cell carcinoma (HR 1.19, 95\% CI 1.01--1.39; $p = 0.040$) and head and neck cancer (1.18, 1.00--1.37; $p = 0.0498$; Appendix~\ref{app:pfi}).
The OS results are in line with the literature, in which nuclear atypia is a component of histological grading in all 3 cancer types \citep{edmondson_primary_1954, malpica_grading_2004, luttges_grade_2000}, nuclear grade was independently prognostic in liver cancer \citep{lauwers_prognostic_2002}, and the standard deviation of the nuclear area predicted survival in earlier morphometric studies of ovarian and pancreatic cancer \citep{palmer_prognostic_2008, eskelinen_prognostic_1991}.
Together with these studies, our results suggest that a simple continuous measure of nuclear size variation can recover part of the prognostic information that grading captures by categorical scoring.
Our readout captures only the size component of pleomorphism (Section~\ref{sec:biomarkers}), whereas richer sets of nuclear shape and texture features have been shown to be prognostic in TCGA lung cancer \citep{yu_predicting_2016}, which makes them natural candidates for refining its definition.

\subsubsection{Necrosis}
\label{sec:necrosis}

\paragraph{Necrosis is associated with shorter survival in pancreatic cancer, lung adenocarcinoma, and bladder cancer.}
In these 3 cancer types, more necrosis was associated with shorter OS and PFI (Fig.~\ref{fig:2}c,d; Table~\ref{tab:concordance}; Appendix~\ref{app:pfi}), in line with independent evidence from manual scoring.
In pancreatic cancer (HR for OS 1.34), necrosis predicted survival after resection \citep{hiraoka_tumour_2010}, as confirmed in an independent cohort \citep{dong_validation_2026}.
In lung adenocarcinoma (1.21), necrosis was associated with shorter survival in a multivariable analysis of 178 resected non-small-cell lung cancers \citep{swinson_tumour_2002} and predicted recurrence in 521 stage~I tumors \citep{oiwa_clinicopathological_2021}.
In bladder cancer (1.18), necrosis independently predicted survival in several cystectomy and radiotherapy cohorts \citep{ord_investigation_2007, hodgson_tumour_2018, eustace_necrosis_2013, smith_low_2022}.

\paragraph{A specific type of necrosis is suggestive of better prognosis in stomach cancer.}
In the other 7 cancer types, necrosis was not prognostic for OS (Fig.~\ref{fig:2}c).
In liver and breast cancer, the near absence of necrosis might explain the missing association (median 0.08\% and 0.12\% of the tissue area; Table~\ref{tab:distributions}), whereas in colorectal and head and neck cancer and lung squamous cell carcinoma, it contrasts with reports of an adverse effect \citep{kastinen_establishing_2024, koskenniemi_histological_2025, swinson_tumour_2002}, and for ovarian cancer, we found no evidence in the literature (Appendix~\ref{app:expectations}).
In stomach cancer, interestingly, more necrosis was suggestive of longer PFI (HR 0.80, 95\% CI 0.61--1.02; $p = 0.068$; Appendix~\ref{app:pfi}), with the same effect direction for OS (0.86, 0.69--1.06).
A pathologist review confirmed that the necrosis segmented by HETA in stomach cancer includes dirty necrosis (Section~\ref{sec:biomarkers}; Fig.~\ref{fig:spec_examples}a), a morphologically distinct subtype characterized by necrotic debris that collects within the gland lumina of adenocarcinomas without reflecting hypoxia \citep{kastinen_establishing_2024, seker_prognostic_2026}, which has been associated with longer survival \citep{seker_prognostic_2026}.
This may explain why necrosis was not adverse in stomach cancer.

\subsubsection{Endothelial Cells}
\label{sec:vascularization}

\paragraph{Stromal endothelial cell density is a favorable prognostic factor.}
Measured as a density over the stroma of the whole tumor region, endothelial cells had hazard ratios below one for OS in 9 of 10 cancer types (Fig.~\ref{fig:2}c; Table~\ref{tab:concordance}).
The association was significant in pancreatic (HR 0.68), head and neck (0.74), and stomach cancer (0.79).
For PFI, they were prognostic in pancreatic and stomach cancer and in lung adenocarcinoma (Appendix~\ref{app:pfi}).
This contrasts with microvessel density, the established research measure of vascularization, which is counted in vascular hot spots and has been associated with shorter survival in meta-analyses of 8 of our cancer types \citep{uzzan_microvessel_2004, meert_role_2002, desguetz_microvessel_2006, hong_clinicopathological_2017, huang_microvessel_2014, dong_prognostic_2020, he_microvessel_2015, ntellas_microvessel_2019}.
The discrepancy may arise because the two measures capture different things: the hot-spot count of microvessel density marks where angiogenesis is most active, as an indicator of metastatic potential \citep{weidner1991angiogenesis}, whereas our average density reflects how well a tumor is supplied with vessels overall.
In pancreatic cancer, which is characteristically hypovascular \citep{katsuta_pancreatic_2019, kahn_vascular_2021}, our result mirrors the longer survival of tumors with high expression of the endothelial marker CD31 in the same cohort \citep{katsuta_pancreatic_2019}.
Two mechanisms could explain the favorable associations: better delivery of oxygen and drugs, and the recruitment of anti-tumor immune cells \citep{jain_normalization_2005}.
The first is consistent with head and neck cancer, where poorly oxygenated tumors have been shown to respond worse to radiotherapy \citep{nordsmark_prognostic_2005} and higher tumor perfusion has been associated with longer survival after chemoradiotherapy \citep{garbajs_prognostic_2019, chawla_prediction_2011}.
The second is supported by our own data, in which endothelial cells correlated more strongly with sTILs in head and neck cancer than in any other cancer type ($\rho = 0.58$; Table~\ref{tab:correlations}).
In stomach cancer, where this correlation was weaker ($\rho = 0.28$), the hazard ratios for OS were lowest, although not significant, in the two inflamed molecular subtypes \citep{tcga_comprehensive_2014, derks_characterizing_2020}, Epstein--Barr virus-positive (0.38, 0.03--1.25) and MSI tumors (0.59, 0.17--1.18; Fig.~\ref{fig:spec_examples_c}).
In summary, both hot-spot scores such as microvessel density and average scores such as ours may thus be prognostically relevant, but in opposite directions, which remains to be tested in independent cohorts.

\subsection{Complementarity and Joint Prognostic Value}
\label{sec:multivariate}

\begin{figure}[htbp]
  \centering
  \includegraphics[width=\textwidth,height=0.80\textheight,keepaspectratio]{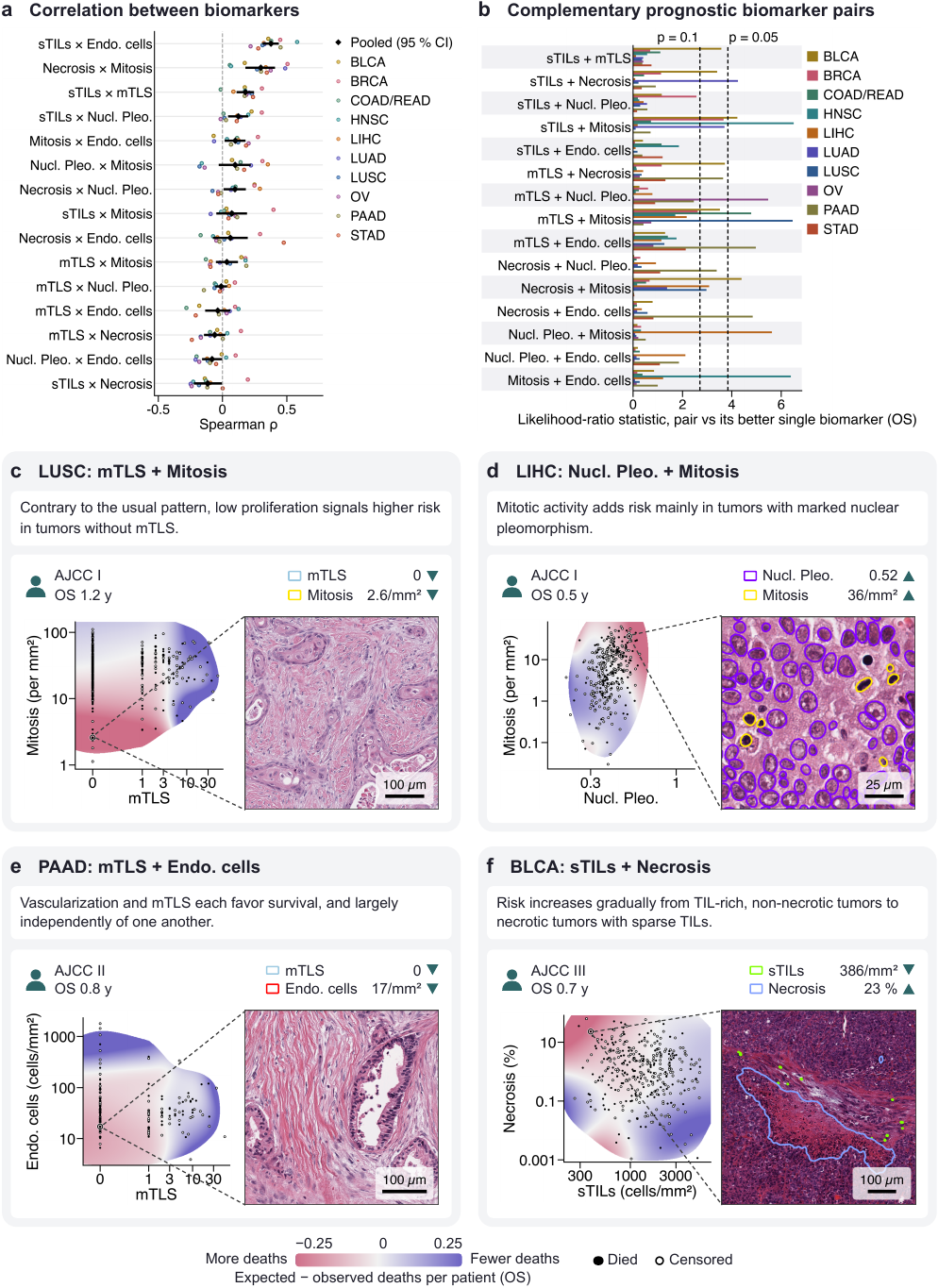}
  \caption{\textbf{Biomarker interactions and joint prognostic value.}
  (\textbf{a}) Spearman correlation between each pair of biomarkers, per cancer type (colored dots) and pooled across cancer types by a random-effects model (black diamonds, 95\% CI).
  (\textbf{b}) Likelihood-ratio statistic of the clinical model (age, sex, and stage) with a biomarker pair against the clinical model with the better of the two single biomarkers (OS); dashed lines mark $p=0.1$ and $p=0.05$, unadjusted for multiple testing.
  (\textbf{c--f}) Each panel shows one example patient with AJCC stage, OS, and two biomarker values (triangles: high or low within the cancer type).
  \textbf{Left:} residual map of expected minus observed deaths per patient under the clinical model, averaged with a Gaussian kernel over the standardized log axes. The ring marks an example patient who died, taken from a high-risk region.
  \textbf{Right:} region of the example patient's H\&E slide with HETA overlays for the two biomarkers.
  Regions were selected by a board-certified pathologist.\\
    Abbreviations: AJCC, American Joint Committee on Cancer; CI, confidence interval; OS, overall survival; TCGA project codes and biomarker abbreviations as in Fig.~\ref{fig:framework}.}
  \label{fig:4}
\end{figure}

Most histomorphological biomarkers have been studied individually (Section~\ref{sec:intro}), although a tumor and its microenvironment are shaped by several processes in parallel, such as immune response, proliferation, and blood supply.
A more complete description of a tumor therefore requires several biomarkers that complement each other.
Here, we examine whether our six biomarkers are correlated and whether a second biomarker adds prognostic information beyond the first, and we illustrate four such combinations (Fig.~\ref{fig:4}).

\subsubsection{Pairwise Analysis Across Cancer Types}
\label{sec:pairs}

\paragraph{Biomarkers are weakly correlated and add complementary prognostic information.}
The pooled Spearman correlations of all 15 biomarker pairs ranged from $-0.12$ to $0.38$ (Fig.~\ref{fig:4}a; Table~\ref{tab:correlations}), indicating that most biomarkers capture largely separate properties of the tumor.
Within individual cancer types, correlations ranged from $-0.28$ to $0.58$.
The strongest correlation was between sTILs and endothelial cells (0.38, and up to 0.58 in head and neck cancer), consistent with lymphocytes entering the tissue through small vessels and inflamed stroma being well vascularized.
Necrosis and mitosis were the second most strongly correlated pair (0.30), consistent with rapidly proliferating tumors outgrowing their blood supply.
sTILs and mTLS were weakly correlated (0.18), indicating that the number of mTLS does not merely reflect the degree of lymphocytic infiltration.
Mitosis and nuclear pleomorphism, the two cytological components of histological grade, correlated only at 0.10.
Biomarkers that were weakly correlated were also among those with additional prognostic information when combined.
We found that 11 combinations of prognostic biomarkers were significant ($p<0.05$) and 10 more were suggestive ($0.05\le p<0.10$) when tested against the better single biomarker (Fig.~\ref{fig:4}b; Table~\ref{tab:likelihood_ratio_pair_OS}).
These 11 were spread over 8 of the 10 cancer types, and all of them occurred where both biomarkers were prognostic individually, which was the case in 19 combinations (Table~\ref{tab:concordance}).
Among these 19, the two most strongly correlated pairs, sTILs and endothelial cells in head and neck cancer (0.58) and necrosis and mitosis in lung adenocarcinoma (0.49), added the least to each other ($p = 0.17$ and $0.24$).

\subsubsection{Four Examples of Biomarker Combinations Pointing to Potential High-Risk Tumor Subgroups}
\label{sec:subgroups}

The following four examples illustrate complementary pairs of biomarkers in lung squamous cell carcinoma, liver cancer, pancreatic cancer, and bladder cancer (Fig.~\ref{fig:4}c--f).
We chose these four pairs from the significant and suggestive results that together cover all six biomarkers and different patterns of complementarity across different cancer types.
For each pair of biomarkers, we describe which patients are characterized by the combination, show a high-risk example case, and relate the subgroup to the literature.
These subgroups are hypotheses to be tested in independent cohorts.

\paragraph{Low proliferation without mTLS marks high-risk patients in lung squamous cell carcinoma.}
Mitosis and mTLS yielded complementary information, with the second-largest statistic of all pairs (6.47; Fig.~\ref{fig:4}b).
Patients whose tumors showed low proliferation and no mTLS had a worse prognosis than the clinical baseline predicted (Fig.~\ref{fig:4}c).
As shown in Section~\ref{sec:mitosis}, fewer mitoses were associated with shorter survival in lung squamous cell carcinoma.
When this was first shown for Ki-67, \citet{warth_tumour_2014} hypothesized that fast tumor growth leads to necrosis, which in turn provokes a stronger anti-tumor immune response and thus longer survival.
In that case, we would expect mitosis to correlate with immune biomarkers, yet it was nearly uncorrelated with both mTLS ($\rho = 0.06$) and sTILs ($\rho = 0.05$; Table~\ref{tab:correlations}), and mitosis and mTLS each added information to the other.
Our data are thus more consistent with the alternative explanation that slowly proliferating squamous tumors are more aggressive, with a higher metastatic capacity, stronger epithelial--mesenchymal transition, and an immunosuppressive microenvironment \citep{yang_prognostic_2024}.
This marker combination may therefore identify a subgroup of slowly growing but aggressive tumors that lack a local immune response.

\paragraph{Co-occurrence of high mitosis and nuclear pleomorphism marks high-risk patients in liver cancer.}
Nuclear pleomorphism added information to mitosis counts (5.62; Fig.~\ref{fig:4}b), although the two were more strongly correlated than in any other cancer type ($\rho = 0.35$).
Patients with many mitoses and variable nuclei died more often than the clinical baseline predicted, whereas survival of patients with many mitoses but uniform nuclei matched the clinical baseline (Fig.~\ref{fig:4}d).
Nuclear grade and mitotic index have each been reported as independent predictors in hepatocellular carcinoma \citep{lauwers_prognostic_2002, ha_prognostic_2016, choi_prognostic_2025}, but their joint value has, to our knowledge, not been assessed. A recent AI-based analysis of a small cohort ($n=99$) of resected liver cancers found neither nuclear size variability nor mitotic figure density among its prognostic variables \citep{patil_deep_2025}.
The combination may identify high-risk patients with rapidly proliferating tumors that show marked nuclear atypia.

\paragraph{Low endothelial cell density without mTLS marks high-risk patients in pancreatic cancer.}
Endothelial cells and mTLS yielded complementary information (4.97; Fig.~\ref{fig:4}b).
Patients with either a well-vascularized stroma or mTLS survived longer than the clinical baseline predicted, and the excess deaths were concentrated in tumors with both few endothelial cells and no mTLS (Fig.~\ref{fig:4}e).
This complementarity is not obvious, as vascularization and immune infiltration have been reported to co-occur in pancreatic cancer.
In TCGA, tumors with high expression of the endothelial marker CD31 contained more T cells \citep{katsuta_pancreatic_2019}, and lymphoid structures have been found next to preserved vessels \citep{hiraoka_intratumoral_2015}.
Consistent with this, sTILs and endothelial cells were correlated at $\rho = 0.45$ in pancreatic cancer, one of the highest values among all cancer types (Fig.~\ref{fig:4}a).
mTLS, in contrast, were uncorrelated with endothelial cells ($\rho = -0.03$) and, unlike sTILs, added orthogonal prognostic information to them (Table~\ref{tab:likelihood_ratio_pair_OS}).
A well-vascularized stroma and mTLS may thus be two independent favorable markers that in combination improve patient risk stratification.

\paragraph{Low sTILs with extensive necrosis mark high-risk patients in muscle-invasive bladder cancer.}
sTILs and necrosis yielded complementary information with borderline significance (3.41, $p=0.065$; Fig.~\ref{fig:4}b).
Risk rose steadily from tumors with many sTILs and little necrosis to tumors with few sTILs and extensive necrosis (Fig.~\ref{fig:4}f).
Earlier studies that assessed an immune marker and necrosis found each related to survival individually.
When both biomarkers were analyzed together with clinical factors, both were associated with survival in 235 cystectomy specimens \citep{hodgson_tumour_2018} and in a radiotherapy trial cohort \citep{smith_low_2022}.
In 397 cystectomy patients, neither biomarker was prognostic once tumor stage and lymphovascular invasion were taken into account \citep{kollberg_molecular_2019}.
Our results suggest that the combination of immune infiltration and necrosis adds information to the clinical baseline and to sTILs alone.
The combination may point to a subgroup of high-risk patients with hypoxic tumors that lack an effective immune response.

\section{Discussion}
\label{sec:discussion}

The six HETA-derived biomarkers reproduced most of their established prognostic associations across ten cancer types.
Of the 60 biomarker-cancer type combinations, 23 were prognostic for overall survival beyond the clinical baseline, and most of them agreed with the effect direction expected from the literature (Section~\ref{sec:univariate}).
Agreement was complete for mTLS, sTILs, nuclear pleomorphism, and necrosis, whereas all four deviations concerned mitosis and endothelial cells, whose manual counterparts, the mitotic count and microvessel density, are assessed in hot spots rather than averaged over the whole slide or tumor region, as in our definitions.
Previous studies of automated H\&E readouts quantified one biomarker at a time \citep{saltz2018, abousamra_deep_2022, zhang_prediction_2025, vanrijthoven_multi-resolution_2024, chen_deep_2024, kalsnes_applicability_2026}, combined many features into composite or end-to-end risk scores \citep{chen2023ibris, amgad_population-level_2024, shen2025immune, wulczyn_deep_2020, chen_pan-cancer_2022}, or screened many features without prior expectations \citep{abel_ai_2024, bannier_histoatlas_2026}.
In contrast, we tested an initial, fixed set of established biomarkers against expectations derived from the literature for each cancer type.
Where the analyses overlap, our results largely agree with prior work, and where they differ, this is due to different biomarker definitions, as for sTILs in breast cancer (Section~\ref{sec:stils}).
Together with the orthogonal validation against molecular data (Section~\ref{sec:landscape}), these results complement the validation of the underlying models against pathologist annotations \citep{standvoss2026atlas} with an evaluation at the biomarker level.

The standardization of H\&E biomarkers has so far been limited on two levels.
First, their practical assessment is still largely manual: pathologists characterize selected regions rather than the whole slide, and their assessment can vary between observers \citep{klauschen_scoring_2018, denkert2016ringstudies, kos_pitfalls_2020}.
Second, many biomarkers lack a definition that applies across cancer types: there is no standard for TLS or for necrosis in carcinomas, TIL scoring is standardized mainly for breast cancer \citep{salgado_evaluation_2015}, and mitoses and microvessels are counted in hot spots \citep{elston1991grade, weidner1991angiogenesis}.
AI-based tissue profiling addresses the first limitation by characterizing the whole slide reproducibly.
To address the second, we deliberately started from a baseline definition of each biomarker (a count, density, area fraction, or coefficient of variation over the slide or tumor region), which we set a priori and applied identically across all cancer types.
Where these baselines deviated, the results point to the dimensions along which definitions differ, such as spatial focus (hot spot versus whole slide), location (invasive margin versus tumor core), category (TLS maturity, type of necrosis), and scale (continuous versus cut-off).
With HETA, such refinements can be explored systematically, which turns definitions into reproducible and testable biomarker hypotheses.
AI-based H\&E tissue profiling thus offers a viable route towards the standardization of H\&E biomarkers.

The direction and size of an effect depended on the cancer type, most clearly for mitosis, which was adverse in 2 cancer types and favorable in 4.
Pooled pan-cancer estimates would obscure such differences, so expectations and reference values need to be set per cancer type.
For some discordant results, we identified candidate explanations, such as treatment effects that TCGA cannot resolve (mitosis in bladder and head and neck cancer) or an inflamed stroma (endothelial cells in head and neck cancer), whereas the others remain hypotheses for follow-up.
The six biomarkers were only weakly correlated, and biomarker pairs added significant prognostic information in selected cancer types (Section~\ref{sec:multivariate}).
The patient subgroups these pairs point to, such as slowly proliferating lung squamous cell carcinomas without mTLS, are hypotheses for future validation in independent cohorts.

Our study has several limitations.
TCGA is a retrospective collection with incompletely recorded treatment and clinical covariates and short follow-up in some cancer types \citep{liu2018tcgacdr}.
We analyzed one diagnostic slide per patient, and our results have yet to be confirmed in independent hold-out cohorts.
We report unadjusted $p$-values and judge the evidence by the overall pattern.
Moreover, each biomarker enters the survival model as a single linear term, which can miss threshold effects in skewed distributions such as those of necrosis and mTLS.
Finally, the H\&E signal itself has inherent limitations: morphology alone cannot fully resolve the lineage and functional state of immune cells (e.g., T versus B cells), captures dividing cells only in mitosis rather than across the cell cycle, and reveals hypoxia only indirectly through necrosis.
Some H\&E-based readouts are therefore morphological proxies, which other data modalities can complement.

\section{Conclusion}
\label{sec:conclusion}

We derived six established histomorphological biomarkers based on the outputs of the H\&E tissue analysis platform HETA and validated them in 3,946 patients across ten TCGA cancer types.
The biomarkers reproduced most of their established prognostic associations, and those with a molecular counterpart correlated with molecular measurements of the same tumors.
Because HETA characterizes every slide completely and each definition is applied identically across cancer types, AI-based tissue profiling offers a viable route towards the standardization of H\&E biomarkers.
Our results extend the literature with evidence and a systematic analysis of each biomarker in each cancer type, and can be independently reproduced with the public OpenTME data and our code repository.
Moreover, combining standardized biomarkers can identify and characterize candidate patient subgroups with distinct prognosis in selected cancer types beyond individual biomarker capabilities.

As the scope and features of HETA grow, we will expand this initial set of standardized biomarkers.
Whereas this study took a pan-cancer perspective, HETA readouts also facilitate the in-depth exploration of refined, cancer-type-specific biomarker hypotheses, for example via agentic frameworks such as SPARK \citep{trost_agentic_2026}.
Future work will extend the prognostic evaluation to independent hold-out cohorts.
In addition, the predictive value of these biomarkers can be evaluated in treated cohorts.
More broadly, AI-based tissue profiling enables the standardized definition of histomorphological biomarkers and their systematic evaluation across cancer types at scale, shifting the bottleneck from image analysis to clinical validation.

\section*{Data and Code Availability}
\label{sec:data_code}

The analysis code, which operates directly on OpenTME, is available at \url{https://github.com/aignostics/heta-biomarkers}.
OpenTME v2.0 is available for non-commercial academic research on Hugging Face (\url{https://huggingface.co/datasets/Aignostics/OpenTME}) \citep{galama2026}.
Clinical data and endpoints are publicly available from the GDC \citep{heath2021gdc} and the TCGA Pan-Cancer Clinical Data Resource \citep{liu2018tcgacdr}, molecular subtypes, gene expression, and hypoxia scores from the TCGA PanCancer Atlas \citep{hoadley2018cellOfOrigin} via cBioPortal \citep{cerami_cbio_2012}, and subclonal genome fractions from the ABSOLUTE calls of the TCGA PanCancer Atlas \citep{taylor_genomic_2018}.

\section*{Acknowledgments}
\label{sec:acks}
We would like to thank the teams at Aignostics, the Department of Pathology at Charité – Universitätsmedizin Berlin, and the Department of Pathology at LMU Munich for their contributions to the development and validation of HETA.
We particularly thank Aignostics' ML Engineering and Backend teams for their support in building and operating the underlying infrastructure.
The results published here are in whole or part based upon data generated by the TCGA Research Network: \url{https://www.cancer.gov/tcga}.

\bibliographystyle{plainnat_etal}
\bibliography{references}

\begin{thebibliography}{182}
\providecommand{\natexlab}[1]{#1}
\providecommand{\url}[1]{\texttt{#1}}
\expandafter\ifx\csname urlstyle\endcsname\relax
  \providecommand{\doi}[1]{doi: #1}\else
  \providecommand{\doi}{doi: \begingroup \urlstyle{rm}\Url}\fi

\bibitem[Abel et~al.(2024)Abel, Jain, Rajan, Padigela, Leidal, Prakash,
  et~al.]{abel_ai_2024}
John Abel, Suyog Jain, Deepta Rajan, et~al.
\newblock {AI} powered quantification of nuclear morphology in cancers enables
  prediction of genome instability and prognosis.
\newblock \emph{npj Precision Oncology}, 8\penalty0 (1):\penalty0 134, 2024.
\newblock \doi{10.1038/s41698-024-00623-9}.

\bibitem[Abousamra et~al.(2022)Abousamra, Gupta, Hou, Batiste, Zhao, Shankar,
  et~al.]{abousamra_deep_2022}
Shahira Abousamra, Rajarsi Gupta, Le~Hou, et~al.
\newblock Deep Learning-Based Mapping of Tumor Infiltrating Lymphocytes in
  Whole Slide Images of 23 Types of Cancer.
\newblock \emph{Frontiers in Oncology}, 11:\penalty0 806603, 2022.
\newblock \doi{10.3389/fonc.2021.806603}.

\bibitem[Alber et~al.(2025)Alber, Tietz, Dippel, Milbich, Lesort, Korfiatis,
  Kr{\"u}gener, Cancer, Shah, M{\"o}llers, Seegerer, Carpen-Amarie, Standvoss,
  Dernbach, de~Jong, Schallenberg, Kunft, von Ankershoffen, Schaeferle, Duffy,
  Redlon, Jurmeister, Horst, Ruff, M{\"u}ller, Klauschen, and
  Norgan]{alber2025}
Maximilian Alber, Stephan Tietz, Jonas Dippel, et~al.
\newblock Atlas: {A} Novel Pathology Foundation Model by {M}ayo {C}linic,
  {C}harit\'e, and {A}ignostics.
\newblock \emph{arXiv preprint arXiv:2501.05409}, 2025.

\bibitem[Alber et~al.(2026)Alber, Milbich, Carpen-Amarie, Tietz, Dippel,
  Muttenthaler, Cancer, Benetti, Korfiatis, Eulig, L{\"u}scher, Wu, Hashimi,
  Dernbach, Schallenberg, Shah, Kr{\"u}gener, Jammoria, Matras, Duffy, Redlon,
  Jurmeister, Horst, Ruff, M{\"u}ller, Klauschen, and Norgan]{alber2026}
Maximilian Alber, Timo Milbich, Alexandra Carpen-Amarie, et~al.
\newblock Atlas 2 -- {F}oundation models for clinical deployment.
\newblock \emph{arXiv preprint arXiv:2601.05148}, 2026.

\bibitem[Amgad et~al.(2024)Amgad, Hodge, Elsebaie, Bodelon, Puvanesarajah,
  Gutman, Siziopikou, Goldstein, Gaudet, Teras, and
  Cooper]{amgad_population-level_2024}
Mohamed Amgad, James~M. Hodge, Maha A.~T. Elsebaie, et~al.
\newblock A population-level digital histologic biomarker for enhanced
  prognosis of invasive breast cancer.
\newblock \emph{Nature Medicine}, 30\penalty0 (1):\penalty0 85--97, 2024.
\newblock \doi{10.1038/s41591-023-02643-7}.

\bibitem[Anderson and Simon(2020)]{anderson_tumor_2020}
Nicole~M. Anderson and M.~Celeste Simon.
\newblock The tumor microenvironment.
\newblock \emph{Current Biology}, 30\penalty0 (16):\penalty0 R921--R925, 2020.
\newblock \doi{10.1016/j.cub.2020.06.081}.

\bibitem[Balachandran et~al.(2017)Balachandran, Łuksza, Zhao, Makarov, Moral,
  Remark, Herbst, Askan, Bhanot, Senbabaoglu, Wells, Cary, Grbovic-Huezo,
  Attiyeh, Medina, Zhang, Loo, Saglimbeni, Abu-Akeel, Zappasodi, Riaz,
  Smoragiewicz, Kelley, Basturk, Gönen, Levine, Allen, Fearon, Merad, Gnjatic,
  Iacobuzio-Donahue, Wolchok, DeMatteo, Chan, Greenbaum, Merghoub, Leach, and
  {Australian Pancreatic Cancer Genome
  Initiative}]{australian_pancreatic_cancer_genome_initiative_identification_2017}
Vinod~P. Balachandran, Marta Łuksza, Julia~N. Zhao, et~al.
\newblock Identification of unique neoantigen qualities in long-term survivors
  of pancreatic cancer.
\newblock \emph{Nature}, 551\penalty0 (7681):\penalty0 512--516, 2017.
\newblock \doi{10.1038/nature24462}.

\bibitem[Bannier(2026)]{bannier_histoatlas_2026}
Pierre-Antoine Bannier.
\newblock {HistoAtlas}: A Pan-Cancer Morphology Atlas Linking Histomics to
  Molecular Programs and Clinical Outcomes.
\newblock \emph{arXiv preprint arXiv:2603.16587}, 2026.

\bibitem[Bhandari et~al.(2019)Bhandari, Hoey, Liu, Lalonde, Ray, Livingstone,
  Lesurf, Shiah, Vujcic, Huang, Espiritu, Heisler, Yousif, Huang, Yamaguchi,
  Yao, Sabelnykova, Fraser, Chua, van~der Kwast, Liu, Boutros, and
  Bristow]{bhandari_molecular_2019}
Vinayak Bhandari, Christianne Hoey, Lydia~Y. Liu, et~al.
\newblock Molecular landmarks of tumor hypoxia across cancer types.
\newblock \emph{Nature Genetics}, 51\penalty0 (2):\penalty0 308--318, 2019.
\newblock \doi{10.1038/s41588-018-0318-2}.

\bibitem[Bochner et~al.(1995)Bochner, Cote, Weidner, Groshen, Chen, Skinner,
  et~al.]{bochner_angiogenesis_1995}
B.~H. Bochner, R.~J. Cote, N.~Weidner, et~al.
\newblock Angiogenesis in Bladder Cancer: Relationship Between Microvessel
  Density and Tumor Prognosis.
\newblock \emph{Journal of the National Cancer Institute}, 87\penalty0
  (21):\penalty0 1603--1612, 1995.
\newblock \doi{10.1093/jnci/87.21.1603}.

\bibitem[Bou-Nader et~al.(2020)Bou-Nader, Caruso, Donne, Celton-Morizur,
  Calderaro, Gentric, Cadoux, L'Hermitte, Klein, Guilbert, Albuquerque, Couchy,
  Paradis, Couty, Zucman-Rossi, and Desdouets]{bou-nader_polyploidy_2020}
M.~Bou-Nader, S.~Caruso, R.~Donne, et~al.
\newblock {Polyploidy spectrum: a new marker in HCC classification}.
\newblock \emph{Gut}, 69\penalty0 (2):\penalty0 355--364, 2020.
\newblock \doi{10.1136/gutjnl-2018-318021}.

\bibitem[Brambilla et~al.(2016)Brambilla, Le~Teuff, Marguet, Lantuejoul,
  Dunant, Graziano, Pirker, Douillard, Le~Chevalier, Filipits, Rosell, Kratzke,
  Popper, Soria, Shepherd, Seymour, and Tsao]{brambilla_prognostic_2016}
Elisabeth Brambilla, Gwénaël Le~Teuff, Sophie Marguet, et~al.
\newblock Prognostic Effect of Tumor Lymphocytic Infiltration in Resectable
  Non–Small-Cell Lung Cancer.
\newblock \emph{Journal of Clinical Oncology}, 34\penalty0 (11):\penalty0
  1223--1230, 2016.
\newblock \doi{10.1200/JCO.2015.63.0970}.

\bibitem[Burstein et~al.(2019)Burstein, Curigliano, Loibl, Dubsky, Gnant,
  Poortmans, Colleoni, Denkert, Piccart-Gebhart, Regan, Senn, Winer,
  Thurlimann, and {Members of the St. Gallen International Consensus Panel on
  the Primary Therapy of Early Breast Cancer
  2019}]{members_of_the_st_gallen_international_consensus_panel_on_the_primary_therapy_of_early_breast_cancer_2019_estimating_2019}
H.J. Burstein, G.~Curigliano, S.~Loibl, et~al.
\newblock Estimating the benefits of therapy for early-stage breast cancer: the
  St. Gallen International Consensus Guidelines for the primary therapy of
  early breast cancer 2019.
\newblock \emph{Annals of Oncology}, 30\penalty0 (10):\penalty0 1541--1557,
  2019.
\newblock \doi{10.1093/annonc/mdz235}.

\bibitem[Calderaro et~al.(2019)Calderaro, Petitprez, Becht, Laurent, Hirsch,
  Rousseau, et~al.]{calderaro_intra-tumoral_2019}
Julien Calderaro, Florent Petitprez, Etienne Becht, et~al.
\newblock Intra-tumoral tertiary lymphoid structures are associated with a low
  risk of early recurrence of hepatocellular carcinoma.
\newblock \emph{Journal of Hepatology}, 70\penalty0 (1):\penalty0 58--65, 2019.
\newblock \doi{10.1016/j.jhep.2018.09.003}.

\bibitem[Carstens et~al.(2017)Carstens, Correa De~Sampaio, Yang, Barua, Wang,
  Rao, Allison, {LeBleu}, and Kalluri]{carstens_spatial_2017}
Julienne~L. Carstens, Pedro Correa De~Sampaio, Dalu Yang, et~al.
\newblock Spatial computation of intratumoral T cells correlates with survival
  of patients with pancreatic cancer.
\newblock \emph{Nature Communications}, 8\penalty0 (1):\penalty0 15095, 2017.
\newblock \doi{10.1038/ncomms15095}.

\bibitem[Castino et~al.(2015)Castino, Cortese, Capretti, Serio, Di~Caro,
  Mineri, Magrini, Grizzi, Cappello, Novelli, Spaggiari, Roncalli, Ridolfi,
  Gavazzi, Zerbi, Allavena, and Marchesi]{castino_spatial_2015}
Giovanni~Francesco Castino, Nina Cortese, Giovanni Capretti, et~al.
\newblock Spatial distribution of B cells predicts prognosis in human
  pancreatic adenocarcinoma.
\newblock \emph{Oncoimmunology}, 5\penalty0 (4):\penalty0 e1085147, 2015.
\newblock \doi{10.1080/2162402X.2015.1085147}.

\bibitem[Cerami et~al.(2012)Cerami, Gao, Dogrusoz, Gross, Sumer, Aksoy,
  Jacobsen, Byrne, Heuer, Larsson, Antipin, Reva, Goldberg, Sander, and
  Schultz]{cerami_cbio_2012}
Ethan Cerami, Jianjiong Gao, Ugur Dogrusoz, et~al.
\newblock The {cBio} Cancer Genomics Portal: An Open Platform for Exploring
  Multidimensional Cancer Genomics Data.
\newblock \emph{Cancer Discovery}, 2\penalty0 (5):\penalty0 401--404, 2012.
\newblock \doi{10.1158/2159-8290.CD-12-0095}.

\bibitem[Chawla et~al.(2011)Chawla, Kim, Loevner, Hwang, Weinstein, Chalian,
  Quon, and Poptani]{chawla_prediction_2011}
Sanjeev Chawla, Sungheon Kim, Laurie~A. Loevner, et~al.
\newblock Prediction of Disease-Free Survival in Patients with Squamous Cell
  Carcinomas of the Head and Neck Using Dynamic Contrast-Enhanced {MR} Imaging.
\newblock \emph{American Journal of Neuroradiology}, 32\penalty0 (4):\penalty0
  778--784, 2011.
\newblock \doi{10.3174/ajnr.A2376}.

\bibitem[Chen et~al.(2026)Chen, Zhou, Zhou, Sun, Xu, Chen, Zhang, Pi, Gan, and
  Yang]{chen_tertiary_2026}
Kuifei Chen, Suna Zhou, Pin Zhou, et~al.
\newblock Tertiary Lymphoid Structures Predict Prognosis and Immune Checkpoint
  Inhibitor Efficacy in Lung Squamous Cell Carcinoma.
\newblock \emph{Immunology}, 177\penalty0 (1):\penalty0 109--118, 2026.
\newblock \doi{10.1111/imm.70027}.

\bibitem[Chen et~al.(2022)Chen, Lu, Williamson, Chen, Lipkova, Noor,
  et~al.]{chen_pan-cancer_2022}
Richard~J. Chen, Ming~Y. Lu, Drew F.~K. Williamson, et~al.
\newblock Pan-cancer integrative histology-genomic analysis via multimodal deep
  learning.
\newblock \emph{Cancer Cell}, 40\penalty0 (8):\penalty0 865--878.e6, 2022.
\newblock \doi{10.1016/j.ccell.2022.07.004}.

\bibitem[Chen et~al.(2024{\natexlab{a}})Chen, Ding, Lu, Williamson, Jaume,
  Song, Chen, Zhang, Shao, Shaban, Williams, Oldenburg, Weishaupt, Wang,
  Vaidya, Le, Gerber, Sahai, Williams, and Mahmood]{chen2024uni}
Richard~J. Chen, Tong Ding, Ming~Y. Lu, et~al.
\newblock Towards a general-purpose foundation model for computational
  pathology.
\newblock \emph{Nature Medicine}, 30\penalty0 (3):\penalty0 850--862,
  2024{\natexlab{a}}.
\newblock \doi{10.1038/s41591-024-02857-3}.

\bibitem[Chen et~al.(2023)Chen, Li, Janowczyk, Toro, Corredor, Whitney, Lu,
  Koyuncu, Mokhtari, Buzzy, Ganesan, Feldman, Fu, Corbin, Harbhajanka, Gilmore,
  Goldstein, Davidson, Desai, Parmar, and Madabhushi]{chen2023ibris}
Yuli Chen, Haojia Li, Andrew Janowczyk, et~al.
\newblock Computational pathology improves risk stratification of a multi-gene
  assay for early stage {ER+} breast cancer.
\newblock \emph{NPJ Breast Cancer}, 9\penalty0 (1):\penalty0 40, 2023.
\newblock \doi{10.1038/s41523-023-00545-y}.

\bibitem[Chen et~al.(2024{\natexlab{b}})Chen, Wang, Jin, Li, Jiang, Wang,
  et~al.]{chen_deep_2024}
Ziqiang Chen, Xiaobing Wang, Zelin Jin, et~al.
\newblock Deep learning on tertiary lymphoid structures in hematoxylin-eosin
  predicts cancer prognosis and immunotherapy response.
\newblock \emph{npj Precision Oncology}, 8\penalty0 (1):\penalty0 73,
  2024{\natexlab{b}}.
\newblock \doi{10.1038/s41698-024-00579-w}.

\bibitem[Cho et~al.(2026)Cho, Liu, Pei, Chen, Dai, Liu, Zhou, Bougouin,
  Serrano, Wani, Jadhav, Min, Hernandez, Lu, Zhang, Jiang, Shamsutdinova, Dai,
  Peng, Sinjab, Guerrero, Julio, Yu, Clark, Maru, Li, Futreal, Lee, Solis~Soto,
  Shang, Msaouel, Ajani, Beird, Jazaeri, Lazar, Sautes-Fridman, Fridman,
  Maitra, Kadara, Gao, Sharma, and Wang]{cho_pan-cancer_2026}
Kyung~Serk Cho, Yunhe Liu, Guangsheng Pei, et~al.
\newblock Pan-cancer spatial atlas of tertiary lymphoid structures.
\newblock \emph{Science}, 392\penalty0 (6801):\penalty0 eadz2742, 2026.
\newblock \doi{10.1126/science.adz2742}.

\bibitem[Choi et~al.(2025)Choi, Cho, Park, Koh, Park, Kim, Yang, and
  Ha]{choi_prognostic_2025}
S.~Choi, Y.~A. Cho, S.~Park, et~al.
\newblock {Prognostic Role of Mitotic Index in Hepatocellular Carcinoma:
  Potential Clinical Implications for Very Early Stage Disease}.
\newblock \emph{Journal of Hepatocellular Carcinoma}, 12:\penalty0 3077--3090,
  2025.
\newblock \doi{10.2147/JHC.S541099}.

\bibitem[Cordier et~al.(2026)Cordier, Hirsch, Caruso, Pan, Galy-Fauroux, Klein,
  De~La Cruz-Ojeda, Maille, Poupel, Imbeaud, Zucman-Rossi, Calderaro, and
  Desdouets]{cordier_intratumour_2026}
P.~Cordier, T.~Z. Hirsch, S.~Caruso, et~al.
\newblock {Intratumour ploidy heterogeneity and clonal evolution in
  hepatocellular carcinoma}.
\newblock \emph{Journal of Hepatology}, 84\penalty0 (4):\penalty0 776--792,
  2026.
\newblock \doi{10.1016/j.jhep.2025.11.015}.

\bibitem[Culpan et~al.(2022)Culpan, Iplikci, Kir, Cecikoglu, Atis, and
  Yildirim]{culpan_prognostic_2022}
Meftun Culpan, Ayberk Iplikci, Gozde Kir, et~al.
\newblock The prognostic impact of tumor necrosis in non-muscle invasive
  bladder cancer.
\newblock \emph{Revista da Associação Médica Brasileira}, 68:\penalty0
  1587--1592, 2022.
\newblock \doi{10.1590/1806-9282.20220812}.

\bibitem[Davidson-Pilon(2019)]{davidson2019lifelines}
Cameron Davidson-Pilon.
\newblock lifelines: survival analysis in {P}ython.
\newblock \emph{Journal of Open Source Software}, 4\penalty0 (40):\penalty0
  1317, 2019.
\newblock \doi{10.21105/joss.01317}.

\bibitem[Denkert et~al.(2016)Denkert, Wienert, Poterie, Loibl, Budczies, Badve,
  Bago-Horvath, Bane, Bedri, Brock, Chmielik, Christgen, Colpaert, Demaria,
  Van~den Eynden, Floris, Fox, Gao, Ingold~Heppner, Kim, Kos, Kreipe, Lakhani,
  Penault-Llorca, Pruneri, Radosevic-Robin, Rimm, Schnitt, Sinn, Sinn,
  Sirtaine, O'Toole, Viale, Van~de Vijver, de~Wind, von Minckwitz, Klauschen,
  Untch, Fasching, Reimer, Willard-Gallo, Michiels, Loi, and
  Salgado]{denkert2016ringstudies}
Carsten Denkert, Stephan Wienert, Audrey Poterie, et~al.
\newblock Standardized evaluation of tumor-infiltrating lymphocytes in breast
  cancer: results of the ring studies of the {International Immuno-Oncology
  Biomarker Working Group}.
\newblock \emph{Modern Pathology}, 29\penalty0 (10):\penalty0 1155--1164, 2016.

\bibitem[Denkert et~al.(2018)Denkert, Von~Minckwitz, Darb-Esfahani, Lederer,
  Heppner, Weber, Budczies, Huober, Klauschen, Furlanetto, Schmitt, Blohmer,
  Karn, Pfitzner, Kümmel, Engels, Schneeweiss, Hartmann, Noske, Fasching,
  Jackisch, Van~Mackelenbergh, Sinn, Schem, Hanusch, Untch, and
  Loibl]{denkert_tumour-infiltrating_2018}
Carsten Denkert, Gunter Von~Minckwitz, Silvia Darb-Esfahani, et~al.
\newblock Tumour-infiltrating lymphocytes and prognosis in different subtypes
  of breast cancer: a pooled analysis of 3771 patients treated with neoadjuvant
  therapy.
\newblock \emph{The Lancet Oncology}, 19\penalty0 (1):\penalty0 40--50, 2018.
\newblock \doi{10.1016/S1470-2045(17)30904-X}.

\bibitem[Derks et~al.(2020)Derks, de~Klerk, Xu, Fleitas, Liu, Liu, Dietlein,
  Margolis, Chiaravalli, Da~Silva, Ogino, Akarca, Freeman, Rodig, Hornick, van
  Allen, Li, Liu, Thorsson, and Bass]{derks_characterizing_2020}
S.~Derks, L.~K. de~Klerk, X.~Xu, et~al.
\newblock Characterizing diversity in the tumor-immune microenvironment of
  distinct subclasses of gastroesophageal adenocarcinomas.
\newblock \emph{Annals of Oncology}, 31\penalty0 (8):\penalty0 1011--1020,
  2020.
\newblock \doi{10.1016/j.annonc.2020.04.011}.

\bibitem[Des~Guetz et~al.(2006)Des~Guetz, Uzzan, Nicolas, Cucherat, Morere,
  Benamouzig, et~al.]{desguetz_microvessel_2006}
G.~Des~Guetz, B.~Uzzan, P.~Nicolas, et~al.
\newblock Microvessel density and {VEGF} expression are prognostic factors in
  colorectal cancer. {Meta-analysis} of the literature.
\newblock \emph{British Journal of Cancer}, 94\penalty0 (12):\penalty0
  1823--1832, 2006.
\newblock \doi{10.1038/sj.bjc.6603176}.

\bibitem[Dieu-Nosjean et~al.(2008)Dieu-Nosjean, Antoine, Danel, Heudes, Wislez,
  Poulot, Rabbe, Laurans, Tartour, de~Chaisemartin, Lebecque, Fridman, and
  Cadranel]{dieunosjean2008tls}
Marie-Caroline Dieu-Nosjean, Martine Antoine, Claire Danel, et~al.
\newblock Long-term survival for patients with non-small-cell lung cancer with
  intratumoral lymphoid structures.
\newblock \emph{Journal of Clinical Oncology}, 26\penalty0 (27):\penalty0
  4410--4417, 2008.
\newblock \doi{10.1200/JCO.2007.15.0284}.

\bibitem[Dippel et~al.(2024)Dippel, Feulner, Winterhoff, Milbich, Tietz,
  Schallenberg, Dernbach, Kunft, Heinke, Eich, Ribbat-Idel, Krupar, Anders,
  Preni{\ss}l, Jurmeister, Horst, Ruff, M{\"u}ller, Klauschen, and
  Alber]{dippel2024}
Jonas Dippel, Barbara Feulner, Tobias Winterhoff, et~al.
\newblock {RudolfV}: {A} Foundation Model by Pathologists for Pathologists.
\newblock \emph{arXiv preprint arXiv:2401.04079}, 2024.

\bibitem[Dong et~al.(2026)Dong, Zheng, Zhang, Li, Wang, and
  Zhang]{dong_validation_2026}
Qiu-jie Dong, Fang Zheng, Chun-lai Zhang, et~al.
\newblock Validation of intratumoral necrosis as a prognostic marker in {PDAC}:
  Correlation with pathological findings and preoperative {MDCT} assessment.
\newblock \emph{Cancer Treatment and Research Communications}, 49:\penalty0
  101372, 2026.
\newblock \doi{10.1016/j.ctarc.2026.101372}.

\bibitem[Dong et~al.(2020)Dong, Ma, Liu, Lu, and Liu]{dong_prognostic_2020}
Y.~Dong, G.~Ma, Y.~Liu, S.~Lu, and L.~Liu.
\newblock Prognostic Value of Microvessel Density in Head and Neck Squamous
  Cell Carcinoma: A Meta-Analysis.
\newblock \emph{Disease Markers}, 2020:\penalty0 8842795, 2020.
\newblock \doi{10.1155/2020/8842795}.

\bibitem[Du et~al.(2022)Du, Cai, Yin, Xiao, and Ji]{du_evaluating_2022}
Min Du, Yu-Meng Cai, Yu-Lei Yin, Li~Xiao, and Yuan Ji.
\newblock Evaluating tumor-infiltrating lymphocytes in hepatocellular carcinoma
  using hematoxylin and eosin-stained tumor sections.
\newblock \emph{World Journal of Clinical Cases}, 10\penalty0 (3):\penalty0
  856--869, 2022.
\newblock \doi{10.12998/wjcc.v10.i3.856}.

\bibitem[Duhig et~al.(2015)Duhig, Dettrick, Godbolt, Pauli, van Zwieten,
  Hansen, et~al.]{duhig_mitosis_2015}
E.~E. Duhig, A.~Dettrick, D.~B. Godbolt, et~al.
\newblock Mitosis trumps {T} stage and proposed {International Association for
  the Study of Lung Cancer/American Thoracic Society/European Respiratory
  Society} classification for prognostic value in resected stage 1 lung
  adenocarcinoma.
\newblock \emph{Journal of Thoracic Oncology}, 10\penalty0 (4):\penalty0
  673--681, 2015.
\newblock \doi{10.1097/JTO.0000000000000446}.

\bibitem[Edmondson and Steiner(1954)]{edmondson_primary_1954}
Hugh~A. Edmondson and Paul~E. Steiner.
\newblock Primary carcinoma of the liver: a study of 100 cases among 48,900
  necropsies.
\newblock \emph{Cancer}, 7\penalty0 (3):\penalty0 462--503, 1954.
\newblock
  \doi{10.1002/1097-0142(195405)7:3<462::AID-CNCR2820070308>3.0.CO;2-E}.

\bibitem[Elston and Ellis(1991)]{elston1991grade}
C.~W. Elston and I.~O. Ellis.
\newblock Pathological prognostic factors in breast cancer. {I}. The value of
  histological grade in breast cancer: experience from a large study with
  long-term follow-up.
\newblock \emph{Histopathology}, 19\penalty0 (5):\penalty0 403--410, 1991.
\newblock \doi{10.1111/j.1365-2559.1991.tb00229.x}.

\bibitem[Eskelinen et~al.(1991)Eskelinen, Lipponen, Marin, Haapasalo,
  M{\"a}kinen, Ahtola, et~al.]{eskelinen_prognostic_1991}
M.~Eskelinen, P.~Lipponen, S.~Marin, et~al.
\newblock Prognostic Factors in Human Pancreatic Cancer, with Special Reference
  to Quantitative Histology.
\newblock \emph{Scandinavian Journal of Gastroenterology}, 26\penalty0
  (5):\penalty0 483--490, 1991.
\newblock \doi{10.3109/00365529108998570}.

\bibitem[Esteva et~al.(2022)Esteva, Feng, van~der Wal, Huang, Simko, DeVries,
  et~al.]{esteva_prostate_2022}
Andre Esteva, Jean Feng, Douwe van~der Wal, et~al.
\newblock Prostate cancer therapy personalization via multi-modal deep learning
  on randomized phase {III} clinical trials.
\newblock \emph{npj Digital Medicine}, 5\penalty0 (1):\penalty0 71, 2022.
\newblock \doi{10.1038/s41746-022-00613-w}.

\bibitem[Eustace et~al.(2013)Eustace, Irlam, Taylor, Denley, Agrawal,
  Choudhury, Ryder, Ord, Harris, Rojas, Hoskin, and
  West]{eustace_necrosis_2013}
Amanda Eustace, Joely~J. Irlam, Janet Taylor, et~al.
\newblock Necrosis predicts benefit from hypoxia-modifying therapy in patients
  with high risk bladder cancer enrolled in a phase {III} randomised trial.
\newblock \emph{Radiotherapy and Oncology}, 108\penalty0 (1):\penalty0 40--47,
  2013.
\newblock \doi{10.1016/j.radonc.2013.05.017}.

\bibitem[Finkin et~al.(2015)Finkin, Yuan, Stein, Taniguchi, Weber, Unger,
  Browning, Goossens, Nakagawa, Gunasekaran, Schwartz, Kobayashi, Kumada,
  Berger, Pappo, Rajewsky, Hoshida, Karin, Heikenwalder, Ben-Neriah, and
  Pikarsky]{finkin_ectopic_2015}
Shlomi Finkin, Detian Yuan, Ilan Stein, et~al.
\newblock Ectopic lymphoid structures function as microniches for tumor
  progenitor cells in hepatocellular carcinoma.
\newblock \emph{Nature Immunology}, 16\penalty0 (12):\penalty0 1235--1244,
  2015.
\newblock \doi{10.1038/ni.3290}.

\bibitem[Freitas~de Morais et~al.(2026)Freitas~de Morais, da~Costa,
  M{\"a}kitie, Coletta, and Almangush]{freitasdemorais_prognostic_2026}
E.~Freitas~de Morais, B.~C. da~Costa, A.~M{\"a}kitie, R.~D. Coletta, and
  A.~Almangush.
\newblock The Prognostic Significance of Tertiary Lymphoid Structures in Head
  and Neck Cancers: A Systematic Review and Meta-Analysis.
\newblock \emph{Journal of Oral Pathology \& Medicine}, 55\penalty0
  (7):\penalty0 774--783, 2026.
\newblock \doi{10.1111/jop.70151}.

\bibitem[Fuchs et~al.(2020)Fuchs, Sioson, Sheen, Jafari-Nejad, Renaud, Andrici,
  Ahadi, Chou, and Gill]{fuchs_assessment_2020}
Talia~L. Fuchs, Loretta Sioson, Amy Sheen, et~al.
\newblock Assessment of Tumor-infiltrating Lymphocytes Using International
  {TILs} Working Group ({ITWG}) System Is a Strong Predictor of Overall
  Survival in Colorectal Carcinoma: A Study of 1034 Patients.
\newblock \emph{American Journal of Surgical Pathology}, 44\penalty0
  (4):\penalty0 536--544, 2020.
\newblock \doi{10.1097/PAS.0000000000001409}.

\bibitem[Galama et~al.(2026)Galama, Kozar-Gillan, Embacher, Dembo, B{\"o}hm,
  Ramberger, Ribbat-Idel, Krupar, Aumiller, H{\"a}gele, Standvoss, Erdmann,
  Pablos, Angelo, Schallenberg, Norgan, Matyas, M{\"u}ller, Alber, Ruff, and
  Klauschen]{galama2026}
Maaike Galama, Nina Kozar-Gillan, Christina Embacher, et~al.
\newblock {OpenTME}: An Open Dataset of {AI}-powered {H\&E} Tumor
  Microenvironment Profiles from {TCGA}.
\newblock \emph{arXiv preprint arXiv:2604.12075}, 2026.

\bibitem[Garbajs et~al.(2019)Garbajs, Strojan, and
  Surlan-Popovic]{garbajs_prognostic_2019}
Manca Garbajs, Primoz Strojan, and Katarina Surlan-Popovic.
\newblock Prognostic Role of Diffusion Weighted and Dynamic Contrast-Enhanced
  {MRI} in Loco-Regionally Advanced Head and Neck Cancer Treated with
  Concomitant Chemoradiotherapy.
\newblock \emph{Radiology and Oncology}, 53\penalty0 (1):\penalty0 39--48,
  2019.
\newblock \doi{10.2478/raon-2019-0010}.

\bibitem[Gilchrist et~al.(1993)Gilchrist, Gray, Fowble, Tormey, and
  Taylor]{gilchrist_tumor_1993}
K~W Gilchrist, R~Gray, B~Fowble, D~C Tormey, and S~G Taylor.
\newblock Tumor necrosis is a prognostic predictor for early recurrence and
  death in lymph node-positive breast cancer: a 10-year follow-up study of 728
  Eastern Cooperative Oncology Group patients.
\newblock \emph{Journal of Clinical Oncology}, 11\penalty0 (10):\penalty0
  1929--1935, 1993.
\newblock \doi{10.1200/JCO.1993.11.10.1929}.

\bibitem[Graham et~al.(2019)Graham, Vu, Raza, Azam, Tsang, Kwak, and
  Rajpoot]{graham2019}
Simon Graham, Quoc~Dang Vu, Shan E~Ahmed Raza, et~al.
\newblock {H}over-{N}et: Simultaneous Segmentation and Classification of Nuclei
  in Multi-Tissue Histology Images.
\newblock \emph{Medical Image Analysis}, 58:\penalty0 101563, 2019.

\bibitem[Guinney et~al.(2015)Guinney, Dienstmann, Wang, de~Reyni{\`e}s,
  Schlicker, Soneson, et~al.]{guinney_consensus_2015}
Justin Guinney, Rodrigo Dienstmann, Xin Wang, et~al.
\newblock The consensus molecular subtypes of colorectal cancer.
\newblock \emph{Nature Medicine}, 21\penalty0 (11):\penalty0 1350--1356, 2015.
\newblock \doi{10.1038/nm.3967}.

\bibitem[Ha et~al.(2016)Ha, Choi, Lee, and Park]{ha_prognostic_2016}
Sang~Yun Ha, Misun Choi, Taebum Lee, and Cheol-Keun Park.
\newblock The Prognostic Role of Mitotic Index in Hepatocellular Carcinoma
  Patients after Curative Hepatectomy.
\newblock \emph{Cancer Research and Treatment}, 48\penalty0 (1):\penalty0
  180--189, 2016.
\newblock \doi{10.4143/crt.2014.321}.

\bibitem[Hammerman et~al.(2012)Hammerman, Lawrence, Voet, Jing, Cibulskis,
  Sivachenko, Stojanov, McKenna, Lander, Gabriel, Getz, Sougnez, Imielinski,
  Helman, Hernandez, Pho, Meyerson, Chu, Chun, Mungall, Pleasance,
  Gordon~Robertson, Sipahimalani, Stoll, Balasundaram, Birol, Butterfield,
  Chuah, Coope, Corbett, Dhalla, Guin, He, Hirst, Hirst, Holt, Lee, Li, Mayo,
  Moore, Mungall, Ming~Nip, Olshen, Schein, Slobodan, Tam, Thiessen, Varhol,
  Zeng, Zhao, Jones, Marra, Saksena, Cherniack, Schumacher, Tabak, Carter, Pho,
  Nguyen, Onofrio, Crenshaw, Ardlie, Beroukhim, Winckler, Hammerman, Getz,
  Meyerson, Protopopov, Zhang, Hadjipanayis, Lee, Xi, Yang, Ren, Zhang, Shukla,
  Chen, Haseley, Lee, Chin, Park, Kucherlapati, Socci, Liang, Schultz, Borsu,
  Lash, Viale, Sander, Ladanyi, Todd~Auman, Hoadley, Wilkerson, Shi, Liquori,
  Meng, Li, Turman, Topal, Tan, Waring, Buda, Walsh, Jones, Mieczkowski, Singh,
  Wu, Gulabani, Dolina, Bodenheimer, Hoyle, Simons, Soloway, Mose, Jefferys,
  Balu, O’Connor, Prins, Liu, Chiang, Neil~Hayes, Perou, Cope, Danilova,
  Weisenberger, Maglinte, Pan, Van Den~Berg, Triche~Jr, Herman, Baylin, Laird,
  Getz, Noble, Voet, Saksena, Gehlenborg, DiCara, Zhang, Zhang, Wu,
  Yingchun~Liu, Lawrence, Zou, Sivachenko, Lin, Stojanov, Jing, Cho, Nazaire,
  Robinson, Thorvaldsdottir, Mesirov, Park, Chin, Schultz, Sinha, Ciriello,
  Cerami, Gross, Jacobsen, Gao, Arman~Aksoy, Weinhold, Ramirez, Taylor,
  Antipin, Reva, Shen, Mo, Seshan, Paik, Ladanyi, Sander, Akbani, Zhang, Broom,
  Casasent, Unruh, Wakefield, Craig~Cason, Baggerly, Weinstein, Haussler, Benz,
  Stuart, Zhu, Szeto, Scott, Yau, Ng, Goldstein, Waltman, Sokolov, Ellrott,
  Collisson, Zerbino, Wilks, Ma, Craft, Wilkerson, Todd~Auman, Hoadley, Du,
  Cabanski, Walter, Singh, Wu, Gulabani, Bodenheimer, Hoyle, Simons, Soloway,
  Mose, Jefferys, Balu, Marron, Liu, Wang, Liu, Prins, Neil~Hayes, Perou,
  Creighton, Zhang, Travis, Rekhtman, Yi, Aubry, Cheney, Dacic, Flieder,
  Funkhouser, Illei, Myers, Tsao, Penny, Mallery, Shelton, Hatfield, Morris,
  Yena, Shelton, Sherman, Paulauskis, Meyerson, Baylin, Govindan, Akbani,
  Azodo, Beer, Bose, Byers, Carbone, Chang, Chiang, Chu, Chun, Collisson, Cope,
  Creighton, Danilova, Ding, Getz, Hammerman, Neil~Hayes, Hernandez, Herman,
  Heymach, Ida, Imielinski, Johnson, Jurisica, Kaufman, Kosari, Kucherlapati,
  Kwiatkowski, Ladanyi, Lawrence, Maher, Mungall, Ng, Pao, {The Cancer Genome
  Atlas Research Network}, {Genome sequencing centres: Broad Institute},
  {Genome characterization centres: BC Cancer Agency}, {Broad Institute},
  {Brigham \& Women’s Hospital/Harvard Medical School}, {Memorial
  Sloan-Kettering Cancer Center (TCGA pilot phase only)}, {University of North
  Carolina at Chapel Hill}, {University of Southern California/Johns Hopkins},
  {Genome data analysis centres: Broad Institute}, {Memorial Sloan-Kettering
  Cancer Center}, {The University of Texas MD Anderson Cancer Center},
  {University of California Santa Cruz/Buck Institute}, {Baylor College of
  Medicine}, {Pathology committee}, {Biospecimen core resources: International
  Genomics Consortium}, and {Disease working
  group}]{hammerman_comprehensive_2012}
Peter~S. Hammerman, Michael~S. Lawrence, Douglas Voet, et~al.
\newblock Comprehensive genomic characterization of squamous cell lung cancers.
\newblock \emph{Nature}, 489\penalty0 (7417):\penalty0 519--525, 2012.
\newblock \doi{10.1038/nature11404}.

\bibitem[Hanahan and Weinberg(2011)]{hanahan_hallmarks_2011}
Douglas Hanahan and Robert~A. Weinberg.
\newblock Hallmarks of Cancer: The Next Generation.
\newblock \emph{Cell}, 144\penalty0 (5):\penalty0 646--674, 2011.
\newblock \doi{10.1016/j.cell.2011.02.013}.

\bibitem[Hao et~al.(2020)Hao, Yu, Zhang, An, and Xue]{hao_prognostic_2020}
J.~Hao, H.~Yu, T.~Zhang, R.~An, and Y.~Xue.
\newblock Prognostic impact of tumor-infiltrating lymphocytes in high grade
  serous ovarian cancer: a systematic review and meta-analysis.
\newblock \emph{Therapeutic Advances in Medical Oncology}, 12:\penalty0
  1758835920967241, 2020.
\newblock \doi{10.1177/1758835920967241}.

\bibitem[He et~al.(2015)He, Wang, and Zhao]{he_microvessel_2015}
L.~He, Q.~Wang, and X.~Zhao.
\newblock Microvessel Density as a Prognostic Factor in Ovarian Cancer: a
  Systematic Review and Meta-analysis.
\newblock \emph{Asian Pacific Journal of Cancer Prevention}, 16\penalty0
  (3):\penalty0 869--874, 2015.
\newblock \doi{10.7314/APJCP.2015.16.3.869}.

\bibitem[He et~al.(2020)He, Zhang, Liu, Chen, Xie, Peng, Zheng, Xu, Li, and
  Jiang]{he_high_2020}
Wenting He, Dachuan Zhang, Hong Liu, et~al.
\newblock The High Level of Tertiary Lymphoid Structure Is Correlated With
  Superior Survival in Patients With Advanced Gastric Cancer.
\newblock \emph{Frontiers in Oncology}, 10:\penalty0 980, 2020.
\newblock \doi{10.3389/fonc.2020.00980}.

\bibitem[Heath et~al.(2021)Heath, Ferretti, Agrawal, An, Angelakos, Arya,
  Bajari, Baqar, Barnowski, Burt, Catton, Chan, Chu, Cullion, Davidsen, Do,
  Dompierre, Ferguson, Fitzsimons, Ford, Fukuma, Gaheen, Ganji, Garcia, George,
  Gerhard, Gerthoffert, Gomez, Han, Hernandez, Issac, Jackson, Jensen, Joshi,
  Kadam, Khurana, Kim, Kraft, Li, Lichtenberg, Lodato, Lolla, Martinov,
  Mazzone, Miller, Miller, Miller, Miyauchi, Murphy, Nullet, Ogwara,
  Ortu{\~n}o, Pedrosa, Pham, Popov, Porter, Powell, Rademacher, Reid, Rich,
  Rogel, Sahni, Savage, Schmitt, Simmons, Sislow, Spring, Stein, Sullivan,
  Tang, Thiagarajan, Troyer, Wang, Wang, West, Wilmer, Wilson, Wu, Wysocki,
  Xiang, Yamada, Yang, Yu, Yung, Zenklusen, Zhang, Zhang, Zhao, Zubair, Staudt,
  and Grossman]{heath2021gdc}
Allison~P. Heath, Vincent Ferretti, Stuti Agrawal, et~al.
\newblock The {NCI} {Genomic} {Data} {Commons}.
\newblock \emph{Nature Genetics}, 53\penalty0 (3):\penalty0 257--262, March
  2021.
\newblock \doi{10.1038/s41588-021-00791-5}.

\bibitem[Hendry et~al.(2017{\natexlab{a}})Hendry, Salgado, Gevaert, Russell,
  John, Thapa, Christie, Van De~Vijver, Estrada, Gonzalez-Ericsson, Sanders,
  Solomon, Solinas, Van Den~Eynden, Allory, Preusser, Hainfellner, Pruneri,
  Vingiani, Fox, et~al.]{hendry_assessing_2017_part2}
Shona Hendry, Roberto Salgado, Thomas Gevaert, et~al.
\newblock Assessing tumor-infiltrating lymphocytes in solid tumors: a practical
  review for pathologists and proposal for a standardized method from the
  {International Immuno-Oncology Biomarkers Working Group}: Part 2.
\newblock \emph{Advances in Anatomic Pathology}, 24\penalty0 (6):\penalty0
  311--335, 2017{\natexlab{a}}.
\newblock \doi{10.1097/PAP.0000000000000161}.

\bibitem[Hendry et~al.(2017{\natexlab{b}})Hendry, Salgado, Gevaert, Russell,
  John, Thapa, Christie, Van De~Vijver, Estrada, Gonzalez-Ericsson, Sanders,
  Solomon, Solinas, Van Den~Eynden, Allory, Preusser, Hainfellner, Pruneri,
  Vingiani, Demaria, Symmans, Nuciforo, Comerma, Thompson, Lakhani, Kim,
  Schnitt, Colpaert, Sotiriou, Scherer, Ignatiadis, Badve, Pierce, Viale,
  Sirtaine, Penault-Llorca, Sugie, Fineberg, Paik, Srinivasan, Richardson,
  Wang, Chmielik, Brock, Johnson, Balko, Wienert, Bossuyt, Michiels, Ternes,
  Burchardi, Luen, Savas, Klauschen, Watson, Nelson, Criscitiello, O’Toole,
  Larsimont, De~Wind, Curigliano, André, Lacroix-Triki, Van De~Vijver, Rojo,
  Floris, Bedri, Sparano, Rimm, Nielsen, Kos, Hewitt, Singh, Farshid, Loibl,
  Allison, Tung, Adams, Willard-Gallo, Horlings, Gandhi, Moreira, Hirsch,
  Dieci, Urbanowicz, Brcic, Korski, Gaire, Koeppen, Lo, Giltnane, Rebelatto,
  Steele, Zha, Emancipator, Juco, Denkert, Reis-Filho, Loi, and
  Fox]{hendry_assessing_2017}
Shona Hendry, Roberto Salgado, Thomas Gevaert, et~al.
\newblock Assessing Tumor-infiltrating Lymphocytes in Solid Tumors: A Practical
  Review for Pathologists and Proposal for a Standardized Method From the
  International Immunooncology Biomarkers Working Group: Part 1: Assessing the
  Host Immune Response, {TILs} in Invasive Breast Carcinoma and Ductal
  Carcinoma In Situ, Metastatic Tumor Deposits and Areas for Further Research.
\newblock \emph{Advances in Anatomic Pathology}, 24\penalty0 (5):\penalty0
  235--251, 2017{\natexlab{b}}.
\newblock \doi{10.1097/PAP.0000000000000162}.

\bibitem[Hiraoka et~al.(2010)Hiraoka, Ino, Sekine, Tsuda, Shimada, Kosuge,
  Zavada, Yoshida, Yamada, Koyama, and Kanai]{hiraoka_tumour_2010}
N.~Hiraoka, Y.~Ino, S.~Sekine, et~al.
\newblock Tumour necrosis is a postoperative prognostic marker for pancreatic
  cancer patients with a high interobserver reproducibility in histological
  evaluation.
\newblock \emph{British Journal of Cancer}, 103\penalty0 (7):\penalty0
  1057--1065, 2010.
\newblock \doi{10.1038/sj.bjc.6605854}.

\bibitem[Hiraoka et~al.(2015)Hiraoka, Ino, Yamazaki-Itoh, Kanai, Kosuge, and
  Shimada]{hiraoka_intratumoral_2015}
N.~Hiraoka, Y.~Ino, R.~Yamazaki-Itoh, et~al.
\newblock {Intratumoral tertiary lymphoid organ is a favourable prognosticator
  in patients with pancreatic cancer}.
\newblock \emph{British Journal of Cancer}, 112\penalty0 (11):\penalty0
  1782--1790, 2015.
\newblock \doi{10.1038/bjc.2015.145}.

\bibitem[Hoadley et~al.(2018)Hoadley, Yau, Hinoue, Wolf, Lazar, Drill, Shen,
  Taylor, Cherniack, Thorsson, Akbani, Bowlby, Wong, Wiznerowicz, Sanchez-Vega,
  Robertson, Schneider, Lawrence, Noushmehr, Malta, Caesar-Johnson, Demchok,
  Felau, Kasapi, Ferguson, Hutter, Sofia, Tarnuzzer, Wang, Yang, Zenklusen,
  Zhang, Chudamani, Liu, Lolla, Naresh, Pihl, Sun, Wan, Wu, Cho, DeFreitas,
  Frazer, Gehlenborg, Getz, Heiman, Kim, Lawrence, Lin, Meier, Noble, Saksena,
  Voet, Zhang, Bernard, Chambwe, Dhankani, Knijnenburg, Kramer, Leinonen, Liu,
  Miller, Reynolds, Shmulevich, Thorsson, Zhang, Akbani, Broom, Hegde, Ju,
  Kanchi, Korkut, Li, Liang, Ling, Liu, Lu, Mills, Ng, Rao, Ryan, Wang,
  Weinstein, Zhang, Abeshouse, Armenia, Chakravarty, Chatila, de~Bruijn, Gao,
  Gross, Heins, Kundra, La, Ladanyi, Luna, Nissan, Ochoa, Phillips, Reznik,
  Sanchez-Vega, Sander, Schultz, Sheridan, Sumer, Sun, Taylor, Wang, Zhang,
  Anur, Peto, Spellman, Benz, Stuart, Wong, Yau, Hayes, Parker, Wilkerson,
  Ally, Balasundaram, Bowlby, Brooks, Carlsen, Chuah, Dhalla, Holt, Jones,
  Kasaian, Lee, Ma, Marra, Mayo, Moore, Mungall, Mungall, Robertson, Sadeghi,
  Schein, Sipahimalani, Tam, Thiessen, Tse, Wong, Berger, Beroukhim, Cherniack,
  Cibulskis, Gabriel, Gao, Ha, Meyerson, Schumacher, Shih, Kucherlapati,
  Kucherlapati, Baylin, Cope, Danilova, Bootwalla, Lai, Maglinte, Van Den~Berg,
  Weisenberger, Auman, Balu, Bodenheimer, Fan, Hoadley, Hoyle, Jefferys, Jones,
  Meng, Mieczkowski, Mose, Perou, Perou, Roach, Shi, Simons, Skelly, Soloway,
  Tan, Veluvolu, Fan, Hinoue, Laird, Shen, Zhou, Bellair, Chang, Covington,
  Creighton, Dinh, Doddapaneni, Donehower, Drummond, Gibbs, Glenn, Hale, Han,
  Hu, Korchina, Lee, Lewis, Li, Liu, Morgan, Morton, Muzny, Santibanez, Sheth,
  Shinbrot, Wang, Wang, Wheeler, Xi, Zhao, Hess, Appelbaum, Bailey, Cordes,
  Ding, Fronick, Fulton, Fulton, Kandoth, Mardis, McLellan, Miller, Schmidt,
  Wilson, Crain, Curley, Gardner, Lau, Mallery, Morris, Paulauskis, Penny,
  Shelton, Shelton, Sherman, Thompson, Yena, Bowen, Gastier-Foster, Gerken,
  Leraas, Lichtenberg, Ramirez, Wise, Zmuda, Corcoran, Costello, Hovens,
  Carvalho, de~Carvalho, Fregnani, Longatto-Filho, Reis, Scapulatempo-Neto,
  Silveira, Vidal, Burnette, Eschbacher, Hermes, Noss, Singh, Anderson, Castro,
  Ittmann, Huntsman, Kohl, Le, Thorp, Andry, Duffy, Lyadov, Paklina, Setdikova,
  Shabunin, Tavobilov, McPherson, Warnick, Berkowitz, Cramer, Feltmate,
  Horowitz, Kibel, Muto, Raut, Malykh, Barnholtz-Sloan, Barrett, Devine, Fulop,
  Ostrom, Shimmel, Wolinsky, Sloan, De~Rose, Giuliante, Goodman, Karlan,
  Hagedorn, Eckman, Harr, Myers, Tucker, Zach, Deyarmin, Hu, Kvecher, Larson,
  Mural, Somiari, Vicha, Zelinka, Bennett, Iacocca, Rabeno, Swanson, Latour,
  Lacombe, T{\^e}tu, Bergeron, McGraw, Staugaitis, Chabot, Hibshoosh,
  Sepulveda, Su, Wang, Potapova, Voronina, Desjardins, Mariani, Roman-Roman,
  Sastre, Stern, Cheng, Signoretti, Berchuck, Bigner, Lipp, Marks, McCall,
  McLendon, Secord, Sharp, Behera, Brat, Chen, Delman, Force, Khuri, Magliocca,
  Maithel, Olson, Owonikoko, Pickens, Ramalingam, Shin, Sica, Van~Meir, Zhang,
  Eijckenboom, Gillis, Korpershoek, Looijenga, Oosterhuis, Stoop, van Kessel,
  Zwarthoff, Calatozzolo, Cuppini, Cuzzubbo, DiMeco, Finocchiaro, Mattei,
  Perin, Pollo, Chen, Houck, Lohavanichbutr, Hartmann, Stoehr, Stoehr, Taubert,
  Wach, Wullich, Kycler, Murawa, Wiznerowicz, Chung, Edenfield, Martin, Baudin,
  Bubley, Bueno, De~Rienzo, Richards, Kalkanis, Mikkelsen, Noushmehr, Scarpace,
  Girard, Aymerich, Campo, Gin{\'e}, Guillermo, Van~Bang, Hanh, Phu, Tang,
  Colman, Evason, Dottino, Martignetti, Gabra, Juhl, Akeredolu, Stepa, Hoon,
  Ahn, Kang, Beuschlein, Breggia, Birrer, Bell, Borad, Bryce, Castle, Chandan,
  Cheville, Copland, Farnell, Flotte, Giama, Ho, Kendrick, Kocher, Kopp, Moser,
  Nagorney, O'Brien, O'Neill, Patel, Petersen, Que, Rivera, Roberts,
  Smallridge, Smyrk, Stanton, Thompson, Torbenson, Yang, Zhang, Brimo, Ajani,
  Gonzalez, Behrens, Bondaruk, Broaddus, Czerniak, Esmaeli, Fujimoto,
  Gershenwald, Guo, Lazar, Logothetis, Meric-Bernstam, Moran, Ramondetta, Rice,
  Sood, Tamboli, Thompson, Troncoso, Tsao, Wistuba, Carter, Haydu, Hersey,
  Jakrot, Kakavand, Kefford, Lee, Long, Mann, Quinn, Saw, Scolyer, Shannon,
  Spillane, Stretch, Synott, Thompson, Wilmott, Al-Ahmadie, Chan, Ghossein,
  Gopalan, Levine, Reuter, Singer, Singh, Tien, Broudy, Mirsaidi, Nair,
  Drwiega, Miller, Smith, Zaren, Park, Hung, Kebebew, Linehan, Metwalli, Pacak,
  Pinto, Schiffman, Schmidt, Vocke, Wentzensen, Worrell, Yang, Moncrieff,
  Goparaju, Melamed, Pass, Botnariuc, Caraman, Cernat, Chemencedji, Clipca,
  Doruc, Gorincioi, Mura, Pirtac, Stancul, Tcaciuc, Albert, Alexopoulou,
  Arnaout, Bartlett, Engel, Gilbert, Parfitt, Sekhon, Thomas, Rassl, Rintoul,
  Bifulco, Tamakawa, Urba, Hayward, Timmers, Antenucci, Facciolo, Grazi,
  Marino, Merola, de~Krijger, Gimenez-Roqueplo, Pich{\'e}, Chevalier,
  McKercher, Birsoy, Barnett, Brewer, Farver, Naska, Pennell, Raymond,
  Schilero, Smolenski, Williams, Morrison, Borgia, Liptay, Pool, Seder, Junker,
  Omberg, Dinkin, Manikhas, Alvaro, Bragazzi, Cardinale, Carpino, Gaudio,
  Chesla, Cottingham, Dubina, Moiseenko, Dhanasekaran, Becker, Janssen,
  Slotta-Huspenina, Abdel-Rahman, Aziz, Bell, Cebulla, Davis, Duell, Elder,
  Hilty, Kumar, Lang, Lehman, Mandt, Nguyen, Pilarski, Rai, Schoenfield,
  Senecal, Wakely, Hansen, Lechan, Powers, Tischler, Grizzle, Sexton, Kastl,
  Henderson, Porten, Waldmann, Fassnacht, Asa, Schadendorf, Couce, Graefen,
  Huland, Sauter, Schlomm, Simon, Tennstedt, Olabode, Nelson, Bathe, Carroll,
  Chan, Disaia, Glenn, Kelley, Landen, Phillips, Prados, Simko, Smith-McCune,
  VandenBerg, Roggin, Fehrenbach, Kendler, Sifri, Steele, Jimeno, Carey,
  Forgie, Mannelli, Carney, Hernandez, Campos, Herold-Mende, Jungk, Unterberg,
  von Deimling, Bossler, Galbraith, Jacobus, Knudson, Knutson, Ma, Milhem,
  Sigmund, Godwin, Madan, Rosenthal, Adebamowo, Adebamowo, Boussioutas, Beer,
  Giordano, Mes-Masson, Saad, Bocklage, Landrum, Mannel, Moore, Moxley,
  Postier, Walker, Zuna, Feldman, Valdivieso, Dhir, Luketich, Pinero,
  Quintero-Aguilo, Carlotti, Dos~Santos, Kemp, Sankarankuty, Tirapelli, Catto,
  Agnew, Swisher, Creaney, Robinson, Shelley, Godwin, Kendall, Shipman,
  Bradford, Carey, Haddad, Moyer, Peterson, Prince, Rozek, Wolf, Bowman, Fong,
  Yang, Korst, Rathmell, Fantacone-Campbell, Hooke, Kovatich, Shriver,
  DiPersio, Drake, Govindan, Heath, Ley, Van~Tine, Westervelt, Rubin, Lee,
  Aredes, Mariamidze, Stuart, Benz, and Laird]{hoadley2018cellOfOrigin}
Katherine~A. Hoadley, Christina Yau, Toshinori Hinoue, et~al.
\newblock Cell-of-Origin Patterns Dominate the Molecular Classification of
  10,000 Tumors from 33 Types of Cancer.
\newblock \emph{Cell}, 173\penalty0 (2):\penalty0 291--304.e6, April 2018.
\newblock \doi{10.1016/j.cell.2018.03.022}.

\bibitem[Hodgson et~al.(2018)Hodgson, Xu, Satkunasivam, and
  Downes]{hodgson_tumour_2018}
A.~Hodgson, B.~Xu, R.~Satkunasivam, and M.~R. Downes.
\newblock {Tumour front inflammation and necrosis are independent prognostic
  predictors in high-grade urothelial carcinoma of the bladder}.
\newblock \emph{Journal of Clinical Pathology}, 71\penalty0 (2):\penalty0
  154--160, 2018.
\newblock \doi{10.1136/jclinpath-2017-204562}.

\bibitem[Hong et~al.(2017)Hong, Ko, and Pyo]{hong_clinicopathological_2017}
Won~Gi Hong, Young~San Ko, and Jung-Soo Pyo.
\newblock Clinicopathological significance and prognostic role of microvessel
  density in gastric cancer: A meta-analysis.
\newblock \emph{Pathology -- Research and Practice}, 213\penalty0
  (12):\penalty0 1459--1463, 2017.
\newblock \doi{10.1016/j.prp.2017.11.001}.

\bibitem[H{\"o}rst et~al.(2024)H{\"o}rst, Rempe, Heine, Seibold, Keyl, Baldini,
  Ugurel, Siveke, Gr{\"u}nwald, Egger, and Kleesiek]{horst2024cellvit}
Fabian H{\"o}rst, Moritz Rempe, Lukas Heine, et~al.
\newblock {CellViT}: Vision Transformers for Precise Cell Segmentation and
  Classification.
\newblock \emph{Medical Image Analysis}, 94:\penalty0 103143, 2024.
\newblock \doi{10.1016/j.media.2024.103143}.

\bibitem[Hu et~al.(2024)Hu, Li, Yang, Zhou, Du, and Jiang]{hu_prognostic_2024}
Lingbo Hu, Xuemei Li, Changhong Yang, et~al.
\newblock Prognostic value of tertiary lymphoid structures in hepatocellular
  carcinoma: a meta-analysis and systematic review.
\newblock \emph{Frontiers in Immunology}, 15, 2024.
\newblock \doi{10.3389/fimmu.2024.1390938}.

\bibitem[Huang et~al.(2022)Huang, Lin, Huang, Yu, Tang, Tsai,
  et~al.]{huang_vessels_2022}
Chun-Wei Huang, Sey-En Lin, Song-Fong Huang, et~al.
\newblock The Vessels That Encapsulate Tumor Clusters ({VETC}) Pattern Is a
  Poor Prognosis Factor in Patients with Hepatocellular Carcinoma: An Analysis
  of Microvessel Density.
\newblock \emph{Cancers}, 14\penalty0 (21):\penalty0 5428, 2022.
\newblock \doi{10.3390/cancers14215428}.

\bibitem[Huang et~al.(2014)Huang, Ma, Chen, Liu, Zhang, Minmin,
  et~al.]{huang_microvessel_2014}
Juan Huang, Xuelei Ma, Xiangjun Chen, et~al.
\newblock Microvessel density as a prognostic factor in bladder cancer: A
  systematic review of literature and meta-analysis.
\newblock \emph{Cancer Biomarkers}, 14\penalty0 (6):\penalty0 505--514, 2014.
\newblock \doi{10.3233/CBM-140417}.

\bibitem[Hwang et~al.(2019)Hwang, Lee, Lee, Kim, Suh, Kwon, and
  Choi]{hwang_stromal_2019}
Chungsu Hwang, So~Jung Lee, Jung~Hee Lee, et~al.
\newblock Stromal tumor-infiltrating lymphocytes evaluated on H\&E-stained
  slides are an independent prognostic factor in epithelial ovarian cancer and
  ovarian serous carcinoma.
\newblock \emph{Oncology Letters}, 17\penalty0 (5):\penalty0 4557--4565, 2019.
\newblock \doi{10.3892/ol.2019.10095}.

\bibitem[Idos et~al.(2020)Idos, Kwok, Bonthala, Kysh, Gruber, and
  Qu]{idos_prognostic_2020}
Gregory~E. Idos, Janet Kwok, Nirupama Bonthala, et~al.
\newblock The Prognostic Implications of Tumor Infiltrating Lymphocytes in
  Colorectal Cancer: A Systematic Review and Meta-Analysis.
\newblock \emph{Scientific Reports}, 10\penalty0 (1):\penalty0 3360, 2020.
\newblock \doi{10.1038/s41598-020-60255-4}.

\bibitem[Iseki et~al.(2018)Iseki, Shibutani, Maeda, Nagahara, Fukuoka,
  Matsutani, Kashiwagi, Tanaka, Hirakawa, and Ohira]{iseki_new_2018}
Yasuhito Iseki, Masatsune Shibutani, Kiyoshi Maeda, et~al.
\newblock A new method for evaluating tumor-infiltrating lymphocytes ({TILs})
  in colorectal cancer using hematoxylin and eosin ({H-E})-stained tumor
  sections.
\newblock \emph{PLOS ONE}, 13\penalty0 (4):\penalty0 e0192744, 2018.
\newblock \doi{10.1371/journal.pone.0192744}.

\bibitem[Jain(2005)]{jain_normalization_2005}
Rakesh~K. Jain.
\newblock Normalization of Tumor Vasculature: An Emerging Concept in
  Antiangiogenic Therapy.
\newblock \emph{Science}, 307\penalty0 (5706):\penalty0 58--62, 2005.
\newblock \doi{10.1126/science.1104819}.

\bibitem[Jiang et~al.(2018)Jiang, Zhang, Hu, Li, Yu, Zhao, Ye, Deng, Mou, Cai,
  Zhou, Liu, Chen, Li, and Qi]{jiang_immunoscore_2018}
Yuming Jiang, Qi~Zhang, Yanfeng Hu, et~al.
\newblock {ImmunoScore} Signature: A Prognostic and Predictive Tool in Gastric
  Cancer.
\newblock \emph{Annals of Surgery}, 267\penalty0 (3):\penalty0 504--513, 2018.
\newblock \doi{10.1097/SLA.0000000000002116}.

\bibitem[Kadota et~al.(2012)Kadota, Suzuki, Kachala, Zabor, Sima, Moreira,
  et~al.]{kadota_grading_2012}
Kyuichi Kadota, Kei Suzuki, Stefan~S. Kachala, et~al.
\newblock A grading system combining architectural features and mitotic count
  predicts recurrence in stage {I} lung adenocarcinoma.
\newblock \emph{Modern Pathology}, 25\penalty0 (8):\penalty0 1117--1127, 2012.
\newblock \doi{10.1038/modpathol.2012.58}.

\bibitem[Kadota et~al.(2014)Kadota, Nitadori, Woo, Sima, Finley, Rusch,
  Adusumilli, and Travis]{kadota_comprehensive_2014}
Kyuichi Kadota, Jun-ichi Nitadori, Kaitlin~M. Woo, et~al.
\newblock Comprehensive Pathological Analyses in Lung Squamous Cell Carcinoma:
  Single Cell Invasion, Nuclear Diameter, and Tumor Budding Are Independent
  Prognostic Factors for Worse Outcomes.
\newblock \emph{Journal of Thoracic Oncology}, 9\penalty0 (8):\penalty0
  1126--1139, 2014.
\newblock \doi{10.1097/JTO.0000000000000253}.

\bibitem[Kahn et~al.(2021)Kahn, Lucas, Alur, Wengyn, Schwartz, Li, Sun, Maurer,
  Olive, Faryabi, and Stanger]{kahn_vascular_2021}
Benjamin~M. Kahn, Alfredo Lucas, Rohan~G. Alur, et~al.
\newblock The vascular landscape of human cancer.
\newblock \emph{The Journal of Clinical Investigation}, 131\penalty0
  (2):\penalty0 e136655, 2021.
\newblock \doi{10.1172/JCI136655}.

\bibitem[Kalluri(2016)]{kalluri_biology_2016}
Raghu Kalluri.
\newblock The biology and function of fibroblasts in cancer.
\newblock \emph{Nature Reviews Cancer}, 16\penalty0 (9):\penalty0 582--598,
  2016.
\newblock \doi{10.1038/nrc.2016.73}.

\bibitem[Kalsnes et~al.(2026)Kalsnes, Isaksen, Julb{\o}, Pradhan, Kleppe,
  De~Raedt, et~al.]{kalsnes_applicability_2026}
Joakim Kalsnes, Maria~X. Isaksen, Frida Julb{\o}, et~al.
\newblock Applicability of mitotic figure counting by deep learning: a
  development and pan-cancer validation study.
\newblock \emph{FEBS Open Bio}, 16\penalty0 (7):\penalty0 1259--1270, 2026.
\newblock \doi{10.1002/2211-5463.70210}.

\bibitem[Kameda et~al.(2026)Kameda, Woo, Matsumura, Sawazumi, Arai, Okudela,
  and Saito]{kameda_prognostic_2026}
Y.~Kameda, T.~Woo, M.~Matsumura, et~al.
\newblock {Prognostic Value of Histology-specific Ki-67 Labeling Index Cutoffs
  in Stage I-III Non-small Cell Lung Cancer}.
\newblock \emph{In Vivo}, 40\penalty0 (6):\penalty0 3775--3791, 2026.
\newblock \doi{10.21873/invivo.14514}.

\bibitem[Kastinen et~al.(2024)Kastinen, Sirniö, Elomaa, Äijälä,
  Karjalainen, Tapiainen, Pohjanen, Kemppainen, Sliashynskaya, Ahtiainen,
  Rintala, Meriläinen, Rautio, Saarnio, Mattila, Lindgren, Wirta, Helminen,
  Seppälä, Böhm, Mecklin, Tuomisto, Mäkinen, and
  Väyrynen]{kastinen_establishing_2024}
Meeri Kastinen, Päivi Sirniö, Hanna Elomaa, et~al.
\newblock Establishing Criteria for Tumor Necrosis as Prognostic Indicator in
  Colorectal Cancer.
\newblock \emph{The American Journal of Surgical Pathology}, 48\penalty0
  (10):\penalty0 1284--1292, 2024.
\newblock \doi{10.1097/PAS.0000000000002286}.

\bibitem[Katsuta et~al.(2019)Katsuta, Qi, Peng, Hochwald, Yan, and
  Takabe]{katsuta_pancreatic_2019}
Eriko Katsuta, Qianya Qi, Xuan Peng, et~al.
\newblock Pancreatic adenocarcinomas with mature blood vessels have better
  overall survival.
\newblock \emph{Scientific Reports}, 9\penalty0 (1):\penalty0 1310, 2019.
\newblock \doi{10.1038/s41598-018-37909-5}.

\bibitem[Kemi et~al.(2023)Kemi, Ylitalo, Väyrynen, Helminen, Junttila, Mrena,
  Böhm, and Kauppila]{kemi_tertiary_2023}
Niko Kemi, Olli Ylitalo, Juha~P. Väyrynen, et~al.
\newblock Tertiary lymphoid structures and gastric cancer prognosis.
\newblock \emph{Apmis}, 131\penalty0 (1):\penalty0 19--25, 2023.
\newblock \doi{10.1111/apm.13277}.

\bibitem[Kinker et~al.(2023)Kinker, Vitiello, Diniz, Cabral-Piccin, Pereira,
  Carvalho, Ferreira, Chaves, Rondinelli, Gusm{\~a}o, Defelicibus, Dos~Santos,
  Nunes, Claro, Bernardo, Nishio, Pacheco, Laus, Arantes, Fleck, de~Jesus,
  de~Moricz, Weinlich, Coimbra, de~Lima, and Medina]{kinker_mature_2023}
G.~S. Kinker, G.~A.~F. Vitiello, A.~B. Diniz, et~al.
\newblock {Mature tertiary lymphoid structures are key niches of
  tumour-specific immune responses in pancreatic ductal adenocarcinomas}.
\newblock \emph{Gut}, 72\penalty0 (10):\penalty0 1927--1941, 2023.
\newblock \doi{10.1136/gutjnl-2022-328697}.

\bibitem[Klauschen et~al.(2018)Klauschen, Müller, Binder, Bockmayr, Hägele,
  Seegerer, Wienert, Pruneri, de~Maria, Badve, Michiels, Nielsen, Adams, Savas,
  Symmans, Willis, Gruosso, Park, Haibe-Kains, Gallas, Thompson, Cree,
  Sotiriou, Solinas, Preusser, Hewitt, Rimm, Viale, Loi, Loibl, Salgado, and
  Denkert]{klauschen_scoring_2018}
F.~Klauschen, K.~R. Müller, A.~Binder, et~al.
\newblock Scoring of tumor-infiltrating lymphocytes: From visual estimation to
  machine learning.
\newblock \emph{Seminars in Cancer Biology}, 52:\penalty0 151--157, 2018.
\newblock \doi{10.1016/j.semcancer.2018.07.001}.

\bibitem[Koboldt et~al.(2012)Koboldt, Fulton, McLellan, Schmidt,
  Kalicki-Veizer, McMichael, Fulton, Dooling, Ding, Mardis, Wilson, Ally,
  Balasundaram, Butterfield, Carlsen, Carter, Chu, Chuah, Chun, Coope, Dhalla,
  Guin, Hirst, Hirst, Holt, Lee, Li, Mayo, Moore, Mungall, Pleasance,
  Gordon~Robertson, Schein, Shafiei, Sipahimalani, Slobodan, Stoll, Tam,
  Thiessen, Varhol, Wye, Zeng, Zhao, Birol, Jones, Marra, Cherniack, Saksena,
  Onofrio, Pho, Carter, Schumacher, Tabak, Hernandez, Gentry, Nguyen, Crenshaw,
  Ardlie, Beroukhim, Winckler, Getz, Gabriel, Meyerson, Chin, Park,
  Kucherlapati, Hoadley, Todd~Auman, Fan, Turman, Shi, Li, Topal, He, Chao,
  Prat, Silva, Iglesia, Zhao, Usary, Berg, Adams, Booker, Wu, Gulabani,
  Bodenheimer, Hoyle, Simons, Soloway, Mose, Jefferys, Balu, Parker,
  Neil~Hayes, Perou, Malik, Mahurkar, Shen, Weisenberger, Triche~Jr, Lai,
  Bootwalla, Maglinte, Berman, Van Den~Berg, Baylin, Laird, Creighton,
  Donehower, Getz, Noble, Voet, Saksena, Gehlenborg, DiCara, Zhang, Zhang, Wu,
  Yingchun~Liu, Lawrence, Zou, Sivachenko, Lin, Stojanov, Jing, Cho, Sinha,
  Park, Nazaire, Robinson, Thorvaldsdottir, Mesirov, Park, Chin, Reynolds,
  Kreisberg, Bernard, Bressler, Erkkila, Lin, Thorsson, Zhang, Shmulevich,
  Ciriello, Weinhold, Schultz, Gao, Cerami, Gross, Jacobsen, Sinha,
  Arman~Aksoy, Antipin, Reva, Shen, Taylor, Ladanyi, Sander, Anur, Spellman,
  Lu, Liu, Verhaak, Mills, Akbani, Zhang, Broom, Casasent, Wakefield, Unruh,
  Baggerly, Coombes, Weinstein, Haussler, Benz, Stuart, Benz, Zhu, Szeto,
  Scott, Yau, Paull, Carlin, Wong, Sokolov, Thusberg, Mooney, Ng, Goldstein,
  Ellrott, Grifford, Wilks, Ma, Craft, Yan, Hu, Meerzaman, Gastier-Foster,
  Bowen, Ramirez, Black, Pyatt, White, Zmuda, Frick, Lichtenberg, Brookens,
  George, Gerken, Harper, Leraas, Wise, Tabler, McAllister, Barr, Hart-Kothari,
  Tarvin, Saller, Sandusky, Mitchell, Iacocca, Brown, Rabeno, Czerwinski,
  Petrelli, Dolzhansky, Abramov, Voronina, Potapova, Marks, Suchorska, Murawa,
  Kycler, Ibbs, Korski, Spychała, Murawa, Brzeziński, Perz, Łaźniak,
  Teresiak, Tatka, Leporowska, Bogusz-Czerniewicz, Malicki, Mackiewicz,
  Wiznerowicz, Van~Le, Kohl, Viet~Tien, Thorp, Van~Bang, Sussman, Duc~Phu,
  Hajek, Phi~Hung, Viet The~Phuong, Quyet~Thang, Zaki~Khan, Penny, Mallery,
  Curley, Shelton, Yena, Ingle, Couch, Lingle, King, Maria Gonzalez-Angulo,
  Mills, Dyer, Liu, Meng, Patangan, {The Cancer Genome Atlas Network}, {Genome
  sequencing centres: Washington University in St Louis}, {Genome
  characterization centres: BC Cancer Agency}, {Broad Institute}, {Brigham \&
  Women’s Hospital \& Harvard Medical School}, University~of North~Carolina,
  {University of Southern California/Johns Hopkins}, {Genome data analysis:
  Baylor College of Medicine}, {Institute for Systems Biology}, {Memorial
  Sloan-Kettering Cancer Center}, {Oregon Health \& Science University}, {The
  University of Texas MD Anderson Cancer Center}, University~of California,
  {NCI}, {Biospecimen core resource: Nationwide Children’s Hospital
  Biospecimen Core Resource}, {Tissue source sites: ABS-IUPUI}, {Christiana},
  {Cureline}, {Duke University Medical Center}, {The Greater Poland Cancer
  Centre}, {ILSBio}, {International Genomics Consortium}, {Mayo Clinic},
  {MSKCC}, and {MD Anderson Cancer Center}]{koboldt_comprehensive_2012}
Daniel~C. Koboldt, Robert~S. Fulton, Michael~D. McLellan, et~al.
\newblock Comprehensive molecular portraits of human breast tumours.
\newblock \emph{Nature}, 490\penalty0 (7418):\penalty0 61--70, 2012.
\newblock \doi{10.1038/nature11412}.

\bibitem[Kollberg et~al.(2019)Kollberg, Chebil, Eriksson, Sj{\"o}dahl, and
  Liedberg]{kollberg_molecular_2019}
P.~Kollberg, G.~Chebil, P.~Eriksson, G.~Sj{\"o}dahl, and F.~Liedberg.
\newblock {Molecular subtypes applied to a population-based modern cystectomy
  series do not predict cancer-specific survival}.
\newblock \emph{Urologic Oncology}, 37\penalty0 (10):\penalty0 791--799, 2019.
\newblock \doi{10.1016/j.urolonc.2019.04.010}.

\bibitem[Komaki et~al.(1996)Komaki, Fujii, Perkins, Ro, Allen, Mason, Mountain,
  and Milas]{komaki_apoptosis_1996}
Ritsuko Komaki, Takashi Fujii, Penny Perkins, et~al.
\newblock Apoptosis and mitosis as prognostic factors in pathologically staged
  N1 nonsmall cell lung cancer.
\newblock \emph{International Journal of Radiation Oncology*Biology*Physics},
  36\penalty0 (3):\penalty0 601--605, 1996.
\newblock \doi{10.1016/S0360-3016(96)00351-3}.

\bibitem[K{\"o}men et~al.(2026)K{\"o}men, de~Jong, Hense, Marienwald, Dippel,
  Naumann, et~al.]{komen_towards_2026}
Jonah K{\"o}men, Edwin~D. de~Jong, Julius Hense, et~al.
\newblock Towards robust foundation models for digital pathology.
\newblock \emph{Nature Communications}, 17\penalty0 (1):\penalty0 5218, 2026.
\newblock \doi{10.1038/s41467-026-73923-2}.

\bibitem[Kos et~al.(2020)Kos, Roblin, Kim, Michiels, Gallas, Chen, van~de
  Vijver, Goel, Adams, Demaria, Viale, Nielsen, Badve, Symmans, Sotiriou, Rimm,
  Hewitt, Denkert, Loibl, Luen, Bartlett, Savas, Pruneri, Dillon, Cheang, Tutt,
  Hall, Kok, Horlings, Madabhushi, van~der Laak, Ciompi, Laenkholm, Bellolio,
  Gruosso, Fox, Araya, Floris, Hudeček, Voorwerk, Beck, Kerner, Larsimont,
  Declercq, Van~den Eynden, Pusztai, Ehinger, Yang, AbdulJabbar, Yuan, Singh,
  Hiley, Bakir, Lazar, Naber, Wienert, Castillo, Curigliano, Dieci, André,
  Swanton, Reis-Filho, Sparano, Balslev, Chen, Stovgaard, Pogue-Geile, Blenman,
  Penault-Llorca, Schnitt, Lakhani, Vincent-Salomon, Rojo, Braybrooke, Hanna,
  Soler-Monsó, Bethmann, Castaneda, Willard-Gallo, Sharma, Lien, Fineberg,
  Thagaard, Comerma, Gonzalez-Ericsson, Brogi, Loi, Saltz, Klaushen, Cooper,
  Amgad, Moore, Salgado, Hyytiäinen, Hida, Thompson, Lefevre, Gown, Lo,
  Sapino, Moreira, Richardson, Vingiani, Bellizzi, Guerrero, Grigoriadis,
  Garrido-Castro, Cimino-Mathews, Srinivasan, Acs, Singh, Calhoun, Haibe-Kans,
  Solomon, Thapa, Nelson, Ballesteroes-Merino, Criscitiello, Boeckx, Colpaert,
  Quinn, Chennubhotla, Solinas, Drubay, Sabanathan, Peeters, Zardavas,
  Höflmayer, Johnson, Thompson, Perez, ElGabry, Blackley, Reisenbichler,
  Chmielik, Gaire, Lu, Azmoudeh-Ardalan, Peale, Hirsch, Acosta-Haab, Farshid,
  Broeckx, Koeppen, Haynes, McArthur, Joensuu, Olofsson, Cree, Nederlof, Frahm,
  Brcic, Chan, Ziai, Brock, Weseling, Giltnane, Lemonnier, Zha, Ribeiro,
  Lennerz, Carter, Hartman, Hainfellner, Le~Quesne, Juco, van~den Berg,
  Sanchez, Cucherousset, Adam, Balko, Saeger, Siziopikou, Sikorska, Weber,
  Steele, Emancipator, El~Bairi, Allison, Korski, Buisseret, Shi, Kooreman,
  Molinero, Estrada, Van~Seijen, Lacroix-Triki, Sebastian, Balancin, Mathieu,
  van~de Vijver, Rebelatto, Piccart, Goetz, Preusser, Khojasteh, Sanders,
  Regan, Barnes, Christie, Misialek, Ignatiadis, de~Maaker, Van~Bockstal,
  Harbeck, Tung, Laudus, Sirtaine, Burchardi, Ternes, Radosevic-Robin, Gluz,
  Grimm, Nuciforo, Jank, Kirtani, Watson, Jelinic, Francis, Russell, Pierce,
  Hills, Leon-Ferre, de~Wind, Shui, Leung, Tabbarah, Souza, O’Toole, Swain,
  Dudgeon, Willis, Ely, Bedri, Irshad, Liu, Hendry, Bianchi, Bragança, Paik,
  Luz, Gevaert, d’Alfons, John, Sugie, Kurkure, Bossuyt, Manem, Cámaea,
  Tong, Tran, Wang, Allory, Husain, Bago-Horvath, and {the International
  Immuno-Oncology Biomarker Working Group}]{kos_pitfalls_2020}
Zuzana Kos, Elvire Roblin, Rim~S. Kim, et~al.
\newblock Pitfalls in assessing stromal tumor infiltrating lymphocytes
  ({sTILs}) in breast cancer.
\newblock \emph{npj Breast Cancer}, 6\penalty0 (1):\penalty0 17, 2020.
\newblock \doi{10.1038/s41523-020-0156-0}.

\bibitem[Koskenniemi et~al.(2025)Koskenniemi, Huusko, Routila, Jalkanen,
  Hollm{\'e}n, Vainio, and Ventel{\"a}]{koskenniemi_histological_2025}
A.~R. Koskenniemi, T.~Huusko, J.~Routila, et~al.
\newblock Histological tumor necrosis predicts decreased survival after
  neoadjuvant chemotherapy in head and neck squamous cell carcinoma.
\newblock \emph{Oral Oncology}, 165:\penalty0 107287, 2025.
\newblock \doi{10.1016/j.oraloncology.2025.107287}.

\bibitem[Kroeger et~al.(2016)Kroeger, Milne, and
  Nelson]{kroeger_tumor-infiltrating_2016}
D.~R. Kroeger, K.~Milne, and B.~H. Nelson.
\newblock Tumor-Infiltrating Plasma Cells Are Associated with Tertiary Lymphoid
  Structures, Cytolytic {T}-Cell Responses, and Superior Prognosis in Ovarian
  Cancer.
\newblock \emph{Clinical Cancer Research}, 22\penalty0 (12):\penalty0
  3005--3015, 2016.
\newblock \doi{10.1158/1078-0432.CCR-15-2762}.

\bibitem[Kuo et~al.(2023)Kuo, Eng, Li, Liu, Wang, Lin, Yong, and
  Yen]{kuo_tumor_2023}
Fang-Ying Kuo, Hock-Liew Eng, Wei-Feng Li, et~al.
\newblock Tumor Necrosis Is an Indicator of Poor Prognosis Among Hepatoma
  Patients Undergoing Resection.
\newblock \emph{Journal of Surgical Research}, 283:\penalty0 1091--1099, 2023.
\newblock \doi{10.1016/j.jss.2022.11.039}.

\bibitem[Lauwers et~al.(2002)Lauwers, Terris, Balis, Batts, Regimbeau, Chang,
  Graeme-Cook, Yamabe, Ikai, Cleary, Fujita, Flejou, Zukerberg, Nagorney,
  Belghiti, Yamaoka, Vauthey, and {International Cooperative Study Group on
  Hepatocellular Carcinoma}]{lauwers_prognostic_2002}
G.~Y. Lauwers, B.~Terris, U.~J. Balis, et~al.
\newblock {Prognostic histologic indicators of curatively resected
  hepatocellular carcinomas: a multi-institutional analysis of 425 patients
  with definition of a histologic prognostic index}.
\newblock \emph{American Journal of Surgical Pathology}, 26\penalty0
  (1):\penalty0 25--34, 2002.
\newblock \doi{10.1097/00000478-200201000-00003}.

\bibitem[Lawrence et~al.(2013)Lawrence, Stojanov, Polak, Kryukov, Cibulskis,
  Sivachenko, Carter, Stewart, Mermel, Roberts, Kiezun, Hammerman, {McKenna},
  Drier, Zou, Ramos, Pugh, Stransky, Helman, Kim, Sougnez, Ambrogio, Nickerson,
  Shefler, Cortés, Auclair, Saksena, Voet, Noble, {DiCara}, Lin, Lichtenstein,
  Heiman, Fennell, Imielinski, Hernandez, Hodis, Baca, Dulak, Lohr, Landau, Wu,
  Melendez-Zajgla, Hidalgo-Miranda, Koren, {McCarroll}, Mora, Lee, Crompton,
  Onofrio, Parkin, Winckler, Ardlie, Gabriel, Roberts, Biegel, Stegmaier, Bass,
  Garraway, Meyerson, Golub, Gordenin, Sunyaev, Lander, and
  Getz]{lawrence_mutational_2013}
Michael~S. Lawrence, Petar Stojanov, Paz Polak, et~al.
\newblock Mutational heterogeneity in cancer and the search for new
  cancer-associated genes.
\newblock \emph{Nature}, 499\penalty0 (7457):\penalty0 214--218, 2013.
\newblock \doi{10.1038/nature12213}.

\bibitem[Ledderose et~al.(2022)Ledderose, Rodler, Eismann, Ledderose, and
  Ledderose]{ledderose_tumor-infiltrating_2022}
S.~Ledderose, S.~Rodler, L.~Eismann, G.~Ledderose, and C.~Ledderose.
\newblock Tumor-infiltrating lymphocytes predict survival in $\geq$ {pT2}
  urothelial bladder cancer.
\newblock \emph{Pathology -- Research and Practice}, 237:\penalty0 154037,
  2022.
\newblock \doi{10.1016/j.prp.2022.154037}.

\bibitem[Lee et~al.(2008)Lee, Chae, Lee, Kim, Lee, Lee, and
  Kim]{lee_prognostic_2008}
H~E Lee, S~W Chae, Y~J Lee, et~al.
\newblock Prognostic implications of type and density of tumour-infiltrating
  lymphocytes in gastric cancer.
\newblock \emph{British Journal of Cancer}, 99\penalty0 (10):\penalty0
  1704--1711, 2008.
\newblock \doi{10.1038/sj.bjc.6604738}.

\bibitem[Lee et~al.(2026)Lee, Jang, Lee, Jo, Jeong, Oh, Shin, Kim, Kim, Kim,
  Chun, Kim, Park, Yoon, Cho, Kim, and Lee]{lee_prognostic_2026}
S.~Y. Lee, S.~Jang, D.~Lee, et~al.
\newblock {Prognostic Significance of AI-Quantified Central Tumor-Infiltrating
  Lymphocytes in Bladder Cancer}.
\newblock \emph{Laboratory Investigation}, page 106183, 2026.
\newblock \doi{10.1016/j.labinv.2026.106183}.

\bibitem[Leon-Ferre et~al.(2024)Leon-Ferre, Jonas, Salgado, Loi, de~Jong,
  Carter, Nielsen, Leung, Riaz, Chia, Jules-Clément, Curigliano, Criscitiello,
  Cockenpot, Lambertini, Suman, Linderholm, Martens, van Deurzen, Timmermans,
  Shimoi, Yazaki, Yoshida, Kim, Lee, Dieci, Bataillon, Vincent-Salomon, André,
  Kok, Linn, Goetz, Michiels, and {International Immuno-Oncology Biomarker
  Working Group}]{leon-ferre_tumor-infiltrating_2024}
Roberto~A. Leon-Ferre, Sarah~Flora Jonas, Roberto Salgado, et~al.
\newblock Tumor-Infiltrating Lymphocytes in Triple-Negative Breast Cancer.
\newblock \emph{{JAMA}}, 331\penalty0 (13):\penalty0 1135--1144, 2024.
\newblock \doi{10.1001/jama.2024.3056}.

\bibitem[Li et~al.(2017)Li, Wang, Chen, Bai, and Lu]{li_prognostic_2017}
J.~Li, J.~Wang, R.~Chen, Y.~Bai, and X.~Lu.
\newblock The prognostic value of tumor-infiltrating {T} lymphocytes in ovarian
  cancer.
\newblock \emph{Oncotarget}, 8\penalty0 (9):\penalty0 15621--15631, 2017.
\newblock \doi{10.18632/oncotarget.14919}.

\bibitem[Lin et~al.(2025)Lin, Jiang, Chen, Du, Qin, Song,
  et~al.]{lin_tertiary_2024}
Jiaxing Lin, Shan Jiang, Baoqiang Chen, et~al.
\newblock Tertiary Lymphoid Structures are Linked to Enhanced Antitumor
  Immunity and Better Prognosis in Muscle-Invasive Bladder Cancer.
\newblock \emph{Advanced Science}, 12\penalty0 (7):\penalty0 2410998, 2025.
\newblock \doi{10.1002/advs.202410998}.

\bibitem[Liu et~al.(2015)Liu, Zhang, Rose, Veillard, Jones, Zhang, Lee,
  Milross, and Hong]{liu_ki67_2015}
J.~Liu, M.~Zhang, B.~Rose, et~al.
\newblock {Ki67} Expression has Prognostic Significance in Relation to Human
  Papillomavirus Status in Oropharyngeal Squamous Cell Carcinoma.
\newblock \emph{Annals of Surgical Oncology}, 22\penalty0 (6):\penalty0
  1893--1900, 2015.
\newblock \doi{10.1245/s10434-014-4237-x}.

\bibitem[Liu et~al.(2018)Liu, Lichtenberg, Hoadley, Poisson, Lazar, Cherniack,
  Kovatich, Benz, Levine, Lee, Omberg, Wolf, Shriver, Thorsson, {Cancer Genome
  Atlas Research Network}, and Hu]{liu2018tcgacdr}
Jianfang Liu, Tara Lichtenberg, Katherine~A. Hoadley, et~al.
\newblock An Integrated {TCGA} Pan-Cancer Clinical Data Resource to Drive
  High-Quality Survival Outcome Analytics.
\newblock \emph{Cell}, 173\penalty0 (2):\penalty0 400--416.e11, April 2018.
\newblock \doi{10.1016/j.cell.2018.02.052}.

\bibitem[Liu et~al.(2022)Liu, Liu, Zhang, Hong, Meng, Wang,
  et~al.]{liu_deep_2022}
Zhikun Liu, Yuanpeng Liu, Wenhui Zhang, et~al.
\newblock Deep learning for prediction of hepatocellular carcinoma recurrence
  after resection or liver transplantation: a discovery and validation study.
\newblock \emph{Hepatology International}, 16\penalty0 (3):\penalty0 577--589,
  2022.
\newblock \doi{10.1007/s12072-022-10321-y}.

\bibitem[Loi et~al.(2019)Loi, Drubay, Adams, Pruneri, Francis, Lacroix-Triki,
  Joensuu, Dieci, Badve, Demaria, Gray, Munzone, Lemonnier, Sotiriou, Piccart,
  Kellokumpu-Lehtinen, Vingiani, Gray, Andre, Denkert, Salgado, and
  Michiels]{loi_tumor-infiltrating_2019}
Sherene Loi, Damien Drubay, Sylvia Adams, et~al.
\newblock Tumor-Infiltrating Lymphocytes and Prognosis: A Pooled Individual
  Patient Analysis of Early-Stage Triple-Negative Breast Cancers.
\newblock \emph{Journal of Clinical Oncology}, 37\penalty0 (7):\penalty0
  559--569, 2019.
\newblock \doi{10.1200/JCO.18.01010}.

\bibitem[Lu et~al.(2023)Lu, Lou, Wengert, Paudel, Patel, Desai, Crum,
  Linton-Reid, Chen, Li, Ip, Mauri, Pinato, Rockall, Copley, Ghaem-Maghami, and
  Aboagye]{lu_tumor_2023}
H.~Lu, H.~Lou, G.~Wengert, et~al.
\newblock Tumor and local lymphoid tissue interaction determines prognosis in
  high-grade serous ovarian cancer.
\newblock \emph{Cell Reports Medicine}, 4\penalty0 (7):\penalty0 101092, 2023.
\newblock \doi{10.1016/j.xcrm.2023.101092}.

\bibitem[Luo et~al.(2026)Luo, Chen, Xu, Chen, Yuan, Peng, and
  Wang]{luo_supervised_2026}
Yinghao Luo, Yuanyuan Chen, Qian Xu, et~al.
\newblock Supervised machine learning to quantitatively assess the prognostic
  value of tumor-infiltrating lymphocytes in gastric cancer.
\newblock \emph{{BMC} cancer}, 26\penalty0 (1):\penalty0 248, 2026.
\newblock \doi{10.1186/s12885-025-15421-0}.

\bibitem[Luo et~al.(2019)Luo, Zhu, Zhang, Ye, Huang, and
  Luo]{luo_increased_2019}
Zhao-Wen Luo, Ming-Gu Zhu, Zhi-Qiao Zhang, et~al.
\newblock Increased expression of {Ki-67} is a poor prognostic marker for
  colorectal cancer patients: a meta analysis.
\newblock \emph{BMC Cancer}, 19\penalty0 (1):\penalty0 123, 2019.
\newblock \doi{10.1186/s12885-019-5324-y}.

\bibitem[Lüttges et~al.(2000)Lüttges, Schemm, Vogel, Hedderich, Kremer, and
  Klöppel]{luttges_grade_2000}
Jutta Lüttges, Sandra Schemm, Ilka Vogel, et~al.
\newblock The grade of pancreatic ductal carcinoma is an independent prognostic
  factor and is superior to the immunohistochemical assessment of
  proliferation.
\newblock \emph{The Journal of Pathology}, 191\penalty0 (2):\penalty0 154--161,
  2000.
\newblock
  \doi{10.1002/(SICI)1096-9896(200006)191:2<154::AID-PATH603>3.0.CO;2-C}.

\bibitem[Ma et~al.(2024)Ma, Jia, Zhang, Liang, Dong, Fu,
  et~al.]{ma_presence_2023}
Guofeng Ma, Huiqing Jia, Guofang Zhang, et~al.
\newblock Presence, Subtypes, and Prognostic Significance of Tertiary Lymphoid
  Structures in Urothelial Carcinoma of the Bladder.
\newblock \emph{The Oncologist}, 29\penalty0 (2):\penalty0 e248--e258, 2024.
\newblock \doi{10.1093/oncolo/oyad283}.

\bibitem[Malpica et~al.(2004)Malpica, Deavers, Lu, Bodurka, Atkinson,
  Gershenson, and Silva]{malpica_grading_2004}
Anais Malpica, Michael~T. Deavers, Karen Lu, et~al.
\newblock Grading ovarian serous carcinoma using a two-tier system.
\newblock \emph{The American Journal of Surgical Pathology}, 28\penalty0
  (4):\penalty0 496--504, 2004.
\newblock \doi{10.1097/00000478-200404000-00009}.

\bibitem[Meert et~al.(2002)Meert, Paesmans, Martin, Delmotte, Berghmans,
  Verdebout, et~al.]{meert_role_2002}
A.-P. Meert, M.~Paesmans, B.~Martin, et~al.
\newblock The role of microvessel density on the survival of patients with lung
  cancer: a systematic review of the literature with meta-analysis.
\newblock \emph{British Journal of Cancer}, 87\penalty0 (7):\penalty0 694--701,
  2002.
\newblock \doi{10.1038/sj.bjc.6600551}.

\bibitem[Melling et~al.(2016)Melling, Kowitz, Simon, Bokemeyer, Terracciano,
  Sauter, et~al.]{melling_high_2016}
Nathaniel Melling, Charlotte~Marie Kowitz, Ronald Simon, et~al.
\newblock High {Ki67} expression is an independent good prognostic marker in
  colorectal cancer.
\newblock \emph{Journal of Clinical Pathology}, 69\penalty0 (3):\penalty0
  209--214, 2016.
\newblock \doi{10.1136/jclinpath-2015-202985}.

\bibitem[Mino-Kenudson et~al.(2026)Mino-Kenudson, Berezowska, Minami, Chen,
  Ray, Rerkpichaisuth, Hashisako, Losmanova, Hayashi, Shim, Righi, Gagn{\'e},
  Kim, Bubendorf, Lopez-Rios, Matsubara, von~der Th{\"u}sen, Lantuejoul, Roden,
  Nicholson, Jain, Han, Wynes, Dacic, Smeltzer, Cooper, Papotti, and {IASLC
  Pathology Committee Members}]{mino-kenudson_grading_2026}
M.~Mino-Kenudson, S.~Berezowska, Y.~Minami, et~al.
\newblock {A Grading System for Resected Invasive Squamous Cell Carcinoma of
  the Lung: A Multi-Institutional Study by the IASLC Pathology Committee}.
\newblock \emph{Journal of Thoracic Oncology}, 21\penalty0 (2):\penalty0
  294--309, 2026.
\newblock \doi{10.1016/j.jtho.2025.09.1761}.

\bibitem[Nakazato et~al.(2010)Nakazato, Minami, Kobayashi, Satomi, Anami,
  Tsuta, et~al.]{nakazato_nuclear_2010}
Yoshimasa Nakazato, Yuko Minami, Hiromi Kobayashi, et~al.
\newblock Nuclear grading of primary pulmonary adenocarcinomas.
\newblock \emph{Cancer}, 116\penalty0 (8):\penalty0 2011--2019, 2010.
\newblock \doi{10.1002/cncr.24948}.

\bibitem[Nordsmark et~al.(2005)Nordsmark, Bentzen, Rudat, Brizel, Lartigau,
  Stadler, Becker, Adam, Molls, Dunst, Terris, and
  Overgaard]{nordsmark_prognostic_2005}
M.~Nordsmark, S.~M. Bentzen, V.~Rudat, et~al.
\newblock Prognostic value of tumor oxygenation in 397 head and neck tumors
  after primary radiation therapy. An international multi-center study.
\newblock \emph{Radiotherapy and Oncology}, 77\penalty0 (1):\penalty0 18--24,
  2005.
\newblock \doi{10.1016/j.radonc.2005.06.038}.

\bibitem[Ntellas et~al.(2019)Ntellas, Dadouli, Perivoliotis, Sogka,
  Pentheroudakis, Ioannou, et~al.]{ntellas_microvessel_2019}
Panagiotis Ntellas, Katerina Dadouli, Konstantinos Perivoliotis, et~al.
\newblock Microvessel Density and Impact of Angiogenesis on Survival of
  Resected Pancreatic Cancer Patients: A Systematic Review and Meta-analysis.
\newblock \emph{Pancreas}, 48\penalty0 (2):\penalty0 233--241, 2019.
\newblock \doi{10.1097/MPA.0000000000001237}.

\bibitem[Offersen et~al.(2002)Offersen, Knap, Marcussen, Horsman,
  Hamilton-Dutoit, and Overgaard]{offersen_intense_2002}
B.~V. Offersen, M.~M. Knap, N.~Marcussen, et~al.
\newblock Intense inflammation in bladder carcinoma is associated with
  angiogenesis and indicates good prognosis.
\newblock \emph{British Journal of Cancer}, 87\penalty0 (12):\penalty0
  1422--1430, 2002.
\newblock \doi{10.1038/sj.bjc.6600615}.

\bibitem[Oiwa et~al.(2021)Oiwa, Aokage, Suzuki, Sato, Kuroe, Mimaki, Tane,
  Miyoshi, Samejima, Tsuchihara, Goto, Funai, Tsuboi, Nakai, and
  Ishii]{oiwa_clinicopathological_2021}
Hiroaki Oiwa, Keiju Aokage, Ayako Suzuki, et~al.
\newblock Clinicopathological, gene expression and genetic features of stage
  {I} lung adenocarcinoma with necrosis.
\newblock \emph{Lung Cancer}, 159:\penalty0 74--83, 2021.
\newblock \doi{10.1016/j.lungcan.2021.07.001}.

\bibitem[Ord et~al.(2007)Ord, Agrawal, Thamboo, Roberts, Campo, Turley, Han,
  Fawcett, Kulkarni, Cranston, and Harris]{ord_investigation_2007}
J.~J. Ord, S.~Agrawal, T.~P. Thamboo, et~al.
\newblock {An investigation into the prognostic significance of necrosis and
  hypoxia in high grade and invasive bladder cancer}.
\newblock \emph{Journal of Urology}, 178\penalty0 (2):\penalty0 677--682, 2007.
\newblock \doi{10.1016/j.juro.2007.03.112}.

\bibitem[Pagès et~al.(2018)Pagès, Mlecnik, Marliot, Bindea, Ou, Bifulco,
  Lugli, Zlobec, Rau, Berger, Nagtegaal, Vink-Börger, Hartmann, Geppert,
  Kolwelter, Merkel, Grützmann, Van Den~Eynde, Jouret-Mourin, Kartheuser,
  Léonard, Remue, Wang, Bavi, Roehrl, Ohashi, Nguyen, Han, {MacGregor},
  Hafezi-Bakhtiari, Wouters, Masucci, Andersson, Zavadova, Vocka, Spacek,
  Petruzelka, Konopasek, Dundr, Skalova, Nemejcova, Botti, Tatangelo, Delrio,
  Ciliberto, Maio, Laghi, Grizzi, Fredriksen, Buttard, Angelova, Vasaturo,
  Maby, Church, Angell, Lafontaine, Bruni, El~Sissy, Haicheur, Kirilovsky,
  Berger, Lagorce, Meyers, Paustian, Feng, Ballesteros-Merino, Dijkstra, Van
  De~Water, Van Lent-van Vliet, Knijn, Mușină, Scripcariu, Popivanova, Xu,
  Fujita, Hazama, Suzuki, Nagano, Okuno, Torigoe, Sato, Furuhata, Takemasa,
  Itoh, Patel, Vora, Shah, Patel, Rajvik, Pandya, Shukla, Wang, Zhang,
  Kawakami, Marincola, Ascierto, Sargent, Fox, and
  Galon]{pages_international_2018}
Franck Pagès, Bernhard Mlecnik, Florence Marliot, et~al.
\newblock International validation of the consensus Immunoscore for the
  classification of colon cancer: a prognostic and accuracy study.
\newblock \emph{The Lancet}, 391\penalty0 (10135):\penalty0 2128--2139, 2018.
\newblock \doi{10.1016/S0140-6736(18)30789-X}.

\bibitem[Palmer et~al.(2008)Palmer, Sant~Cassia, Irwin, Morris, and
  Rollason]{palmer_prognostic_2008}
J.~E. Palmer, L.~J. Sant~Cassia, C.~J. Irwin, A.~G. Morris, and T.~P. Rollason.
\newblock The prognostic value of nuclear morphometric analysis in serous
  ovarian carcinoma.
\newblock \emph{International Journal of Gynecological Cancer}, 18\penalty0
  (4):\penalty0 692--701, 2008.
\newblock \doi{10.1111/j.1525-1438.2007.01093.x}.

\bibitem[Patil et~al.(2025)Patil, Hasan, Park, Smith, Sivasubramaniam,
  Elhalaby, Elessawy, Nazli, DaCosta, Shabaan, Cannon, Lau, Hartley, Graham,
  and Moreira]{patil_deep_2025}
A.~Patil, B.~Hasan, B.~U. Park, et~al.
\newblock {A Deep Learning Model of Histologic Tumor Differentiation as a
  Prognostic Tool in Hepatocellular Carcinoma}.
\newblock \emph{Modern Pathology}, 38\penalty0 (7):\penalty0 100747, 2025.
\newblock \doi{10.1016/j.modpat.2025.100747}.

\bibitem[Pergolini et~al.(2019)Pergolini, Crippa, Pagnanelli, Belfiori, Pucci,
  Partelli, et~al.]{pergolini_prognostic_2019}
I.~Pergolini, S.~Crippa, M.~Pagnanelli, et~al.
\newblock Prognostic impact of {Ki-67} proliferative index in resectable
  pancreatic ductal adenocarcinoma.
\newblock \emph{BJS Open}, 3\penalty0 (5):\penalty0 646--655, 2019.
\newblock \doi{10.1002/bjs5.50175}.

\bibitem[Pfannstiel et~al.(2019)Pfannstiel, Strissel, Chiappinelli, Sikic,
  Wach, Wirtz, et~al.]{pfannstiel_tumor_2019}
Carolin Pfannstiel, Pamela~L. Strissel, Katherine~B. Chiappinelli, et~al.
\newblock The Tumor Immune Microenvironment Drives a Prognostic Relevance That
  Correlates with Bladder Cancer Subtypes.
\newblock \emph{Cancer Immunology Research}, 7\penalty0 (6):\penalty0 923--938,
  2019.
\newblock \doi{10.1158/2326-6066.CIR-18-0758}.

\bibitem[Qiu et~al.(2019)Qiu, Cai, Zhang, Li, and Zhou]{qiu_high_2019}
D.~Qiu, W.~Cai, Z.~Zhang, H.~Li, and D.~Zhou.
\newblock High {Ki-67} expression is significantly associated with poor
  prognosis of ovarian cancer patients: evidence from a meta-analysis.
\newblock \emph{Archives of Gynecology and Obstetrics}, 299\penalty0
  (5):\penalty0 1415--1427, 2019.
\newblock \doi{10.1007/s00404-019-05082-3}.

\bibitem[Ragnum et~al.(2015)Ragnum, Vlatkovic, Lie, Axcrona, Julin, Frikstad,
  Hole, Seierstad, and Lyng]{ragnum_tumour_2015}
H.~B. Ragnum, L.~Vlatkovic, A.~K. Lie, et~al.
\newblock The tumour hypoxia marker pimonidazole reflects a transcriptional
  programme associated with aggressive prostate cancer.
\newblock \emph{British Journal of Cancer}, 112\penalty0 (2):\penalty0
  382--390, 2015.
\newblock \doi{10.1038/bjc.2014.604}.

\bibitem[Raybaud-Diogène et~al.(1997)Raybaud-Diogène, Fortin, Morency, Roy,
  Monteil, and Têtu]{raybaud-diogene_markers_1997}
H~Raybaud-Diogène, A~Fortin, R~Morency, et~al.
\newblock Markers of radioresistance in squamous cell carcinomas of the head
  and neck: a clinicopathologic and immunohistochemical study.
\newblock \emph{Journal of Clinical Oncology}, 15\penalty0 (3):\penalty0
  1030--1038, 1997.
\newblock \doi{10.1200/JCO.1997.15.3.1030}.

\bibitem[Richards et~al.(2011)Richards, Mohammed, Qayyum, Horgan, and
  {McMillan}]{richards_prognostic_2011}
Colin~H Richards, Zahra Mohammed, Tahir Qayyum, Paul~G Horgan, and Donald~C
  {McMillan}.
\newblock The Prognostic Value of Histological Tumor Necrosis in Solid Organ
  Malignant Disease: A Systematic Review.
\newblock \emph{Future Oncology}, 7\penalty0 (10):\penalty0 1223--1235, 2011.
\newblock \doi{10.2217/fon.11.99}.

\bibitem[Rindi et~al.(2006)Rindi, Klöppel, Alhman, Caplin, Couvelard,
  de~Herder, Erikssson, Falchetti, Falconi, Komminoth, Körner, Lopes, McNicol,
  Nilsson, Perren, Scarpa, Scoazec, Wiedenmann, and {and all other Frascati
  Consensus Conference participants}]{rindi_tnm_2006}
G.~Rindi, G.~Klöppel, H.~Alhman, et~al.
\newblock {TNM} staging of foregut (neuro)endocrine tumors: a consensus
  proposal including a grading system.
\newblock \emph{Virchows Archiv}, 449\penalty0 (4):\penalty0 395--401, 2006.
\newblock \doi{10.1007/s00428-006-0250-1}.

\bibitem[Rozek et~al.(2016)Rozek, Schmit, Greenson, Tomsho, Rennert, Rennert,
  and Gruber]{rozek_tumor-infiltrating_2016}
Laura~S. Rozek, Stephanie~L. Schmit, Joel~K. Greenson, et~al.
\newblock Tumor-Infiltrating Lymphocytes, Crohn’s-Like Lymphoid Reaction, and
  Survival From Colorectal Cancer.
\newblock \emph{{JNCI}: Journal of the National Cancer Institute}, 108\penalty0
  (8):\penalty0 djw027, 2016.
\newblock \doi{10.1093/jnci/djw027}.

\bibitem[Rödel et~al.(2000)Rödel, Grabenbauer, Rödel, Birkenhake, Kühn,
  Martus, Zörcher, Fürsich, Papadopoulos, Dunst, Schrott, and
  Sauer]{rodel_apoptosis_2000}
C.~Rödel, G.~G. Grabenbauer, F.~Rödel, et~al.
\newblock Apoptosis, p53, bcl-2, and Ki-67 in invasive bladder carcinoma:
  possible predictors for response to radiochemotherapy and successful bladder
  preservation.
\newblock \emph{International Journal of Radiation Oncology, Biology, Physics},
  46\penalty0 (5):\penalty0 1213--1221, 2000.
\newblock \doi{10.1016/s0360-3016(99)00544-1}.

\bibitem[Sahai et~al.(2020)Sahai, Astsaturov, Cukierman, {DeNardo}, Egeblad,
  Evans, Fearon, Greten, Hingorani, Hunter, Hynes, Jain, Janowitz, Jorgensen,
  Kimmelman, Kolonin, Maki, Powers, Puré, Ramirez, Scherz-Shouval, Sherman,
  Stewart, Tlsty, Tuveson, Watt, Weaver, Weeraratna, and
  Werb]{sahai_framework_2020}
Erik Sahai, Igor Astsaturov, Edna Cukierman, et~al.
\newblock A framework for advancing our understanding of cancer-associated
  fibroblasts.
\newblock \emph{Nature Reviews Cancer}, 20\penalty0 (3):\penalty0 174--186,
  2020.
\newblock \doi{10.1038/s41568-019-0238-1}.

\bibitem[Saillard et~al.(2023)Saillard, Dubois, Tchita, Loiseau, Garcia,
  Adriansen, et~al.]{saillard_validation_2023}
Charlie Saillard, R{\'e}my Dubois, Oussama Tchita, et~al.
\newblock Validation of {MSIntuit} as an {AI}-based pre-screening tool for
  {MSI} detection from colorectal cancer histology slides.
\newblock \emph{Nature Communications}, 14\penalty0 (1):\penalty0 6695, 2023.
\newblock \doi{10.1038/s41467-023-42453-6}.

\bibitem[Salgado et~al.(2015)Salgado, Denkert, Demaria, Sirtaine, Klauschen,
  Pruneri, Wienert, Van~den Eynden, Baehner, Penault-Llorca, Perez, Thompson,
  Symmans, Richardson, Brock, Criscitiello, Bailey, Ignatiadis, Floris,
  Sparano, Kos, Nielsen, Rimm, Allison, Reis-Filho, Loibl, Sotiriou, Viale,
  Badve, Adams, Willard-Gallo, and Loi]{salgado_evaluation_2015}
R.~Salgado, C.~Denkert, S.~Demaria, et~al.
\newblock The evaluation of tumor-infiltrating lymphocytes ({TILs}) in breast
  cancer: recommendations by an International {TILs} Working Group 2014.
\newblock \emph{Annals of Oncology}, 26\penalty0 (2):\penalty0 259--271, 2015.
\newblock \doi{10.1093/annonc/mdu450}.

\bibitem[Saltz et~al.(2018)Saltz, Gupta, Hou, Kurc, Singh, Nguyen, Samaras,
  Shroyer, Zhao, Batiste, Van~Arnam, {The Cancer Genome Atlas Research
  Network}, Shmulevich, Rao, Lazar, Sharma, and Thorsson]{saltz2018}
Joel Saltz, Rajarsi Gupta, Le~Hou, et~al.
\newblock Spatial Organization and Molecular Correlation of Tumor-Infiltrating
  Lymphocytes Using Deep Learning on Pathology Images.
\newblock \emph{Cell Reports}, 23\penalty0 (1):\penalty0 181--193.e7, 2018.

\bibitem[Saut{\`e}s-Fridman et~al.(2019)Saut{\`e}s-Fridman, Petitprez,
  Calderaro, and Fridman]{sautesfridman2019tls}
Catherine Saut{\`e}s-Fridman, Florent Petitprez, Julien Calderaro, and
  Wolf~Herman Fridman.
\newblock Tertiary lymphoid structures in the era of cancer immunotherapy.
\newblock \emph{Nature Reviews Cancer}, 19\penalty0 (6):\penalty0 307--325,
  2019.
\newblock \doi{10.1038/s41568-019-0144-6}.

\bibitem[Shen et~al.(2025)Shen, Brand, Simard, Levine, Hindocha, Mistry,
  Oukrif, Lopes, Begum, West, Zhang, Royle, Maughan, Sebag-Montefiore, Hawkins,
  and Collins-Fekete]{shen2025immune}
Zhuoyan Shen, Douglas Brand, Mika{\"e}l Simard, et~al.
\newblock {AI}-powered immune profiling from histopathology slides for
  chemo-radiotherapy outcome prediction in rectal cancer: a study using
  clinical trial and real-world cohorts.
\newblock \emph{eBioMedicine}, 122:\penalty0 105993, 2025.
\newblock \doi{10.1016/j.ebiom.2025.105993}.

\bibitem[Sia et~al.(2017)Sia, Jiao, Martinez-Quetglas, Kuchuk,
  Villacorta-Martin, Castro De~Moura, Putra, Camprecios, Bassaganyas, Akers,
  Losic, Waxman, Thung, Mazzaferro, Esteller, Friedman, Schwartz, Villanueva,
  and Llovet]{sia_identification_2017}
Daniela Sia, Yang Jiao, Iris Martinez-Quetglas, et~al.
\newblock Identification of an Immune-specific Class of Hepatocellular
  Carcinoma, Based on Molecular Features.
\newblock \emph{Gastroenterology}, 153\penalty0 (3):\penalty0 812--826, 2017.
\newblock \doi{10.1053/j.gastro.2017.06.007}.

\bibitem[Sikic et~al.(2022)Sikic, Weyerer, Geppert, Bertz, Lange, Taubert,
  et~al.]{sikic_utility_2022}
D.~Sikic, V.~Weyerer, C.~I. Geppert, et~al.
\newblock Utility of stromal tumor infiltrating lymphocyte scoring ({sTILs})
  for risk stratification of patients with muscle-invasive urothelial bladder
  cancer after radical cystectomy.
\newblock \emph{Urologic Oncology}, 40\penalty0 (2):\penalty0 63.e19--63.e26,
  2022.
\newblock \doi{10.1016/j.urolonc.2021.07.025}.

\bibitem[Sili{\c{n}}a et~al.(2018)Sili{\c{n}}a, Soltermann, Attar, Casanova,
  Uckeley, Thut, Wandres, Isajevs, Cheng, Curioni-Fontecedro, Foukas, Levesque,
  Moch, Lin{\=e}, and van~den Broek]{silina_germinal_2018}
K.~Sili{\c{n}}a, A.~Soltermann, F.~M. Attar, et~al.
\newblock {Germinal Centers Determine the Prognostic Relevance of Tertiary
  Lymphoid Structures and Are Impaired by Corticosteroids in Lung Squamous Cell
  Carcinoma}.
\newblock \emph{Cancer Research}, 78\penalty0 (5):\penalty0 1308--1320, 2018.
\newblock \doi{10.1158/0008-5472.CAN-17-1987}.

\bibitem[Smith et~al.(2022)Smith, Mukherjee, Tsakiroglou, Baker, Mistry,
  Choudhury, Hoskin, Illidge, and West]{smith_low_2022}
V.~Smith, D.~Mukherjee, A.~M. Tsakiroglou, et~al.
\newblock {Low CD8 T Cell Counts Predict Benefit from Hypoxia-Modifying Therapy
  in Muscle-Invasive Bladder Cancer}.
\newblock \emph{Cancers}, 15\penalty0 (1):\penalty0 41, 2022.
\newblock \doi{10.3390/cancers15010041}.

\bibitem[Sofopoulos et~al.(2019)Sofopoulos, Fortis, Vaxevanis, Sotiriadou,
  Arnogiannaki, Ardavanis, Vlachodimitropoulos, Perez, and
  Baxevanis]{sofopoulos_prognostic_2019}
Michael Sofopoulos, Sotirios~P. Fortis, Christoforos~K. Vaxevanis, et~al.
\newblock The prognostic significance of peritumoral tertiary lymphoid
  structures in breast cancer.
\newblock \emph{Cancer Immunology, Immunotherapy : {CII}}, 68\penalty0
  (11):\penalty0 1733--1745, 2019.
\newblock \doi{10.1007/s00262-019-02407-8}.

\bibitem[Standvoss et~al.(2026)Standvoss, H{\"a}gele, Krupar, Ribbat-Idel,
  Altsch{\"u}ler, Erdmann, Pinckaers, Ramberger, Drinkwitz, N{\'a}rai,
  M{\"o}llers, Lingelbach, Kons, H{\"o}nig, Adig{\"u}zel, Bai{\~a}o,
  Megina~Gonzalo, Teodorescu, Eich, Chetta, Merchant, Aumiller, Schallenberg,
  Norgan, M{\"u}ller, Ruff, Alber, and Klauschen]{standvoss2026atlas}
Kai Standvoss, Miriam H{\"a}gele, Rosemarie Krupar, et~al.
\newblock Atlas {H\&E-TME}: Scalable {AI}-Based Tissue Profiling at Expert
  Pathologist-Level Accuracy.
\newblock \emph{arXiv preprint arXiv:2606.12346}, 2026.

\bibitem[Swinson et~al.(2002)Swinson, Jones, Richardson, Cox, Edwards, and
  O'Byrne]{swinson_tumour_2002}
Daniel E.~B. Swinson, J.~Louise Jones, Donna Richardson, et~al.
\newblock Tumour necrosis is an independent prognostic marker in non-small cell
  lung cancer: correlation with biological variables.
\newblock \emph{Lung Cancer}, 37\penalty0 (3):\penalty0 235--240, 2002.
\newblock \doi{10.1016/s0169-5002(02)00172-1}.

\bibitem[Tamiya et~al.(2022)Tamiya, Nakai, Suzuki, Mimaki, Tsuchihara, Sato,
  Yoh, Matsumoto, Zenke, Nosaki, Izumi, Shibata, Sakai, Taki, Miyazaki,
  Watanabe, Sakamoto, Sakashita, Kojima, Hashimoto, Tsuboi, Goto, and
  Ishii]{tamiya_impact_2022}
Yutaro Tamiya, Tokiko Nakai, Ayako Suzuki, et~al.
\newblock The impact of tertiary lymphoid structures on clinicopathological,
  genetic and gene expression characteristics in lung adenocarcinoma.
\newblock \emph{Lung Cancer}, 174:\penalty0 125--132, 2022.
\newblock \doi{10.1016/j.lungcan.2022.11.001}.

\bibitem[Tan et~al.(2025)Tan, Rosin, Appinger, Deierl, Reichel, Coolsen,
  Valkenburg-van Iersel, de~Vos-Geelen, de~Jong, Bednarsch, Grootkoerkamp,
  Doukas, van Eijck, Luedde, Dahl, Kather, Sivakumar, Knoefel, Wiltberger,
  Neumann, and Heij]{tan_stroma_2025}
Xiuxiang Tan, Mika Rosin, Simone Appinger, et~al.
\newblock Stroma and lymphocytes identified by deep learning are independent
  predictors for survival in pancreatic cancer.
\newblock \emph{Scientific Reports}, 15\penalty0 (1):\penalty0 9415, 2025.
\newblock \doi{10.1038/s41598-025-94362-x}.

\bibitem[Tanabe et~al.(2015)Tanabe, Yoshida, Koga, Inoue, Kobayashi, Ishioka,
  et~al.]{tanabe_high_2015}
Kenji Tanabe, Soichiro Yoshida, Fumitaka Koga, et~al.
\newblock High {Ki-67} Expression Predicts Favorable Survival in
  Muscle-Invasive Bladder Cancer Patients Treated With Chemoradiation-Based
  Bladder-Sparing Protocol.
\newblock \emph{Clinical Genitourinary Cancer}, 13\penalty0 (4):\penalty0
  e243--e251, 2015.
\newblock \doi{10.1016/j.clgc.2015.03.002}.

\bibitem[Taylor et~al.(2018)Taylor, Shih, Ha, Gao, Zhang, Berger, Schumacher,
  Wang, Hu, Liu, Lazar, et~al.]{taylor_genomic_2018}
Alison~M. Taylor, Juliann Shih, Gavin Ha, et~al.
\newblock Genomic and Functional Approaches to Understanding Cancer Aneuploidy.
\newblock \emph{Cancer Cell}, 33\penalty0 (4):\penalty0 676--689.e3, 2018.
\newblock \doi{10.1016/j.ccell.2018.03.007}.

\bibitem[Teng et~al.(2025)Teng, Chen, Bai, Cao, Zhang, Xu,
  et~al.]{teng_tertiary_2025}
Xiaodong Teng, Zhen Chen, Yanfeng Bai, et~al.
\newblock Tertiary Lymphoid Structures as Independent Predictors of Favorable
  Prognosis in Muscle-Invasive Bladder Cancer.
\newblock \emph{Cancer Medicine}, 14\penalty0 (10):\penalty0 e70978, 2025.
\newblock \doi{10.1002/cam4.70978}.

\bibitem[{The Cancer Genome Atlas Research Network}(2011)]{tcga_ovarian_2011}
{The Cancer Genome Atlas Research Network}.
\newblock Integrated genomic analyses of ovarian carcinoma.
\newblock \emph{Nature}, 474\penalty0 (7353):\penalty0 609--615, 2011.
\newblock \doi{10.1038/nature10166}.

\bibitem[{The Cancer Genome Atlas Research
  Network}(2014)]{tcga_comprehensive_2014}
{The Cancer Genome Atlas Research Network}.
\newblock Comprehensive molecular characterization of gastric adenocarcinoma.
\newblock \emph{Nature}, 513\penalty0 (7517):\penalty0 202--209, 2014.
\newblock \doi{10.1038/nature13480}.

\bibitem[Thorsson et~al.(2018)Thorsson, Gibbs, Brown, Wolf, Bortone, Ou~Yang,
  Porta-Pardo, Gao, Plaisier, Eddy, Ziv, Culhane, Paull, Sivakumar, Gentles,
  Malhotra, Farshidfar, Colaprico, Parker, Mose, Vo, Liu, Liu, Rader, Dhankani,
  Reynolds, Bowlby, Califano, Cherniack, Anastassiou, Bedognetti, Mokrab,
  Newman, Rao, Chen, Krasnitz, Hu, Malta, Noushmehr, Pedamallu, Bullman,
  Ojesina, Lamb, Zhou, Shen, Choueiri, Weinstein, Guinney, Saltz, Holt, Rabkin,
  Lazar, Serody, Demicco, Disis, Vincent, and Shmulevich]{thorsson2018immune}
V.~Thorsson, D.~L. Gibbs, S.~D. Brown, et~al.
\newblock The Immune Landscape of Cancer.
\newblock \emph{Immunity}, 48\penalty0 (4):\penalty0 812--830.e14, 2018.
\newblock \doi{10.1016/j.immuni.2018.03.023}.

\bibitem[Tian et~al.(2016)Tian, Ma, Chen, Li, Wu, Hong,
  et~al.]{tian_clinicopathological_2016}
Yuejun Tian, Zhiming Ma, Zhaohui Chen, et~al.
\newblock Clinicopathological and Prognostic Value of {Ki-67} Expression in
  Bladder Cancer: A Systematic Review and Meta-Analysis.
\newblock \emph{PLOS ONE}, 11\penalty0 (7):\penalty0 e0158891, 2016.
\newblock \doi{10.1371/journal.pone.0158891}.

\bibitem[Torri et~al.(2024)Torri, Sandell, and
  Al-Samadi]{torri_prognostic_2024}
M.~Torri, A.~Sandell, and A.~Al-Samadi.
\newblock The prognostic value of tumor-infiltrating lymphocytes in head and
  neck squamous cell carcinoma: A systematic review and meta-analysis.
\newblock \emph{Biomedicine \& Pharmacotherapy}, 180:\penalty0 117544, 2024.
\newblock \doi{10.1016/j.biopha.2024.117544}.

\bibitem[Trost et~al.(2026)Trost, Zhang, Aring, Bauer, Glamann, Wessolly,
  Johnson, G{\"o}bel, Lerbs, Sangenne, Herrmann, Mairinger, Kopp, Michels,
  Rasokat, Heldwein, Wagner, Sch{\"o}mig-Markiefka, Wolf, Hartmann,
  Wickenhauser, Bychkov, Klussmann, Quaas, Buettner, and
  Tolkach]{trost_agentic_2026}
Florian Trost, Bide Zhang, Ines Aring, et~al.
\newblock An agentic framework for autonomous scientific discovery in cancer
  pathology.
\newblock \emph{Nature Medicine}, 32:\penalty0 2254--2266, 2026.
\newblock \doi{10.1038/s41591-026-04357-y}.

\bibitem[Uzzan et~al.(2004)Uzzan, Nicolas, Cucherat, and
  Perret]{uzzan_microvessel_2004}
Bernard Uzzan, Patrick Nicolas, Michel Cucherat, and G{\'e}rard-Yves Perret.
\newblock Microvessel Density as a Prognostic Factor in Women with Breast
  Cancer: A Systematic Review of the Literature and Meta-Analysis.
\newblock \emph{Cancer Research}, 64\penalty0 (9):\penalty0 2941--2955, 2004.
\newblock \doi{10.1158/0008-5472.CAN-03-1957}.

\bibitem[van Rijthoven et~al.(2024)van Rijthoven, Obahor, Pagliarulo, van~den
  Broek, Schraml, Moch, et~al.]{vanrijthoven_multi-resolution_2024}
Mart van Rijthoven, Simon Obahor, Fabio Pagliarulo, et~al.
\newblock Multi-resolution deep learning characterizes tertiary lymphoid
  structures and their prognostic relevance in solid tumors.
\newblock \emph{Communications Medicine}, 4\penalty0 (1):\penalty0 5, 2024.
\newblock \doi{10.1038/s43856-023-00421-7}.

\bibitem[Vorontsov et~al.(2024)Vorontsov, Bozkurt, Casson, Shaikovski,
  Zelechowski, Severson, Zimmermann, Hall, Tenenholtz, Fusi, Yang, Mathieu,
  {van Eck}, Lee, Viret, Robert, Wang, Kunz, Lee, Bernhard, Godrich, Oakley,
  Millar, Hanna, Wen, Retamero, Moye, Yousfi, Kanan, Klimstra, Rothrock, Liu,
  and Fuchs]{vorontsov2024virchow}
Eugene Vorontsov, Alican Bozkurt, Adam Casson, et~al.
\newblock A foundation model for clinical-grade computational pathology and
  rare cancers detection.
\newblock \emph{Nature Medicine}, 30\penalty0 (10):\penalty0 2924--2935, 2024.
\newblock \doi{10.1038/s41591-024-03141-0}.

\bibitem[Wankhede et~al.(2024)Wankhede, Yuan, Kloor, Halama, Brenner, and
  Hoffmeister]{wankhede_clinical_2024}
Durgesh Wankhede, Tanwei Yuan, Matthias Kloor, et~al.
\newblock Clinical significance of combined tumour-infiltrating lymphocytes and
  microsatellite instability status in colorectal cancer: a systematic review
  and network meta-analysis.
\newblock \emph{The Lancet Gastroenterology \& Hepatology}, 9\penalty0
  (7):\penalty0 609--619, 2024.
\newblock \doi{10.1016/S2468-1253(24)00091-8}.

\bibitem[Warth et~al.(2014)Warth, Cortis, Soltermann, Meister, Budczies,
  Stenzinger, et~al.]{warth_tumour_2014}
A.~Warth, J.~Cortis, A.~Soltermann, et~al.
\newblock Tumour cell proliferation ({Ki-67}) in non-small cell lung cancer: a
  critical reappraisal of its prognostic role.
\newblock \emph{British Journal of Cancer}, 111\penalty0 (6):\penalty0
  1222--1229, 2014.
\newblock \doi{10.1038/bjc.2014.402}.

\bibitem[Weidner et~al.(1991)Weidner, Semple, Welch, and
  Folkman]{weidner1991angiogenesis}
Noel Weidner, Joseph~P. Semple, William~R. Welch, and Judah Folkman.
\newblock Tumor angiogenesis and metastasis -- correlation in invasive breast
  carcinoma.
\newblock \emph{New England Journal of Medicine}, 324\penalty0 (1):\penalty0
  1--8, 1991.
\newblock \doi{10.1056/NEJM199101033240101}.

\bibitem[Wulczyn et~al.(2020)Wulczyn, Steiner, Xu, Sadhwani, Wang,
  Flament-Auvigne, et~al.]{wulczyn_deep_2020}
Ellery Wulczyn, David~F. Steiner, Zhaoyang Xu, et~al.
\newblock Deep learning-based survival prediction for multiple cancer types
  using histopathology images.
\newblock \emph{PLOS ONE}, 15\penalty0 (6):\penalty0 e0233678, 2020.
\newblock \doi{10.1371/journal.pone.0233678}.

\bibitem[Xie et~al.(2016)Xie, Liu, Qiao, Hua, Wang, Shan, and
  Cai]{xie_what_2016}
S.~Xie, Y.~Liu, X.~Qiao, et~al.
\newblock What is the Prognostic Significance of {Ki-67} Positivity in Oral
  Squamous Cell Carcinoma?
\newblock \emph{Journal of Cancer}, 7\penalty0 (7):\penalty0 758--767, 2016.
\newblock \doi{10.7150/jca.14214}.

\bibitem[Xiong et~al.(2019)Xiong, Zeng, Jiang, Luo, and Chen]{xiong_ki-67_2019}
Dan-dan Xiong, Chu-mei Zeng, Ling Jiang, Dian-zhong Luo, and Gang Chen.
\newblock {Ki-67/MKI67} as a Predictive Biomarker for Clinical Outcome in
  Gastric Cancer Patients: an Updated Meta-analysis and Systematic Review
  involving 53 Studies and 7078 Patients.
\newblock \emph{Journal of Cancer}, 10\penalty0 (22):\penalty0 5339--5354,
  2019.
\newblock \doi{10.7150/jca.30074}.

\bibitem[Xu et~al.(2021)Xu, Hua, Meng, Wang, Xu, Wang, Zhang, Liu, Liang, Yu,
  and Shi]{xu_hyperdense_2021}
H.~Xu, J.~Hua, Q.~Meng, et~al.
\newblock {Hyperdense Pancreatic Ductal Adenocarcinoma: Clinical
  Characteristics and Proteomic Landscape}.
\newblock \emph{Frontiers in Oncology}, 11:\penalty0 640820, 2021.
\newblock \doi{10.3389/fonc.2021.640820}.

\bibitem[Xu et~al.(2024)Xu, Usuyama, Bagga, Zhang, Rao, Naumann, Wong, Gero,
  Gonz{\'a}lez, Gu, Xu, Wei, Wang, Ma, Wei, Yang, Li, Gao, Rosemon, Bower, Lee,
  Weerasinghe, Wright, Robicsek, Piening, Bifulco, Wang, and
  Poon]{xu2024provgigapath}
Hanwen Xu, Naoto Usuyama, Jaspreet Bagga, et~al.
\newblock A whole-slide foundation model for digital pathology from real-world
  data.
\newblock \emph{Nature}, 630\penalty0 (8015):\penalty0 181--188, 2024.
\newblock \doi{10.1038/s41586-024-07441-w}.

\bibitem[Yan et~al.(2024)Yan, Li, He, and Chen]{yan_prognostic_2024}
Qin Yan, Shuai Li, Lang He, and Nianyong Chen.
\newblock Prognostic implications of tumor-infiltrating lymphocytes in
  non-small cell lung cancer: a systematic review and meta-analysis.
\newblock \emph{Frontiers in Immunology}, 15, 2024.
\newblock \doi{10.3389/fimmu.2024.1476365}.

\bibitem[Yang et~al.(2006)Yang, Lu, Huang, and Wang]{yang_correlation_2006}
Lian-yue Yang, Wei-qun Lu, Geng-wen Huang, and Wei Wang.
\newblock Correlation between {CD105} expression and postoperative recurrence
  and metastasis of hepatocellular carcinoma.
\newblock \emph{BMC Cancer}, 6:\penalty0 110, 2006.
\newblock \doi{10.1186/1471-2407-6-110}.

\bibitem[Yang et~al.(2023)Yang, Hu, Hu, Dai, Zou, Lv, et~al.]{yang_is_2023}
Siqi Yang, Haijie Hu, Yafei Hu, et~al.
\newblock Is tumor necrosis a clinical prognostic factor in
  hepato-biliary-pancreatic cancers? {A} systematic review and meta-analysis.
\newblock \emph{Cancer Medicine}, 12\penalty0 (10):\penalty0 11166--11176,
  2023.
\newblock \doi{10.1002/cam4.5742}.

\bibitem[Yang et~al.(2024)Yang, Shao, Li, Zhang, Yang, Jin,
  et~al.]{yang_prognostic_2024}
Yujing Yang, Xinye Shao, Zhi Li, et~al.
\newblock Prognostic heterogeneity of {Ki67} in non-small cell lung cancer: A
  comprehensive reappraisal on immunohistochemistry and transcriptional data.
\newblock \emph{Journal of Cellular and Molecular Medicine}, 28\penalty0
  (14):\penalty0 e18521, 2024.
\newblock \doi{10.1111/jcmm.18521}.

\bibitem[Yao et~al.(2017)Yao, He, Yang, Wang, Qian, Yang,
  et~al.]{yao_prognostic_2017}
Wei Yao, Jun-chuang He, Yan Yang, et~al.
\newblock The Prognostic Value of Tumor-infiltrating Lymphocytes in
  Hepatocellular Carcinoma: a Systematic Review and Meta-analysis.
\newblock \emph{Scientific Reports}, 7\penalty0 (1):\penalty0 7525, 2017.
\newblock \doi{10.1038/s41598-017-08128-1}.

\bibitem[Yilmaz~Gunes and Cifci(2026)]{yilmaz-gunes_transfer_2026}
G.~Yilmaz~Gunes and M.~A. Cifci.
\newblock {Transfer Learning-Based Quantification of Mitotic Activity and Its
  Prognostic and Molecular Associations in Lung Squamous Cell Carcinoma}.
\newblock \emph{Cancers}, 18\penalty0 (19):\penalty0 3098, 2026.
\newblock \doi{10.3390/cancers18193098}.

\bibitem[Yu et~al.(2023)Yu, Cao, Zhang, Yang, Ma, Zhang,
  et~al.]{yu_prognostic_2023}
Aoyang Yu, Menghan Cao, Kaile Zhang, et~al.
\newblock The prognostic value of the tertiary lymphoid structure in
  gastrointestinal cancers.
\newblock \emph{Frontiers in Immunology}, 14:\penalty0 1256355, 2023.
\newblock \doi{10.3389/fimmu.2023.1256355}.

\bibitem[Yu et~al.(2016)Yu, Zhang, Berry, Altman, R{\'e}, Rubin,
  et~al.]{yu_predicting_2016}
Kun-Hsing Yu, Ce~Zhang, Gerald~J. Berry, et~al.
\newblock Predicting non-small cell lung cancer prognosis by fully automated
  microscopic pathology image features.
\newblock \emph{Nature Communications}, 7:\penalty0 12474, 2016.
\newblock \doi{10.1038/ncomms12474}.

\bibitem[Zapletal et~al.(2023)Zapletal, Vasiljevic, Busson, and
  Matijevic~Glavan]{zapletal_dialog_2023}
Emilija Zapletal, Tea Vasiljevic, Pierre Busson, and Tanja Matijevic~Glavan.
\newblock Dialog beyond the Grave: Necrosis in the Tumor Microenvironment and
  Its Contribution to Tumor Growth.
\newblock \emph{International Journal of Molecular Sciences}, 24\penalty0
  (6):\penalty0 5278, 2023.
\newblock \doi{10.3390/ijms24065278}.

\bibitem[Zhang et~al.(2019)Zhang, He, Wu, Tan, He, Xu,
  et~al.]{zhang_scoring_2019}
Dachuan Zhang, Wenting He, Chao Wu, et~al.
\newblock Scoring System for Tumor-Infiltrating Lymphocytes and Its Prognostic
  Value for Gastric Cancer.
\newblock \emph{Frontiers in Immunology}, 10:\penalty0 71, 2019.
\newblock \doi{10.3389/fimmu.2019.00071}.

\bibitem[Zhang et~al.(2025)Zhang, Chen, Li, Liu, Das, Zhai,
  et~al.]{zhang_prediction_2025}
Huibo Zhang, Lulu Chen, Lan Li, et~al.
\newblock Prediction and analysis of tumor infiltrating lymphocytes across 28
  cancers by {TILScout} using deep learning.
\newblock \emph{npj Precision Oncology}, 9\penalty0 (1):\penalty0 76, 2025.
\newblock \doi{10.1038/s41698-025-00866-0}.

\bibitem[Zhang et~al.(2021)Zhang, Qu, Liu, Li, Zhang, Han,
  et~al.]{zhang_prognostic_2021}
Na-Na Zhang, Feng-Jin Qu, Hao Liu, et~al.
\newblock Prognostic impact of tertiary lymphoid structures in breast cancer
  prognosis: a systematic review and meta-analysis.
\newblock \emph{Cancer Cell International}, 21\penalty0 (1):\penalty0 536,
  2021.
\newblock \doi{10.1186/s12935-021-02242-x}.

\bibitem[Zheng et~al.(2022)Zheng, Yang, Ni, Yang, Jiao, Wu, Xiong, Wang, Jian,
  Jiang, Wang, Chen, and Liu]{zheng_quantitative_2022}
Q.~Zheng, R.~Yang, X.~Ni, et~al.
\newblock {Quantitative Assessment of Tumor-Infiltrating Lymphocytes Using
  Machine Learning Predicts Survival in Muscle-Invasive Bladder Cancer}.
\newblock \emph{Journal of Clinical Medicine}, 11\penalty0 (23):\penalty0 7081,
  2022.
\newblock \doi{10.3390/jcm11237081}.

\bibitem[Zou et~al.(2023)Zou, Lin, Cheng, Chen, Wang, Ma, Liu, Dai, Tasiheng,
  Yan, Hou, Ding, Chen, Yu, Wang, and Liu]{zou_characterization_2023}
X.~Zou, X.~Lin, H.~Cheng, et~al.
\newblock {Characterization of intratumoral tertiary lymphoid structures in
  pancreatic ductal adenocarcinoma: cellular properties and prognostic
  significance}.
\newblock \emph{Journal for ImmunoTherapy of Cancer}, 11\penalty0 (6):\penalty0
  e006698, 2023.
\newblock \doi{10.1136/jitc-2023-006698}.

\bibitem[Şeker et~al.(2026)Şeker, Mülkem, Yılmaz, Canaz, Demir, Yıldız,
  Ağdaş, and Bilgin]{seker_prognostic_2026}
Nazlı~Sena Şeker, Osman~Furkan Mülkem, Evrim Yılmaz, et~al.
\newblock Prognostic evaluation of dirty necrosis and tumor necrosis in gastric
  cancers.
\newblock \emph{Scientific Reports}, 16\penalty0 (1):\penalty0 6376, 2026.
\newblock \doi{10.1038/s41598-026-39605-1}.

\end{thebibliography}

\newpage
\appendix

\section{Quality Control and Exclusions}
\label{app:qc}

Only primary-tumor diagnostic slides (TCGA sample type 01) are considered. A slide passes quality control (QC) if HETA's tissue quality control reports at least 20\% valid tissue, at most 20\% tissue artifact, and at most 20\% out-of-focus area, each as a fraction of the tissue area, and if HETA detects at least 500 carcinoma cells on the slide. The carcinoma cell floor removes slides that are of good quality but contain little or no tumor.

Because a hazard ratio per standard deviation can be driven by a few extreme values, we exclude patients whose sTILs lie more than three standard deviations from the mean of their cancer type; this affects 66 of 4{,}012 patients (1.6\%). The other biomarkers are not screened.

\begin{table}[htbp]
\centering
\caption{Slides and patients remaining after each quality-control and exclusion step, per cancer type.}
\label{tab:qc}
\footnotesize
\begingroup
\setlength{\tabcolsep}{2.5pt}
\resizebox{\ifdim\width>\linewidth\linewidth\else\width\fi}{!}{%
\begin{tabular}{@{}lrrrrrrrrrrr@{}}
\toprule
 & \multicolumn{1}{l}{\rlap{\rotatebox{60}{Bladder}}} & \multicolumn{1}{l}{\rlap{\rotatebox{60}{Breast}}} & \multicolumn{1}{l}{\rlap{\rotatebox{60}{Colorectal}}} & \multicolumn{1}{l}{\rlap{\rotatebox{60}{Head and neck}}} & \multicolumn{1}{l}{\rlap{\rotatebox{60}{Liver}}} & \multicolumn{1}{l}{\rlap{\rotatebox{60}{Lung adenocarcinoma}}} & \multicolumn{1}{l}{\rlap{\rotatebox{60}{Lung squamous}}} & \multicolumn{1}{l}{\rlap{\rotatebox{60}{Ovarian}}} & \multicolumn{1}{l}{\rlap{\rotatebox{60}{Pancreatic}}} & \multicolumn{1}{l}{\rlap{\rotatebox{60}{Stomach}}} & \multicolumn{1}{l}{\rlap{\rotatebox{60}{All}}} \\
\midrule
\multicolumn{12}{l}{\textit{Slides}} \\
OpenTME slides & 457 & 1125 & 600 & 472 & 372 & 529 & 512 & 105 & 209 & 400 & 4781 \\
Primary tumor & 457 & 1124 & 599 & 472 & 372 & 528 & 512 & 105 & 203 & 400 & 4772 \\
Valid tissue ($\geq$ 20\%) & 457 & 1122 & 596 & 470 & 372 & 526 & 512 & 105 & 203 & 400 & 4763 \\
Artifact ($\leq$ 20\%) & 456 & 1113 & 587 & 467 & 371 & 523 & 510 & 105 & 203 & 398 & 4733 \\
Out of focus ($\leq$ 20\%) & 456 & 1110 & 582 & 463 & 371 & 511 & 499 & 104 & 203 & 394 & 4693 \\
Carcinoma cells ($\geq$ 500) & 454 & 1101 & 576 & 456 & 366 & 507 & 494 & 104 & 198 & 390 & 4646 \\
One slide per patient & 383 & 1035 & 571 & 438 & 358 & 451 & 464 & 104 & 179 & 366 & 4349 \\
\midrule
\multicolumn{12}{l}{\textit{Clinical}} \\
Clinical record & 383 & 1035 & 571 & 438 & 358 & 451 & 464 & 104 & 179 & 366 & 4349 \\
No prior treatment & 374 & 1022 & 568 & 428 & 357 & 449 & 458 & 104 & 178 & 366 & 4304 \\
No neoadjuvant/induction & 353 & 1022 & 568 & 428 & 357 & 449 & 458 & 104 & 178 & 366 & 4283 \\
Female (breast, ovarian) & 353 & 1010 & 568 & 428 & 357 & 449 & 458 & 104 & 178 & 366 & 4271 \\
Stage known & 351 & 988 & 547 & 380 & 334 & 442 & 454 & 102 & 176 & 360 & 4134 \\
Age, sex, survival known & 350 & 987 & 546 & 379 & 333 & 424 & 442 & 102 & 176 & 352 & 4091 \\
OS follow-up ($\geq$ 1 day) & 349 & 975 & 525 & 379 & 328 & 421 & 442 & 102 & 175 & 345 & 4041 \\
PFI follow-up ($\geq$ 1 day) & 349 & 975 & 523 & 379 & 328 & 421 & 442 & 102 & 175 & 345 & 4039 \\
\midrule
\multicolumn{12}{l}{\textit{Merged}} \\
All biomarkers defined & 349 & 975 & 523 & 379 & 328 & 421 & 442 & 102 & 174 & 345 & 4038 \\
Stage with $\geq$ 10 patients & 347 & 975 & 523 & 379 & 324 & 421 & 436 & 96 & 166 & 345 & 4012 \\
sTILs within 3 SD & 342 & 961 & 514 & 373 & 317 & 413 & 429 & 95 & 162 & 340 & 3946 \\
In analysis & 342 & 961 & 514 & 373 & 317 & 413 & 429 & 95 & 162 & 340 & 3946 \\
\bottomrule
\end{tabular}%
}
\endgroup
\end{table}

Table~\ref{tab:qc} lists the number of slides and patients that remain after each step, per cancer type.

\section{Survival Analysis for the Progression-Free Interval}
\label{app:pfi}

\begin{figure}[htbp]
  \centering
  \includegraphics[width=0.75\textwidth,height=1.0\textheight,keepaspectratio]{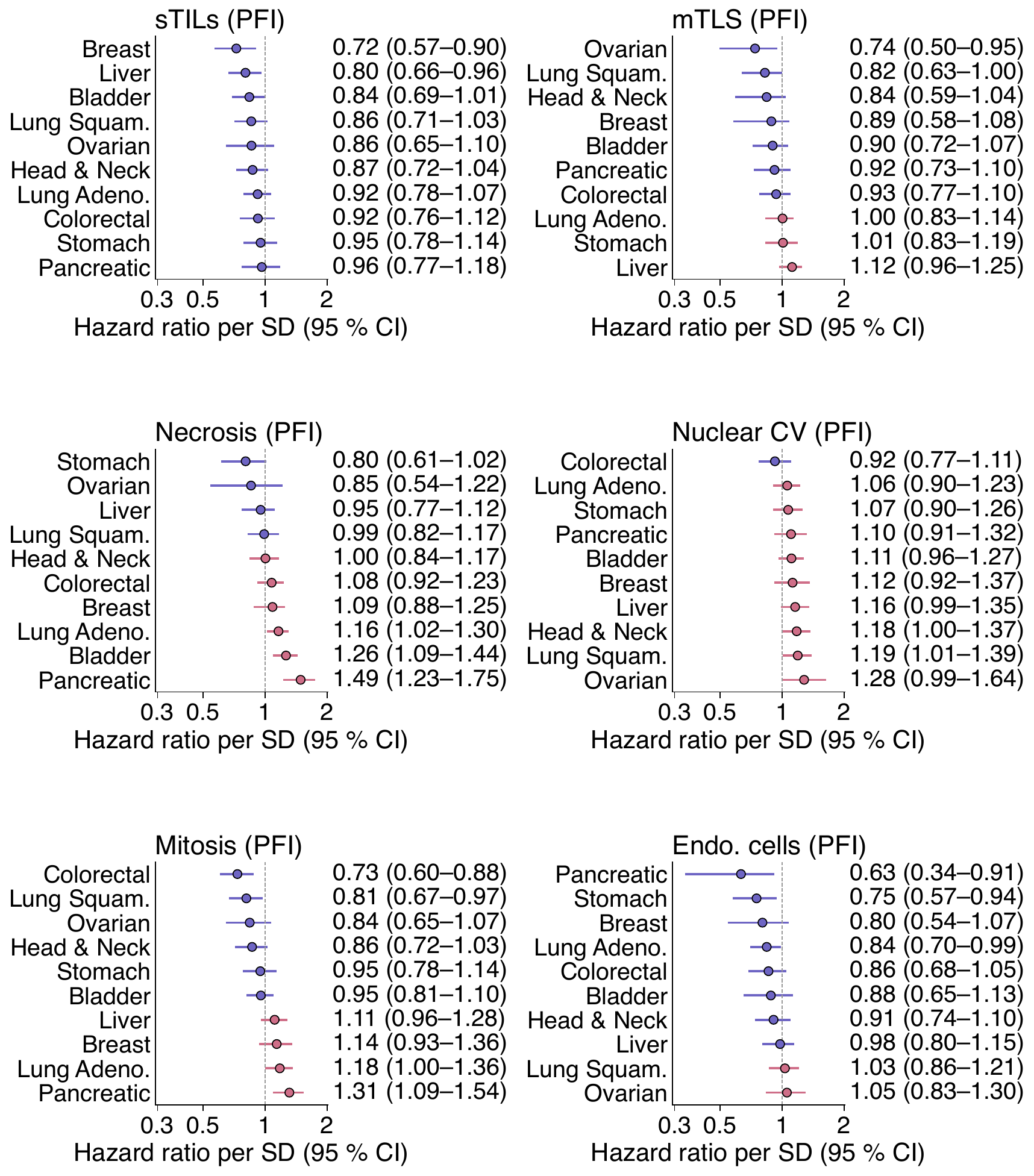}
  \caption{\textbf{Hazard ratios for the progression-free interval.} Hazard ratios per standard deviation with 95\% confidence intervals for the progression-free interval (PFI), from Cox models that add the biomarker to the clinical baseline, as in Fig.~\ref{fig:2}c.}
  \label{apd:forrest_pfi}
\end{figure}

For the progression-free interval, 16 of the 60 combinations of biomarker and cancer type were prognostic and 6 suggestive (Fig.~\ref{fig:2}d; Table~\ref{tab:likelihood_ratio_single_PFI}). All 23 results that were prognostic for overall survival had a hazard ratio in the same direction for the progression-free interval (Fig.~\ref{apd:forrest_pfi}).

\section{Biomarker Definitions and HETA Readouts}
\label{app:features}
Table~\ref{tab:readouts} lists the OpenTME v2.0 readouts each biomarker is computed from.

\begin{table}[htbp]
  \centering
  \caption{\textbf{OpenTME v2.0 readouts behind each biomarker.} Tables and columns of the per-slide readouts \citep{galama2026} from which each biomarker is computed (Section~\ref{sec:biomarkers}). TC, tumor core; IIM, inner invasive margin; WTR, whole tumor region (TC and IIM).}
  \label{tab:readouts}
  \small
  \begin{tabular}{@{}>{\raggedright\arraybackslash}p{3.0cm}>{\raggedright\arraybackslash}p{10.1cm}@{}}
    \toprule
    Biomarker & Computation from OpenTME readouts \\
    \midrule
    mTLS & \path{TLS_COUNT} of mature TLS in \path{tertiary_lymphoid_structure_slide_stats}; absent values set to zero \\
    sTILs & Lymphocyte \path{CELL_COUNT} in stroma in TC and IIM (\path{tissue_segmentation_and_tumor_zone_cell_aggregates}) divided by the stroma \path{AREA_ABSOLUTE} in TC and IIM (\path{tissue_segmentation_and_tumor_zone_stats}) \\
    Mitosis & \path{CELL_DENSITY} of mitoses in carcinoma in \path{tissue_segmentation_cell_aggregates} \\
    Nuclear Pleomorphism & Coefficient of variation pooled from \path{NUCLEUS_MEAN_AREA}, \path{NUCLEUS_STD_AREA} and \path{CELL_COUNT} of carcinoma cells in all tumor zones and all tissue types except necrosis and blood (\path{tissue_segmentation_and_tumor_zone_cell_aggregates}) \\
    Necrosis & \path{AREA_FRACTION} of necrosis in \path{tissue_segmentation_stats} \\
    Endothelial Cells & Endothelial-cell \path{CELL_COUNT} in stroma in TC and IIM divided by the stroma \path{AREA_ABSOLUTE} in TC and IIM (tables as for sTILs) \\
    \bottomrule
  \end{tabular}
\end{table}

\section{Literature Behind the Expected Effects}
\label{app:expectations}
Table~\ref{tab:expectations} lists the studies behind the expected effects in Table~\ref{tab:concordance}. We assigned each expectation by a fixed rule: (1) the direction of the pooled estimate of the most recent meta-analysis for the cancer type, otherwise of the largest cohort study; (2) inconsistent ($\sim$) instead, when studies of similar size in the same cancer type report the opposite direction, or when the meta-analysis or largest study finds that the direction depends on the location of the measurement in a way a whole-slide readout cannot resolve; (3) no evidence ($\emptyset$) when we found no study.

\begin{longtable}{@{}>{\raggedright\arraybackslash}p{1.9cm}c>{\raggedright\arraybackslash}p{9.9cm}@{}}
  \caption{\textbf{Literature behind the expected effects in Table~\ref{tab:concordance}.} $\downarrow$ protective, $\uparrow$ adverse, $\sim$ inconsistent evidence, $\emptyset$ no evidence found.}
  \label{tab:expectations} \\
  \toprule
  Cancer type & Expected & Evidence \\
  \midrule
  \endfirsthead
  \toprule
  Cancer type & Expected & Evidence \\
  \midrule
  \endhead
  \bottomrule
  \endfoot
  \multicolumn{3}{@{}l}{\textit{mTLS}} \\
  Bladder & $\downarrow$ & TLS independently favorable in muscle-invasive disease \citep{teng_tertiary_2025, lin_tertiary_2024}; not independent for disease-free survival in a mixed cohort \citep{ma_presence_2023} \\
  Breast & $\downarrow$ & TLS favorable in a meta-analysis (OS HR 0.61) \citep{zhang_prognostic_2021}; peritumoral TLS adverse \citep{sofopoulos_prognostic_2019} \\
  Colorectal & $\downarrow$ & Crohn's-like lymphoid reaction associated with longer survival \citep{rozek_tumor-infiltrating_2016}; TLS favorable in gastrointestinal cancers \citep{yu_prognostic_2023} \\
  Head and neck & $\downarrow$ & Absence of TLS associated with shorter overall survival in a meta-analysis (HR 2.20) \citep{freitasdemorais_prognostic_2026} \\
  Liver & $\sim$ & Intratumoral TLS favorable \citep{calderaro_intra-tumoral_2019}, peritumoral TLS not prognostic \citep{hu_prognostic_2024}; lymphoid structures in the non-tumoral liver adverse \citep{finkin_ectopic_2015} \\
  Lung adeno. & $\downarrow$ & TLS favorable in NSCLC \citep{dieunosjean2008tls} and in resected stage IB adenocarcinoma \citep{tamiya_impact_2022} \\
  Lung squam. & $\downarrow$ & TLS density the strongest independent prognostic factor, with germinal centers determining its value \citep{silina_germinal_2018}; mature TLS favorable \citep{chen_tertiary_2026} \\
  Ovarian & $\downarrow$ & TLS with plasma cells associated with superior prognosis in high-grade serous carcinoma \citep{kroeger_tumor-infiltrating_2016}; TLS-high tumors with longer progression-free survival \citep{lu_tumor_2023} \\
  Pancreatic & $\downarrow$ & Intratumoral TLS with germinal-center features favorable \citep{castino_spatial_2015}; intratumoral TLS favorable in 380 untreated patients \citep{zou_characterization_2023}; mature-TLS gene signature associated with longer survival under chemoimmunotherapy \citep{kinker_mature_2023} \\
  Stomach & $\downarrow$ & TLS favorable in gastrointestinal cancers \citep{yu_prognostic_2023} and in gastric cancer \citep{he_high_2020}; whole-slide TLS count not independently prognostic \citep{kemi_tertiary_2023} \\
  \midrule
  \multicolumn{3}{@{}l}{\textit{sTILs}} \\
  Bladder & $\downarrow$ & Stromal TILs on H\&E independently favorable after cystectomy \citep{sikic_utility_2022, ledderose_tumor-infiltrating_2022}; machine-learning TIL scores independently favorable \citep{zheng_quantitative_2022}; automated TIL density in the tumor center, but not at the invasive front, favorable \citep{lee_prognostic_2026}; immune-rich tumors favorable \citep{pfannstiel_tumor_2019} \\
  Breast & $\downarrow$ & Stromal TILs favorable \citep{loi_tumor-infiltrating_2019, leon-ferre_tumor-infiltrating_2024}; direction depends on subtype \citep{denkert_tumour-infiltrating_2018} \\
  Colorectal & $\downarrow$ & Stromal TILs on H\&E favorable \citep{fuchs_assessment_2020, idos_prognostic_2020}, independently of MSI \citep{wankhede_clinical_2024}; T-cell density by IHC \citep{pages_international_2018} \\
  Head and neck & $\downarrow$ & TILs on H\&E favorable in a meta-analysis (OS HR 0.47) \citep{torri_prognostic_2024} \\
  Liver & $\downarrow$ & TILs on H\&E favorable \citep{du_evaluating_2022}; CD3$^+$ and CD8$^+$ TILs favorable in a meta-analysis \citep{yao_prognostic_2017}; immune-rich class favorable \citep{sia_identification_2017} \\
  Lung (both) & $\downarrow$ & Lymphocytic infiltration favorable in resected NSCLC \citep{brambilla_prognostic_2016, yan_prognostic_2024} \\
  Ovarian & $\downarrow$ & Stromal CD8$^+$ TILs favorable in a meta-analysis of high-grade serous carcinoma \citep{hao_prognostic_2020}; evidence strongest for intraepithelial TILs, stromal TILs not prognostic in an earlier meta-analysis \citep{li_prognostic_2017} \\
  Pancreatic & $\downarrow$ & CD8$^+$ T-cell infiltration (IHC) favorable \citep{australian_pancreatic_cancer_genome_initiative_identification_2017, carstens_spatial_2017} \\
  Stomach & $\downarrow$ & TILs on H\&E favorable \citep{zhang_scoring_2019}; T-cell densities (IHC) favorable \citep{lee_prognostic_2008, jiang_immunoscore_2018} \\
  \midrule
  \multicolumn{3}{@{}l}{\textit{Mitosis}} \\
  Bladder & $\uparrow$ & Ki-67 adverse in a meta-analysis \citep{tian_clinicopathological_2016}; deep-learning mitotic count adverse \citep{kalsnes_applicability_2026}; high Ki-67 favorable under chemoradiation \citep{tanabe_high_2015} \\
  Breast & $\uparrow$ & Mitotic count is part of the histological grade \citep{elston1991grade}; deep-learning mitotic count adverse \citep{kalsnes_applicability_2026} \\
  Colorectal & $\sim$ & High Ki-67 independently favorable \citep{melling_high_2016}; adverse in a meta-analysis \citep{luo_increased_2019}; deep-learning mitotic count not prognostic \citep{kalsnes_applicability_2026} \\
  Head and neck & $\uparrow$ & Ki-67 adverse in a meta-analysis of oral squamous cell carcinoma \citep{xie_what_2016} and in oropharyngeal squamous cell carcinoma independently of HPV status \citep{liu_ki67_2015} \\
  Liver & $\uparrow$ & Mitotic index independently adverse after hepatectomy \citep{ha_prognostic_2016}; high mitotic index associated with early recurrence \citep{choi_prognostic_2025}; mitoses adverse in univariable analysis only \citep{lauwers_prognostic_2002} \\
  Lung adeno. & $\uparrow$ & Mitotic count predicts recurrence in stage I disease \citep{kadota_grading_2012, duhig_mitosis_2015}; high Ki-67 adverse \citep{warth_tumour_2014, yang_prognostic_2024, kameda_prognostic_2026} \\
  Lung squam. & $\downarrow$ & High Ki-67 favorable \citep{warth_tumour_2014}, also in a meta-analysis \citep{yang_prognostic_2024}; high Ki-67 associated with earlier recurrence but not with overall survival \citep{kameda_prognostic_2026}; deep-learning mitotic activity adverse in TCGA-LUSC \citep{yilmaz-gunes_transfer_2026} \\
  Ovarian & $\uparrow$ & High Ki-67 adverse in a meta-analysis (OS HR 1.35) \citep{qiu_high_2019} \\
  Pancreatic & $\uparrow$ & Volume-corrected mitotic index the strongest independent histological factor \citep{eskelinen_prognostic_1991}; Ki-67 adverse \citep{pergolini_prognostic_2019} \\
  Stomach & $\uparrow$ & Ki-67 adverse in a meta-analysis \citep{xiong_ki-67_2019} \\
  \midrule
  \multicolumn{3}{@{}l}{\textit{Nuclear Pleomorphism}} \\
  Bladder & $\emptyset$ & Nuclear atypia defines the grade, but muscle-invasive tumors are almost uniformly high grade \\
  Breast & $\uparrow$ & Nuclear pleomorphism is part of the histological grade \citep{elston1991grade} \\
  Colorectal & $\emptyset$ & -- \\
  Head and neck & $\emptyset$ & -- \\
  Liver & $\uparrow$ & Nuclear features define the Edmondson--Steiner grade \citep{edmondson_primary_1954}; nuclear grade independently adverse after resection \citep{lauwers_prognostic_2002}; cytological atypia marks high-risk regions in a deep-learning model \citep{liu_deep_2022}; high nuclear ploidy adverse \citep{bou-nader_polyploidy_2020, cordier_intratumour_2026} \\
  Lung adeno. & $\uparrow$ & Nuclear grade and nuclear atypia prognostic \citep{nakazato_nuclear_2010, kadota_grading_2012} \\
  Lung squam. & $\emptyset$ & Nuclear size evaluated for grading, but only tumor budding independently prognostic \citep{mino-kenudson_grading_2026} \\
  Ovarian & $\uparrow$ & Standard deviation of the nuclear area predicted survival in serous carcinoma (univariable) \citep{palmer_prognostic_2008} \\
  Pancreatic & $\uparrow$ & Standard deviation of the nuclear area predicted survival (univariable) \citep{eskelinen_prognostic_1991} \\
  Stomach & $\emptyset$ & -- \\
  \midrule
  \multicolumn{3}{@{}l}{\textit{Necrosis}} \\
  Bladder & $\uparrow$ & Necrosis independently adverse after cystectomy \citep{ord_investigation_2007}; associated with shorter progression-free survival in non-muscle-invasive disease \citep{culpan_prognostic_2022} \\
  Breast & $\uparrow$ & Confluent necrosis predicted early recurrence and death \citep{gilchrist_tumor_1993} \\
  Colorectal & $\uparrow$ & Necrosis independently predicted cancer-specific survival \citep{kastinen_establishing_2024} \\
  Head and neck & $\uparrow$ & Pretreatment necrosis predicted shorter survival after neoadjuvant therapy \citep{koskenniemi_histological_2025} \\
  Liver & $\uparrow$ & Necrosis independently predicted overall and recurrence-free survival \citep{kuo_tumor_2023}; adverse in a meta-analysis of hepato-biliary-pancreatic cancers \citep{yang_is_2023} \\
  Lung (both) & $\uparrow$ & Extensive necrosis independently prognostic in resected NSCLC \citep{swinson_tumour_2002} \\
  Ovarian & $\emptyset$ & -- \\
  Pancreatic & $\uparrow$ & Necrosis independently predicted survival after resection \citep{hiraoka_tumour_2010, dong_validation_2026}; adverse in a meta-analysis \citep{yang_is_2023} \\
  Stomach & $\sim$ & Presence of necrosis not prognostic; dirty necrosis favorable \citep{seker_prognostic_2026} \\
  \midrule
  \multicolumn{3}{@{}l}{\textit{Endothelial Cells}} \\
  Bladder & $\uparrow$ & Hot-spot microvessel density adverse \citep{bochner_angiogenesis_1995, huang_microvessel_2014}; associated with intense inflammation and favorable in one cohort \citep{offersen_intense_2002} \\
  Breast & $\uparrow$ & Hot-spot microvessel density adverse in a meta-analysis \citep{uzzan_microvessel_2004} \\
  Colorectal & $\uparrow$ & Hot-spot microvessel density adverse in a meta-analysis \citep{desguetz_microvessel_2006} \\
  Head and neck & $\uparrow$ & Microvessel density adverse in a meta-analysis (OS HR 1.66) \citep{dong_prognostic_2020} \\
  Liver & $\sim$ & CD105- but not CD34-defined microvessel density prognostic \citep{yang_correlation_2006}; vessels encapsulating tumor clusters adverse \citep{huang_vessels_2022} \\
  Lung (both) & $\uparrow$ & Hot-spot microvessel density adverse in a meta-analysis \citep{meert_role_2002} \\
  Ovarian & $\uparrow$ & Microvessel density adverse in a meta-analysis (OS HR 1.84) \citep{he_microvessel_2015} \\
  Pancreatic & $\sim$ & Hot-spot microvessel density adverse in a meta-analysis \citep{ntellas_microvessel_2019}; high CD31 expression, interpreted as mature vessels, favorable in TCGA \citep{katsuta_pancreatic_2019}; tumors hyperdense on CT, with higher microvessel density, favorable \citep{xu_hyperdense_2021} \\
  Stomach & $\uparrow$ & Hot-spot microvessel density adverse in a meta-analysis \citep{hong_clinicopathological_2017} \\
\end{longtable}

\section{Orthogonal Validation}
\label{app:validation}
Table~\ref{tab:validation} lists Spearman's $\rho$ of each biomarker with its molecular counterpart in every cancer type (Section~\ref{sec:stats}).
The correlation was positive in 38 of 39 combinations of biomarker and cancer type and significant ($p<0.05$) in 36.
Across cancer types, the median $\rho$ was 0.45 for sTILs and \textit{CD3E} expression (range 0.25--0.65), 0.45 for mitosis and \textit{MKI67} expression (0.08--0.69), 0.37 for necrosis and the Ragnum hypoxia score (0.09--0.49), and 0.32 for nuclear pleomorphism and the subclonal genome fraction (0.00--0.40).
The molecular data were measured on a separate frozen portion of each tumor rather than on the diagnostic slide, so heterogeneity within the tumor limits the correlation that can be reached.
The 3 non-significant correlations were mitosis ($\rho = 0.08$) and necrosis (0.09) in colorectal cancer and nuclear pleomorphism in ovarian cancer (0.00, 95\% CI $-0.27$ to 0.26), where only 56 patients had a subclonal genome fraction.
Mitosis varied least between patients in colorectal cancer (upper quartile 2.1-fold the lower; Table~\ref{tab:distributions}), which may limit the correlation that can be observed.
For necrosis, the weak correlation is consistent with the gland-forming architecture of colorectal cancer, in which dead cells collect inside the glands (dirty necrosis) without experiencing a lack of oxygen \citep{kastinen_establishing_2024, seker_prognostic_2026}.
mTLS and endothelial cells were not compared, as bulk molecular data offer no comparably specific counterpart.

\begin{table}
\centering
\caption{Spearman correlation of each biomarker with a molecular measurement of the same tumor, per cancer type. No hypoxia score is available for stomach cancer.}
\label{tab:validation}
\footnotesize
\setlength{\tabcolsep}{2.5pt}
\resizebox{\ifdim\width>\linewidth\linewidth\else\width\fi}{!}{%
\begin{tabular}{@{}lrrrrrrrrrr@{}}
\toprule
 & \multicolumn{1}{l}{\rlap{\rotatebox{60}{Bladder}}} & \multicolumn{1}{l}{\rlap{\rotatebox{60}{Breast}}} & \multicolumn{1}{l}{\rlap{\rotatebox{60}{Colorectal}}} & \multicolumn{1}{l}{\rlap{\rotatebox{60}{Head and neck}}} & \multicolumn{1}{l}{\rlap{\rotatebox{60}{Liver}}} & \multicolumn{1}{l}{\rlap{\rotatebox{60}{Lung adenocarcinoma}}} & \multicolumn{1}{l}{\rlap{\rotatebox{60}{Lung squamous}}} & \multicolumn{1}{l}{\rlap{\rotatebox{60}{Ovarian}}} & \multicolumn{1}{l}{\rlap{\rotatebox{60}{Pancreatic}}} & \multicolumn{1}{l}{\rlap{\rotatebox{60}{Stomach}}} \\
\midrule
sTILs vs.\ \textit{CD3E} expression & $0.45$ & $0.51$ & $0.31$ & $0.44$ & $0.53$ & $0.50$ & $0.41$ & $0.65$ & $0.25$ & $0.32$ \\
Mitosis vs.\ \textit{MKI67} expression & $0.45$ & $0.66$ & $0.08$ & $0.20$ & $0.69$ & $0.65$ & $0.37$ & $0.45$ & $0.48$ & $0.33$ \\
Necrosis vs.\ Ragnum hypoxia score & $0.21$ & $0.49$ & $0.09$ & $0.20$ & $0.39$ & $0.47$ & $0.24$ & $0.37$ & $0.37$ & -- \\
Nuclear Pleomorphism vs.\ subclonal genome fraction & $0.40$ & $0.34$ & $0.32$ & $0.22$ & $0.37$ & $0.34$ & $0.12$ & $0.00$ & $0.26$ & $0.31$ \\
\bottomrule
\end{tabular}%
}
\end{table}

\section{Detailed Results}
\label{app:det_red}

\begin{table}
\centering
\caption{Spearman correlation of each biomarker pair per cancer type, with the random-effects pooled value, its 95\% interval, and its heterogeneity I$^2$.}
\label{tab:correlations}
\footnotesize
\setlength{\tabcolsep}{2.5pt}
\resizebox{\ifdim\width>\linewidth\linewidth\else\width\fi}{!}{%
\begin{tabular}{@{}lrrrrrrrrrrrrrr@{}}
\toprule
 & \multicolumn{1}{l}{\rlap{\rotatebox{60}{Bladder}}} & \multicolumn{1}{l}{\rlap{\rotatebox{60}{Breast}}} & \multicolumn{1}{l}{\rlap{\rotatebox{60}{Colorectal}}} & \multicolumn{1}{l}{\rlap{\rotatebox{60}{Head and neck}}} & \multicolumn{1}{l}{\rlap{\rotatebox{60}{Liver}}} & \multicolumn{1}{l}{\rlap{\rotatebox{60}{Lung adenocarcinoma}}} & \multicolumn{1}{l}{\rlap{\rotatebox{60}{Lung squamous}}} & \multicolumn{1}{l}{\rlap{\rotatebox{60}{Ovarian}}} & \multicolumn{1}{l}{\rlap{\rotatebox{60}{Pancreatic}}} & \multicolumn{1}{l}{\rlap{\rotatebox{60}{Stomach}}} & \multicolumn{1}{l}{\rlap{\rotatebox{60}{Pooled}}} & \multicolumn{1}{l}{\rlap{\rotatebox{60}{Pooled lower}}} & \multicolumn{1}{l}{\rlap{\rotatebox{60}{Pooled upper}}} & \multicolumn{1}{l}{\rlap{\rotatebox{60}{I$^2$ (\%)}}} \\
\midrule
sTILs + mTLS & $0.17$ & $0.31$ & $-0.01$ & $0.17$ & $0.08$ & $0.21$ & $0.23$ & $0.18$ & $0.17$ & $0.24$ & $0.18$ & $0.11$ & $0.24$ & 78 \\
sTILs + Necrosis & $-0.14$ & $0.20$ & $-0.13$ & $-0.23$ & $-0.10$ & $-0.25$ & $-0.18$ & $-0.24$ & $-0.12$ & $0.00$ & $-0.12$ & $-0.22$ & $0.00$ & 92 \\
sTILs + Nuclear Pleomorphism & $0.22$ & $0.30$ & $0.01$ & $0.20$ & $0.11$ & $0.14$ & $0.02$ & $-0.01$ & $0.03$ & $0.11$ & $0.12$ & $0.04$ & $0.20$ & 83 \\
sTILs + Mitosis & $0.03$ & $0.40$ & $0.01$ & $-0.01$ & $0.04$ & $-0.09$ & $0.05$ & $0.10$ & $0.11$ & $0.05$ & $0.07$ & $-0.05$ & $0.19$ & 93 \\
sTILs + Endothelial Cells & $0.36$ & $0.45$ & $0.38$ & $0.58$ & $0.32$ & $0.33$ & $0.31$ & $0.22$ & $0.45$ & $0.28$ & $0.38$ & $0.31$ & $0.44$ & 80 \\
mTLS + Necrosis & $-0.04$ & $0.14$ & $-0.10$ & $0.04$ & $-0.02$ & $-0.10$ & $-0.17$ & $-0.17$ & $0.00$ & $-0.24$ & $-0.06$ & $-0.14$ & $0.02$ & 85 \\
mTLS + Nuclear Pleomorphism & $0.03$ & $0.09$ & $-0.06$ & $-0.05$ & $0.05$ & $-0.01$ & $-0.06$ & $0.00$ & $-0.14$ & $-0.02$ & $-0.01$ & $-0.06$ & $0.04$ & 49 \\
mTLS + Mitosis & $0.15$ & $0.18$ & $-0.13$ & $0.18$ & $-0.09$ & $-0.02$ & $0.06$ & $-0.10$ & $0.18$ & $-0.09$ & $0.03$ & $-0.05$ & $0.12$ & 86 \\
mTLS + Endothelial Cells & $-0.18$ & $0.10$ & $-0.28$ & $0.12$ & $0.01$ & $0.06$ & $0.03$ & $0.03$ & $-0.03$ & $-0.21$ & $-0.04$ & $-0.13$ & $0.06$ & 89 \\
Necrosis + Nuclear Pleomorphism & $0.25$ & $0.25$ & $0.10$ & $0.08$ & $0.29$ & $0.07$ & $-0.08$ & $-0.03$ & $-0.01$ & $-0.03$ & $0.10$ & $0.01$ & $0.18$ & 86 \\
Necrosis + Mitosis & $0.17$ & $0.51$ & $0.06$ & $0.07$ & $0.34$ & $0.49$ & $0.27$ & $0.37$ & $0.30$ & $0.34$ & $0.30$ & $0.18$ & $0.41$ & 94 \\
Necrosis + Endothelial Cells & $0.05$ & $0.29$ & $-0.17$ & $-0.07$ & $-0.04$ & $0.07$ & $0.01$ & $-0.05$ & $-0.02$ & $0.48$ & $0.06$ & $-0.07$ & $0.20$ & 94 \\
Nuclear Pleomorphism + Mitosis & $0.07$ & $0.31$ & $0.14$ & $-0.16$ & $0.35$ & $0.22$ & $-0.18$ & $-0.14$ & $0.11$ & $0.17$ & $0.10$ & $-0.03$ & $0.22$ & 93 \\
Nuclear Pleomorphism + Endothelial Cells & $-0.01$ & $0.10$ & $-0.20$ & $0.03$ & $-0.12$ & $-0.21$ & $-0.12$ & $-0.18$ & $-0.10$ & $-0.05$ & $-0.08$ & $-0.16$ & $0.00$ & 83 \\
Mitosis + Endothelial Cells & $-0.07$ & $0.27$ & $0.11$ & $0.03$ & $0.12$ & $-0.07$ & $0.12$ & $0.20$ & $0.07$ & $0.18$ & $0.10$ & $0.02$ & $0.18$ & 84 \\
\bottomrule
\end{tabular}%
}
\end{table}

\begin{table}
\centering
\caption{Median (first--third quartile) of each biomarker per cancer type.}
\label{tab:distributions}
\footnotesize
\setlength{\tabcolsep}{2.5pt}
\resizebox{\ifdim\width>\linewidth\linewidth\else\width\fi}{!}{%
\begin{tabular}{@{}lrrrrrr@{}}
\toprule
 & \multicolumn{1}{l}{\rlap{\rotatebox{60}{sTILs (per mm$^2$)}}} & \multicolumn{1}{l}{\rlap{\rotatebox{60}{mTLS (count)}}} & \multicolumn{1}{l}{\rlap{\rotatebox{60}{Necrosis (\%)}}} & \multicolumn{1}{l}{\rlap{\rotatebox{60}{Nuclear Pleomorphism (CV)}}} & \multicolumn{1}{l}{\rlap{\rotatebox{60}{Mitosis (per mm$^2$)}}} & \multicolumn{1}{l}{\rlap{\rotatebox{60}{Endothelial Cells (per mm$^2$)}}} \\
\midrule
Bladder & 1383 (839--2211) & 0 (0--1.75) & 1.19 (0.24--4.03) & 0.43 (0.39--0.48) & 15.4 (8.52--23.6) & 91.4 (52.5--168) \\
Breast & 718 (435--1417) & 0 (0--0) & 0.12 (0.02--0.77) & 0.42 (0.38--0.46) & 8.40 (3.63--18.7) & 56.0 (35.1--89.0) \\
Colorectal & 1469 (999--2040) & 0 (0--1) & 3.53 (1.80--6.62) & 0.45 (0.43--0.48) & 49.8 (33.5--70.4) & 209 (123--333) \\
Head and neck & 2018 (1204--3229) & 0 (0--0) & 1.95 (0.69--4.99) & 0.48 (0.44--0.51) & 15.8 (9.59--27.2) & 118 (75.0--182) \\
Liver & 1394 (772--2355) & 0 (0--0) & 0.08 (0.01--0.73) & 0.39 (0.35--0.44) & 5.61 (2.00--14.7) & 111 (66.1--185) \\
Lung adenocarcinoma & 2504 (1747--3674) & 0 (0--0) & 1.79 (0.61--6.00) & 0.45 (0.41--0.49) & 7.77 (2.73--17.6) & 110 (74.1--162) \\
Lung squamous & 2015 (1387--2798) & 0 (0--1) & 5.79 (2.01--12.1) & 0.46 (0.43--0.49) & 30.1 (18.5--42.3) & 96.4 (67.8--148) \\
Ovarian & 608 (447--935) & 0 (0--0) & 1.58 (0.73--4.42) & 0.44 (0.41--0.47) & 31.6 (16.6--52.2) & 123 (65.6--197) \\
Pancreatic & 691 (516--1010) & 0 (0--2.75) & 0.88 (0.29--2.28) & 0.47 (0.43--0.51) & 7.18 (4.14--11.3) & 32.1 (18.9--54.8) \\
Stomach & 1808 (1321--2562) & 1 (0--3) & 2.28 (0.62--5.85) & 0.45 (0.42--0.48) & 25.9 (14.4--41.0) & 126 (81.5--210) \\
\bottomrule
\end{tabular}%
}
\end{table}

\begin{table}
\centering
\caption{Likelihood-ratio statistic of each biomarker added to the clinical model, overall survival.}
\label{tab:likelihood_ratio_single_OS}
\footnotesize
\setlength{\tabcolsep}{2.5pt}
\resizebox{\ifdim\width>\linewidth\linewidth\else\width\fi}{!}{%
\begin{tabular}{@{}lrrrrrrrrrr@{}}
\toprule
 & \multicolumn{1}{l}{\rlap{\rotatebox{60}{Bladder}}} & \multicolumn{1}{l}{\rlap{\rotatebox{60}{Breast}}} & \multicolumn{1}{l}{\rlap{\rotatebox{60}{Colorectal}}} & \multicolumn{1}{l}{\rlap{\rotatebox{60}{Head and neck}}} & \multicolumn{1}{l}{\rlap{\rotatebox{60}{Liver}}} & \multicolumn{1}{l}{\rlap{\rotatebox{60}{Lung adenocarcinoma}}} & \multicolumn{1}{l}{\rlap{\rotatebox{60}{Lung squamous}}} & \multicolumn{1}{l}{\rlap{\rotatebox{60}{Ovarian}}} & \multicolumn{1}{l}{\rlap{\rotatebox{60}{Pancreatic}}} & \multicolumn{1}{l}{\rlap{\rotatebox{60}{Stomach}}} \\
\midrule
sTILs & $4.39$ & $7.19$ & $0.80$ & $12.93$ & $0.05$ & $7.68$ & $0.35$ & $0.00$ & $1.06$ & $0.41$ \\
mTLS & $4.56$ & $2.68$ & $4.03$ & $2.35$ & $1.51$ & $0.00$ & $10.27$ & $7.24$ & $4.53$ & $0.91$ \\
Necrosis & $4.33$ & $1.09$ & $0.29$ & $0.22$ & $0.47$ & $6.62$ & $1.13$ & $0.05$ & $7.51$ & $1.95$ \\
Nuclear Pleomorphism & $0.27$ & $0.45$ & $0.12$ & $0.03$ & $9.64$ & $0.26$ & $0.37$ & $5.24$ & $3.22$ & $1.33$ \\
Mitosis & $5.03$ & $2.01$ & $5.66$ & $6.69$ & $11.99$ & $4.02$ & $4.27$ & $1.36$ & $0.61$ & $0.00$ \\
Endothelial Cells & $0.86$ & $0.09$ & $0.56$ & $8.25$ & $1.15$ & $0.28$ & $0.66$ & $0.52$ & $4.93$ & $5.26$ \\
\bottomrule
\end{tabular}%
}
\end{table}

\begin{table}
\centering
\caption{Likelihood-ratio statistic of each biomarker added to the clinical model, progression-free interval.}
\label{tab:likelihood_ratio_single_PFI}
\footnotesize
\setlength{\tabcolsep}{2.5pt}
\resizebox{\ifdim\width>\linewidth\linewidth\else\width\fi}{!}{%
\begin{tabular}{@{}lrrrrrrrrrr@{}}
\toprule
 & \multicolumn{1}{l}{\rlap{\rotatebox{60}{Bladder}}} & \multicolumn{1}{l}{\rlap{\rotatebox{60}{Breast}}} & \multicolumn{1}{l}{\rlap{\rotatebox{60}{Colorectal}}} & \multicolumn{1}{l}{\rlap{\rotatebox{60}{Head and neck}}} & \multicolumn{1}{l}{\rlap{\rotatebox{60}{Liver}}} & \multicolumn{1}{l}{\rlap{\rotatebox{60}{Lung adenocarcinoma}}} & \multicolumn{1}{l}{\rlap{\rotatebox{60}{Lung squamous}}} & \multicolumn{1}{l}{\rlap{\rotatebox{60}{Ovarian}}} & \multicolumn{1}{l}{\rlap{\rotatebox{60}{Pancreatic}}} & \multicolumn{1}{l}{\rlap{\rotatebox{60}{Stomach}}} \\
\midrule
sTILs & $3.55$ & $8.69$ & $0.67$ & $2.43$ & $6.06$ & $1.12$ & $2.81$ & $1.35$ & $0.12$ & $0.28$ \\
mTLS & $1.27$ & $0.79$ & $0.61$ & $2.29$ & $2.35$ & $0.00$ & $3.96$ & $6.24$ & $0.78$ & $0.01$ \\
Necrosis & $8.71$ & $0.75$ & $0.87$ & $0.00$ & $0.30$ & $4.90$ & $0.01$ & $0.63$ & $13.39$ & $3.32$ \\
Nuclear Pleomorphism & $1.97$ & $1.28$ & $0.76$ & $3.85$ & $3.18$ & $0.52$ & $4.23$ & $3.64$ & $1.07$ & $0.61$ \\
Mitosis & $0.38$ & $1.72$ & $11.49$ & $2.76$ & $1.94$ & $3.97$ & $5.10$ & $1.93$ & $7.99$ & $0.32$ \\
Endothelial Cells & $0.91$ & $1.96$ & $2.18$ & $0.96$ & $0.07$ & $4.53$ & $0.12$ & $0.21$ & $7.02$ & $6.54$ \\
\bottomrule
\end{tabular}%
}
\end{table}

\begin{table}
\centering
\caption{Likelihood-ratio statistic of each biomarker pair against its better single biomarker, overall survival.}
\label{tab:likelihood_ratio_pair_OS}
\footnotesize
\setlength{\tabcolsep}{2.5pt}
\resizebox{\ifdim\width>\linewidth\linewidth\else\width\fi}{!}{%
\begin{tabular}{@{}lrrrrrrrrrr@{}}
\toprule
 & \multicolumn{1}{l}{\rlap{\rotatebox{60}{Bladder}}} & \multicolumn{1}{l}{\rlap{\rotatebox{60}{Breast}}} & \multicolumn{1}{l}{\rlap{\rotatebox{60}{Colorectal}}} & \multicolumn{1}{l}{\rlap{\rotatebox{60}{Head and neck}}} & \multicolumn{1}{l}{\rlap{\rotatebox{60}{Liver}}} & \multicolumn{1}{l}{\rlap{\rotatebox{60}{Lung adenocarcinoma}}} & \multicolumn{1}{l}{\rlap{\rotatebox{60}{Lung squamous}}} & \multicolumn{1}{l}{\rlap{\rotatebox{60}{Ovarian}}} & \multicolumn{1}{l}{\rlap{\rotatebox{60}{Pancreatic}}} & \multicolumn{1}{l}{\rlap{\rotatebox{60}{Stomach}}} \\
\midrule
sTILs + mTLS & $3.58$ & $0.70$ & $1.10$ & $0.57$ & $0.12$ & $0.41$ & $0.37$ & $0.41$ & $0.38$ & $0.75$ \\
sTILs + Necrosis & $3.41$ & $1.13$ & $0.45$ & $0.00$ & $0.09$ & $4.25$ & $0.22$ & $0.00$ & $0.91$ & $0.36$ \\
sTILs + Nuclear Pleomorphism & $1.16$ & $2.56$ & $0.20$ & $0.25$ & $0.43$ & $0.57$ & $0.29$ & $0.00$ & $0.58$ & $0.17$ \\
sTILs + Mitosis & $4.23$ & $3.67$ & $0.73$ & $6.51$ & $0.19$ & $3.71$ & $0.11$ & $0.00$ & $0.71$ & $0.00$ \\
sTILs + Endothelial Cells & $0.40$ & $0.08$ & $1.15$ & $1.85$ & $0.10$ & $0.00$ & $0.18$ & $0.03$ & $0.38$ & $1.19$ \\
mTLS + Necrosis & $3.72$ & $1.15$ & $0.13$ & $0.15$ & $0.41$ & $0.01$ & $0.35$ & $0.27$ & $3.65$ & $1.31$ \\
mTLS + Nuclear Pleomorphism & $0.26$ & $0.61$ & $0.24$ & $0.11$ & $0.79$ & $0.00$ & $0.04$ & $5.47$ & $2.46$ & $0.89$ \\
mTLS + Mitosis & $3.52$ & $2.62$ & $4.78$ & $1.71$ & $2.17$ & $0.00$ & $6.47$ & $0.74$ & $0.42$ & $0.00$ \\
mTLS + Endothelial Cells & $1.29$ & $0.08$ & $1.40$ & $1.76$ & $1.14$ & $0.00$ & $1.26$ & $0.83$ & $4.97$ & $2.13$ \\
Necrosis + Nuclear Pleomorphism & $0.05$ & $0.29$ & $0.14$ & $0.05$ & $0.92$ & $0.19$ & $0.35$ & $0.03$ & $3.39$ & $1.09$ \\
Necrosis + Mitosis & $4.40$ & $0.67$ & $0.53$ & $0.17$ & $3.08$ & $1.37$ & $2.97$ & $0.01$ & $0.04$ & $0.05$ \\
Necrosis + Endothelial Cells & $0.80$ & $0.15$ & $0.16$ & $0.05$ & $0.36$ & $0.17$ & $0.59$ & $0.05$ & $4.84$ & $0.83$ \\
Nuclear Pleomorphism + Mitosis & $0.18$ & $0.33$ & $0.02$ & $0.32$ & $5.62$ & $0.09$ & $0.14$ & $0.21$ & $0.51$ & $0.01$ \\
Nuclear Pleomorphism + Endothelial Cells & $0.20$ & $0.10$ & $0.27$ & $0.00$ & $2.12$ & $0.14$ & $0.27$ & $0.06$ & $1.86$ & $1.08$ \\
Mitosis + Endothelial Cells & $0.85$ & $0.17$ & $0.38$ & $6.39$ & $1.21$ & $0.08$ & $0.27$ & $0.15$ & $1.00$ & $0.01$ \\
\bottomrule
\end{tabular}%
}
\end{table}

\begin{table}
\centering
\caption{Likelihood-ratio statistic of each biomarker pair against its better single biomarker, progression-free interval.}
\label{tab:likelihood_ratio_pair_PFI}
\footnotesize
\setlength{\tabcolsep}{2.5pt}
\resizebox{\ifdim\width>\linewidth\linewidth\else\width\fi}{!}{%
\begin{tabular}{@{}lrrrrrrrrrr@{}}
\toprule
 & \multicolumn{1}{l}{\rlap{\rotatebox{60}{Bladder}}} & \multicolumn{1}{l}{\rlap{\rotatebox{60}{Breast}}} & \multicolumn{1}{l}{\rlap{\rotatebox{60}{Colorectal}}} & \multicolumn{1}{l}{\rlap{\rotatebox{60}{Head and neck}}} & \multicolumn{1}{l}{\rlap{\rotatebox{60}{Liver}}} & \multicolumn{1}{l}{\rlap{\rotatebox{60}{Lung adenocarcinoma}}} & \multicolumn{1}{l}{\rlap{\rotatebox{60}{Lung squamous}}} & \multicolumn{1}{l}{\rlap{\rotatebox{60}{Ovarian}}} & \multicolumn{1}{l}{\rlap{\rotatebox{60}{Pancreatic}}} & \multicolumn{1}{l}{\rlap{\rotatebox{60}{Stomach}}} \\
\midrule
sTILs + mTLS & $0.86$ & $0.02$ & $0.54$ & $1.33$ & $3.31$ & $0.06$ & $2.62$ & $0.58$ & $0.04$ & $0.05$ \\
sTILs + Necrosis & $2.27$ & $0.62$ & $0.47$ & $0.04$ & $0.62$ & $0.36$ & $0.11$ & $1.33$ & $0.03$ & $0.41$ \\
sTILs + Nuclear Pleomorphism & $3.63$ & $4.17$ & $0.56$ & $3.66$ & $5.26$ & $0.69$ & $2.23$ & $1.04$ & $0.04$ & $0.44$ \\
sTILs + Mitosis & $0.35$ & $3.60$ & $0.69$ & $2.16$ & $2.46$ & $0.94$ & $2.37$ & $1.26$ & $0.53$ & $0.32$ \\
sTILs + Endothelial Cells & $0.57$ & $0.57$ & $0.16$ & $0.11$ & $0.00$ & $0.41$ & $0.50$ & $0.95$ & $0.04$ & $0.00$ \\
mTLS + Necrosis & $0.72$ & $0.77$ & $0.48$ & $0.00$ & $0.26$ & $0.04$ & $0.16$ & $1.38$ & $0.37$ & $0.01$ \\
mTLS + Nuclear Pleomorphism & $1.21$ & $0.87$ & $0.69$ & $2.01$ & $1.71$ & $0.01$ & $2.92$ & $4.37$ & $0.58$ & $0.02$ \\
mTLS + Mitosis & $0.27$ & $1.11$ & $0.98$ & $1.82$ & $2.26$ & $0.01$ & $5.08$ & $1.61$ & $0.56$ & $0.01$ \\
mTLS + Endothelial Cells & $1.13$ & $0.71$ & $1.13$ & $0.70$ & $0.08$ & $0.01$ & $0.04$ & $0.15$ & $1.03$ & $0.13$ \\
Necrosis + Nuclear Pleomorphism & $0.85$ & $0.57$ & $0.92$ & $0.01$ & $0.59$ & $0.37$ & $0.02$ & $0.29$ & $0.98$ & $0.38$ \\
Necrosis + Mitosis & $0.35$ & $0.41$ & $1.09$ & $0.00$ & $1.01$ & $1.59$ & $0.17$ & $0.24$ & $5.45$ & $0.02$ \\
Necrosis + Endothelial Cells & $0.57$ & $0.89$ & $0.48$ & $0.00$ & $0.10$ & $4.31$ & $0.01$ & $0.10$ & $6.57$ & $1.58$ \\
Nuclear Pleomorphism + Mitosis & $0.34$ & $1.05$ & $0.38$ & $1.97$ & $0.85$ & $0.28$ & $3.12$ & $0.77$ & $0.77$ & $0.41$ \\
Nuclear Pleomorphism + Endothelial Cells & $0.64$ & $1.25$ & $1.57$ & $1.21$ & $0.00$ & $0.06$ & $0.35$ & $0.50$ & $0.19$ & $0.47$ \\
Mitosis + Endothelial Cells & $0.41$ & $2.09$ & $1.82$ & $0.75$ & $0.06$ & $3.35$ & $0.43$ & $0.67$ & $8.74$ & $0.21$ \\
\bottomrule
\end{tabular}%
}
\end{table}

\end{document}